\documentclass{opensauce}

\RBShowAuthors{true}
\RBShowAffiliations{true}

\usepackage{xspace}
\usepackage{wrapfig}
\usepackage{adjustbox}
\usepackage{array}
\usepackage{tabularx}
\usepackage{tcolorbox}
\usepackage{soul}
\tcbuselibrary{breakable,skins}

\renewcommand{\arraystretch}{1.12}

\newcounter{takeaway}
\newenvironment{takeaway}[1]{%
  \refstepcounter{takeaway}%
  \begin{tcolorbox}[
      enhanced, breakable,
      colback=RBTint, frame hidden, sharp corners, boxrule=0pt,
      borderline west={2.4pt}{0pt}{RBTeal},
      left=12pt, right=12pt, top=7pt, bottom=7pt,
      before skip=10pt, after skip=10pt]
  \setlength{\parindent}{0pt}%
  {\sffamily\bfseries\small\color{RBTeal}\faLightbulb[regular]\hspace{0.45em}\textls[80]{TAKEAWAY~\thetakeaway}\par}%
  \vspace{0.25em}%
  \color{RBInk}\textbf{#1}\ }%
  {\end{tcolorbox}}

\definecolor{mcpteal}{RGB}{5,99,99}

\newtcolorbox{platformmcp}[1]{%
  enhanced,
  breakable,
  colback=white,
  colframe=mcpteal,
  colbacktitle=mcpteal,
  coltitle=white,
  fonttitle=\sffamily\bfseries,
  title={#1},
  title after break={#1\space{\normalfont\itshape(continued)}},
  boxrule=0.6pt,
  sharp corners,
  left=3mm,
  right=3mm,
  top=2mm,
  bottom=2mm,
  before skip=8pt,
  after skip=8pt
}

\newcommand{\mcprow}[2]{%
  \par\noindent
  \begin{tabularx}{\linewidth}{%
    @{}>{\raggedright\arraybackslash}p{0.37\linewidth}%
    @{\hspace{0.025\linewidth}}%
    >{\raggedright\arraybackslash}X@{}}
    #1 & #2
  \end{tabularx}%
  \par\smallskip
}

\newcommand{\mcpheading}[1]{%
  \par\medskip\noindent
  {\sffamily\bfseries\color{mcpteal}#1}%
  \par\nobreak\smallskip
}

\newcommand{\ours}{OpenSauce}
\newcommand{\envmcp}{environment MCP}
\newcommand{\Envmcp}{Environment MCP}

\title{From My Robot to Yours: Turning Local Experience \\
       into Transferable Robot Skills}
\subtitle{Distilling, sharing, and adapting robot skills with coding agents}
\runningtitle{OpenSauce Technical Report}
\reporttype{Technical Report}
\date{\today}

\projectpage{https://robot-opensauce.github.io/}
\rbmeta{\faLink}{Skill Hub}{\url{https://robot-opensauce.com/}}
\contactemail{robot.opensauce@gmail.com}

\rbdefinerole{lead}{$\dagger$}{Project Leader}
\rbauthor[core,lead]{Peiyan Li}
\rbauthor[core]{Tianyi Xia}
\rbauthor[core]{Yunfan Lou}
\rbauthor[core]{Yutao Wang}
\rbauthor[core]{Xiyu Zhu}

\rbauthor{Tianle Jin}
\rbauthor{Chengdong Xu}
\rbauthor{Zihan Wang}
\rbauthor{Zeding Li}
\rbauthor{Junjian Chi}
\rbauthor{Qisen Ma}
\rbauthor{Wenke Xia}
\rbauthor{Zhi Wang}
\rbauthor{Wen Ye}
\rbauthor{Yixiang Chen}
\rbauthor{Jiabing Yang}
\rbauthor{Yuan Xu}
\rbauthor{Yuze Zhu}
\rbauthor{Yide Guan}
\rbauthor{Wenxuan Song}
\rbauthor{Qiwei Li}
\rbauthor{Jun Guo}
\rbauthor{Pinxin Liu}
\rbauthor{Yingdong Hu}
\rbauthor{Dong An}
\rbauthor{Keji He}
\rbauthor{Chenyang Si}
\rbauthor{Shiyu Huang}
\rbauthor{Zhibo Pang}
\rbauthor{Sizhe An}

\rbauthor[advisor]{Shanghang Zhang}
\rbauthor[advisor]{Hanwu Liu}
\rbauthor[advisor]{Yan Huang}
\rbauthor[advisor]{Liang Wang}
\rbauthorbreak
\rbauthor[advisor]{Tao Kong}
\rbauthor[advisor,sponsor]{Baoqiu Cui}
\rbauthor[advisor]{Tieniu Tan}

\rbschool{CASIA}{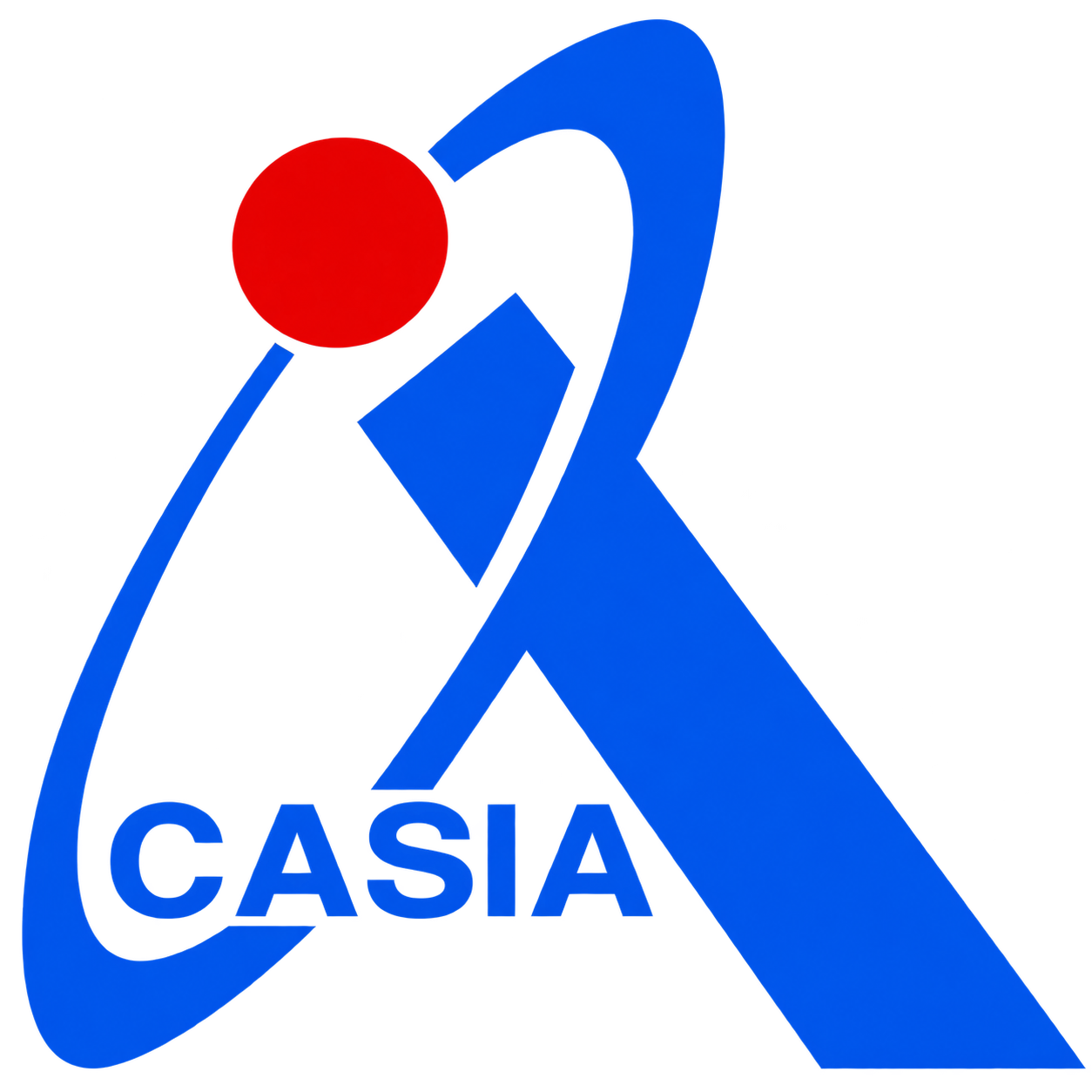}
\rbschool{Tsinghua University}{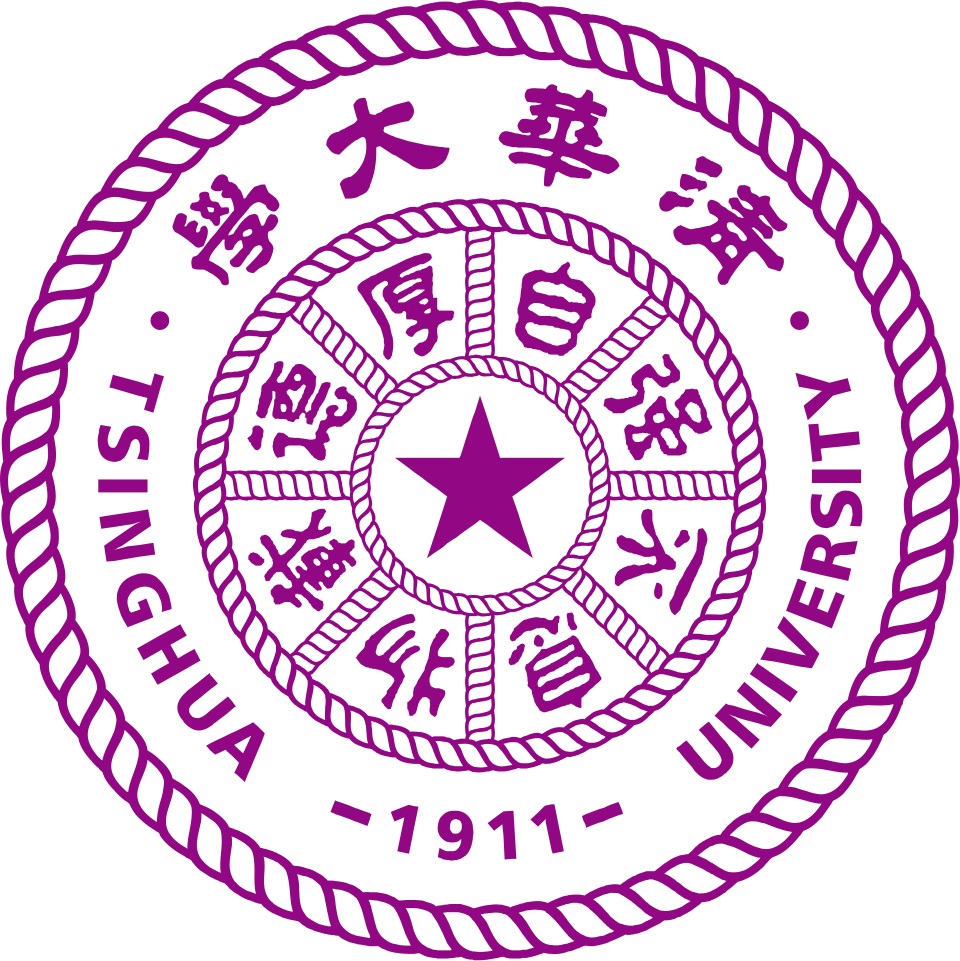}
\rbschool{Peking University}{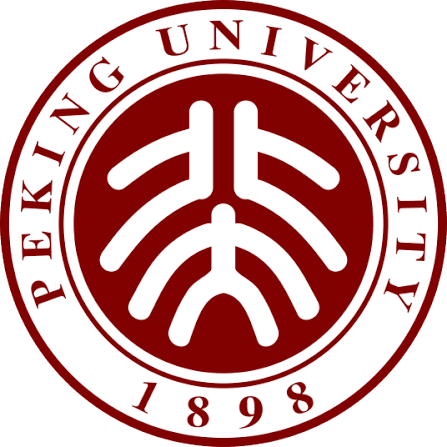}
\rbschool{UC Berkeley}{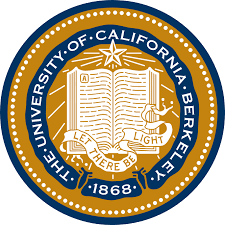}
\rbschool{University of Cambridge}{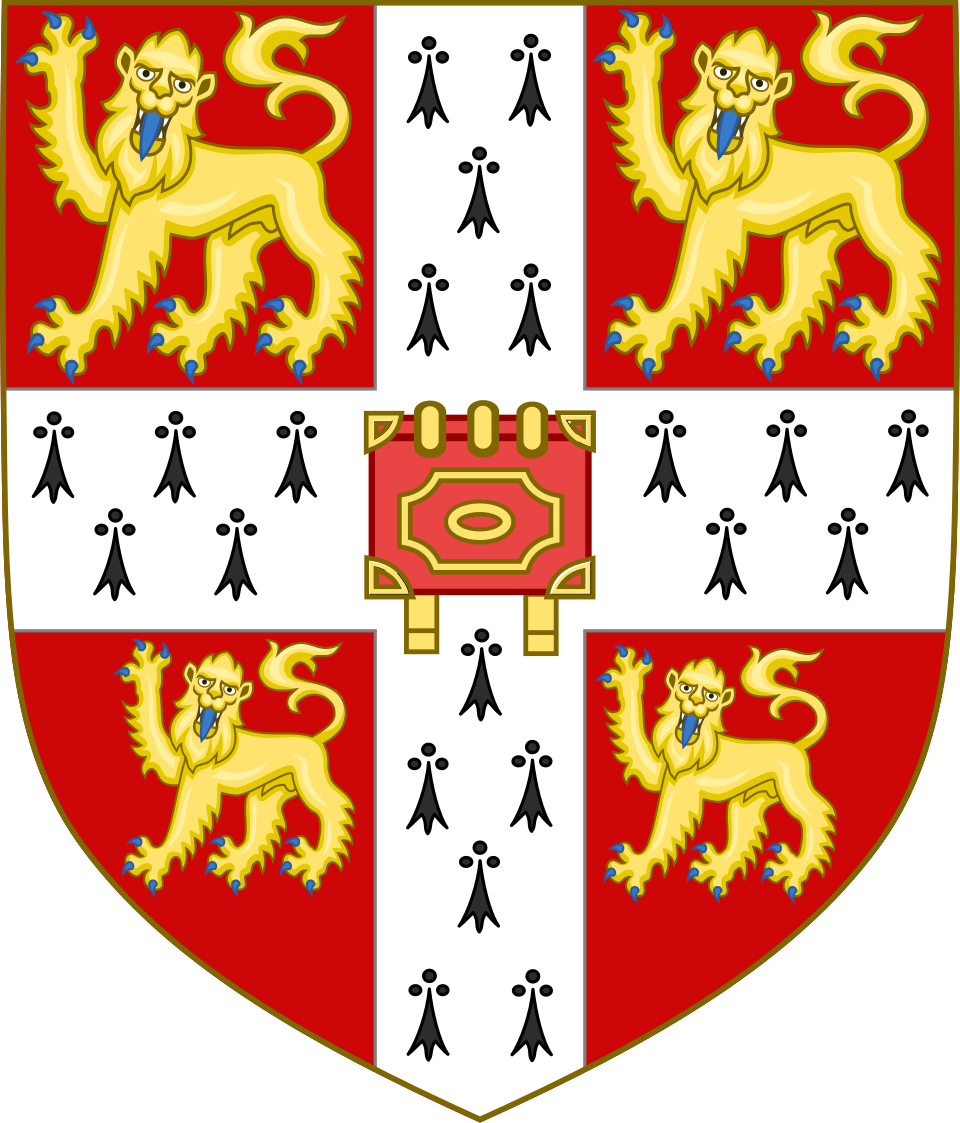}
\rbschool{National University of Singapore}{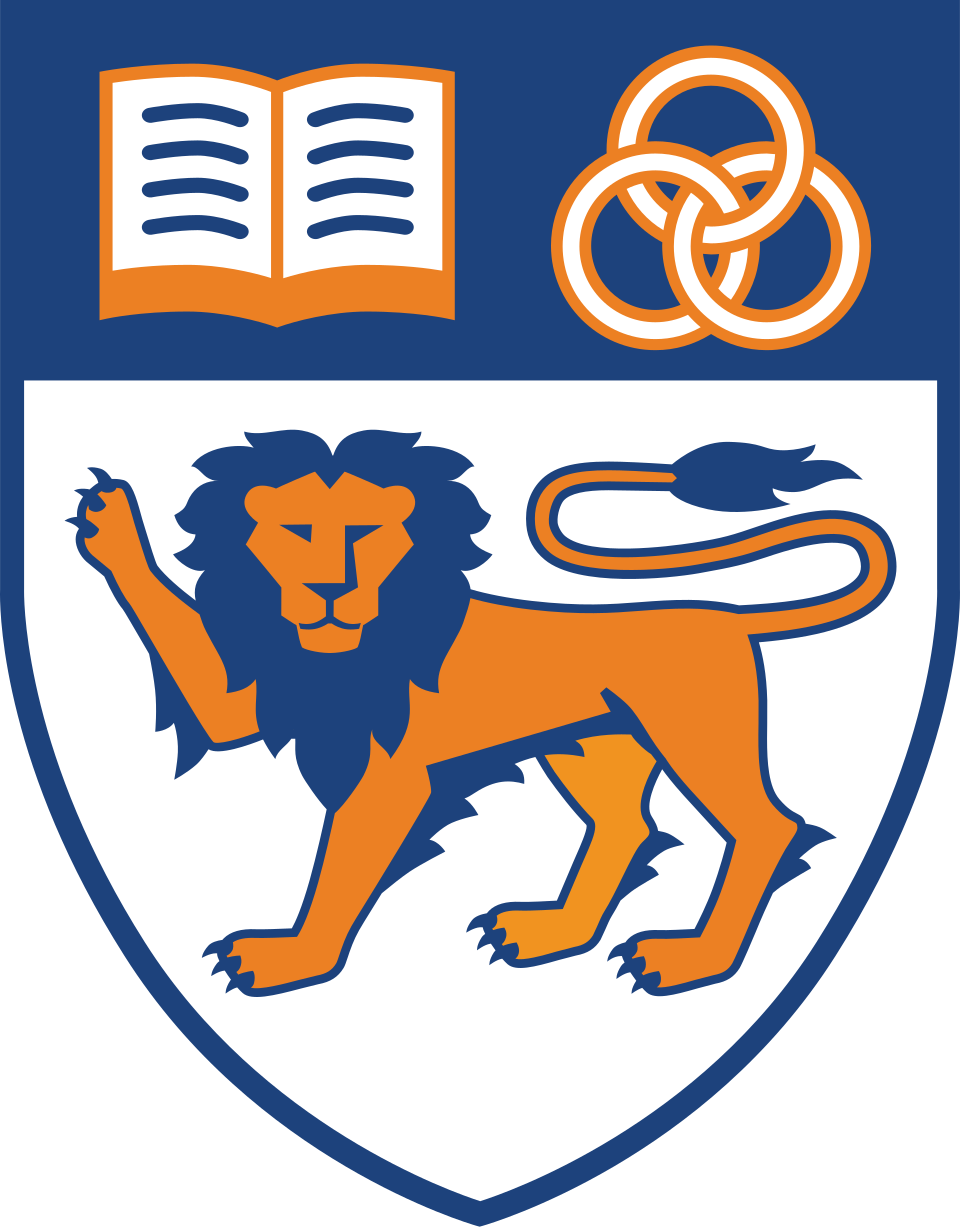}
\rbschool{University of Maryland, College Park}{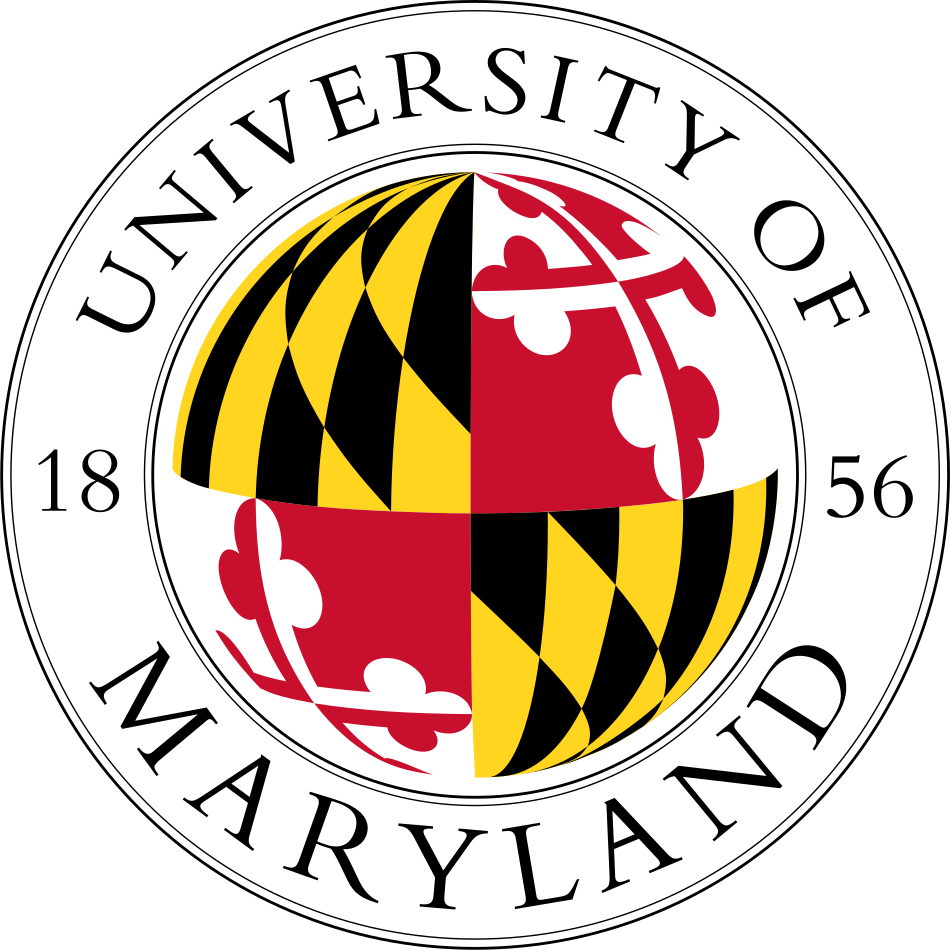}
\rbschool{University of Chinese Academy of Sciences}{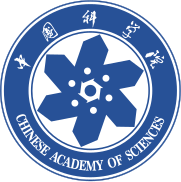}
\rbschool{Nanjing University}{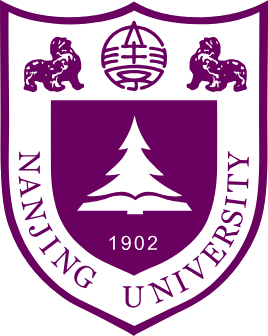}
\rbschool{Renmin University of China}{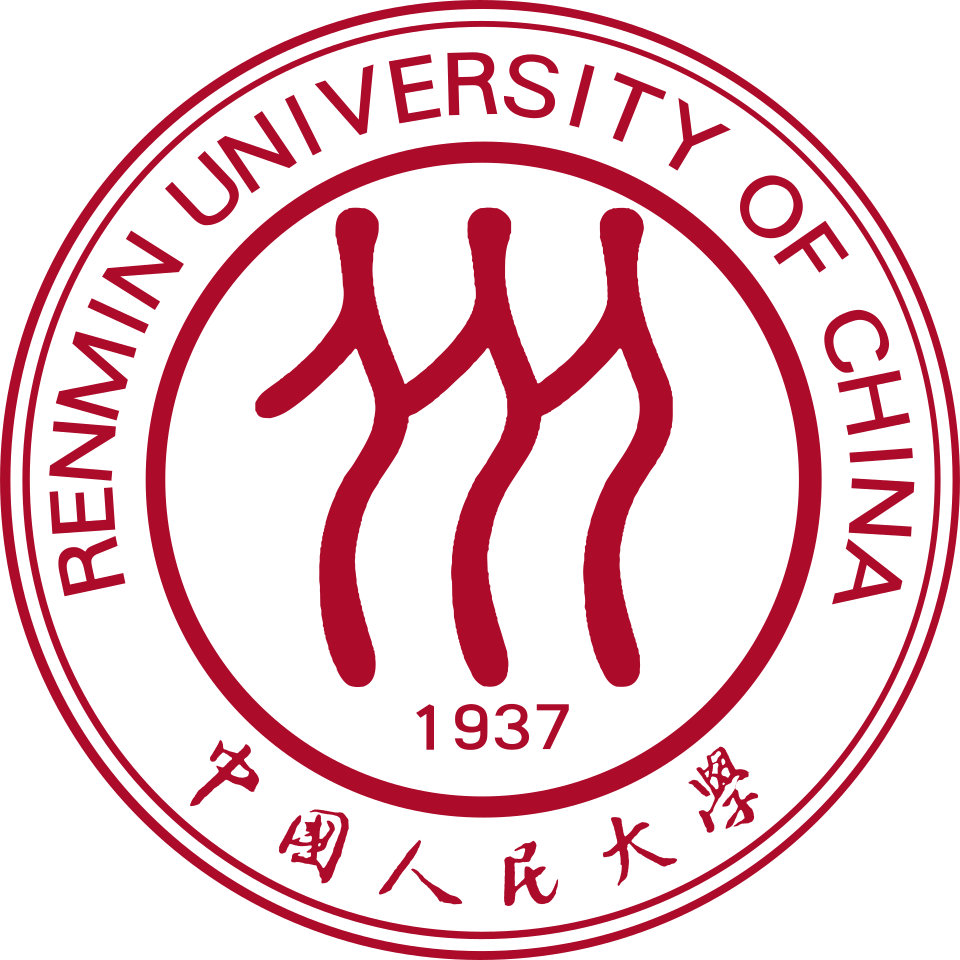}
\rbschool{Hong Kong University of Science and Technology}{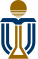}
\rbschool{Tianjin University}{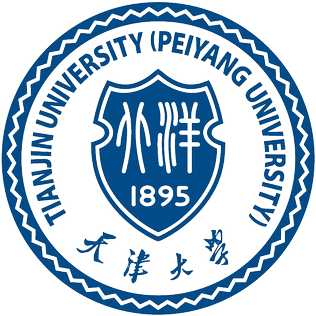}
\rbschool{Nankai University}{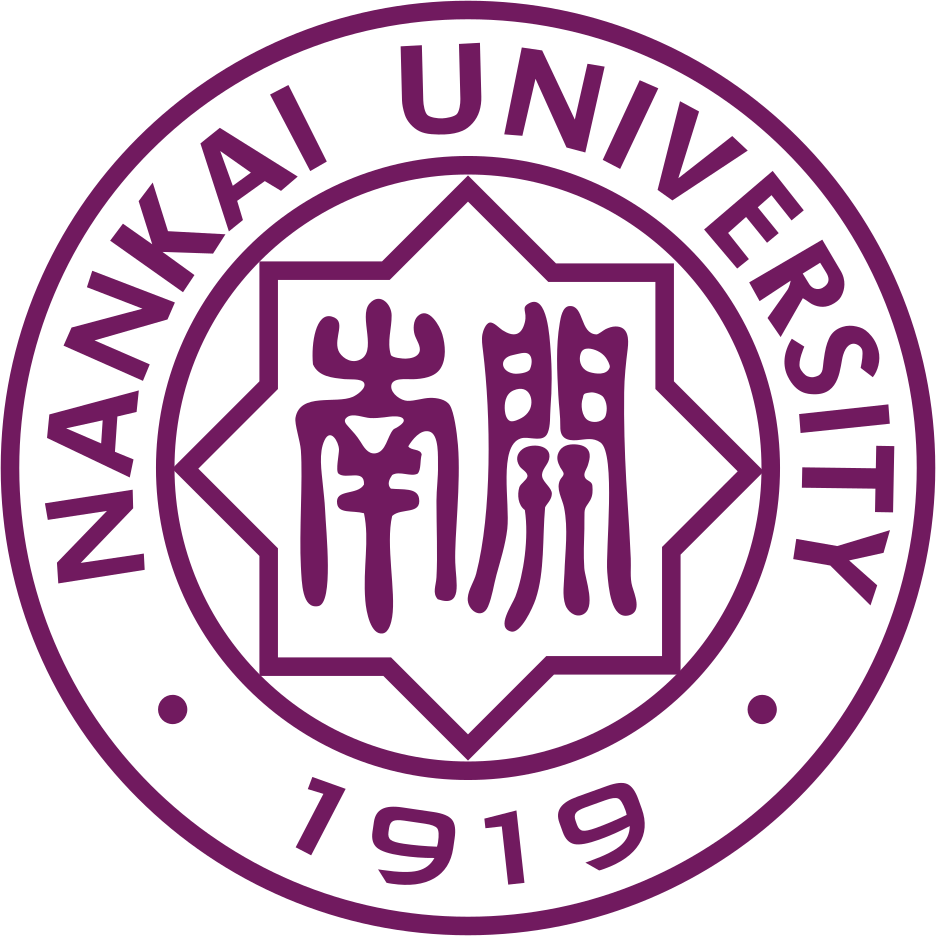}
\rbschool{China Agricultural University}{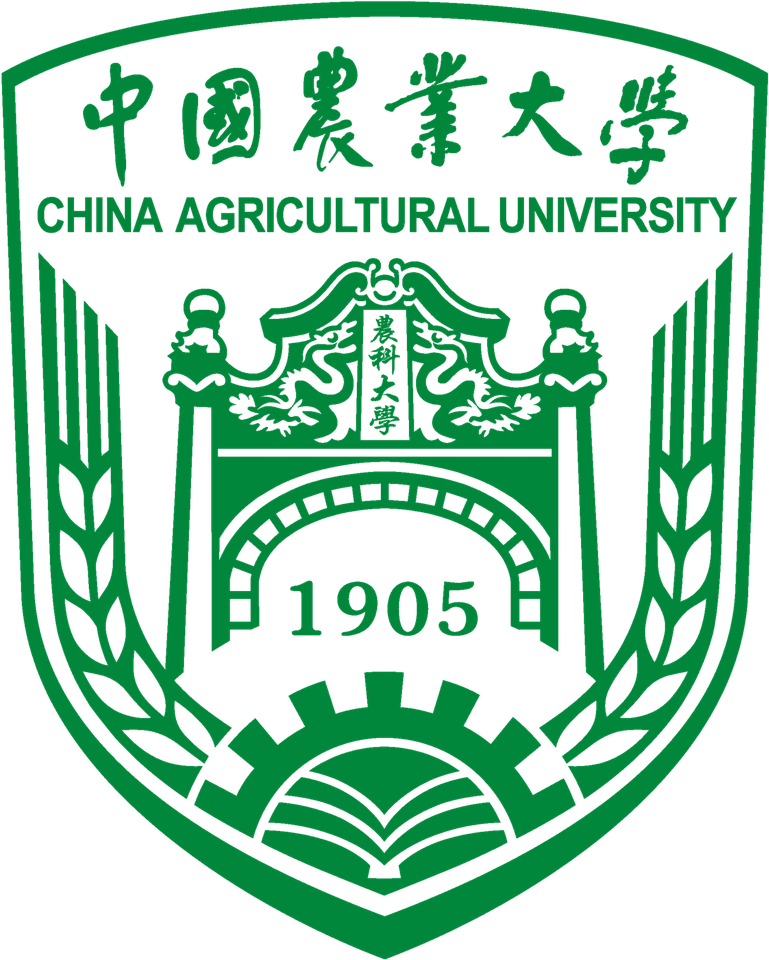}
\rbschool{Beijing Jiaotong University}{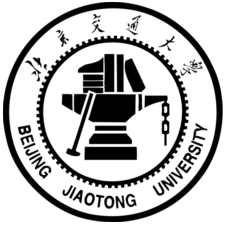}
\rbschool{Xi'an Jiaotong University}{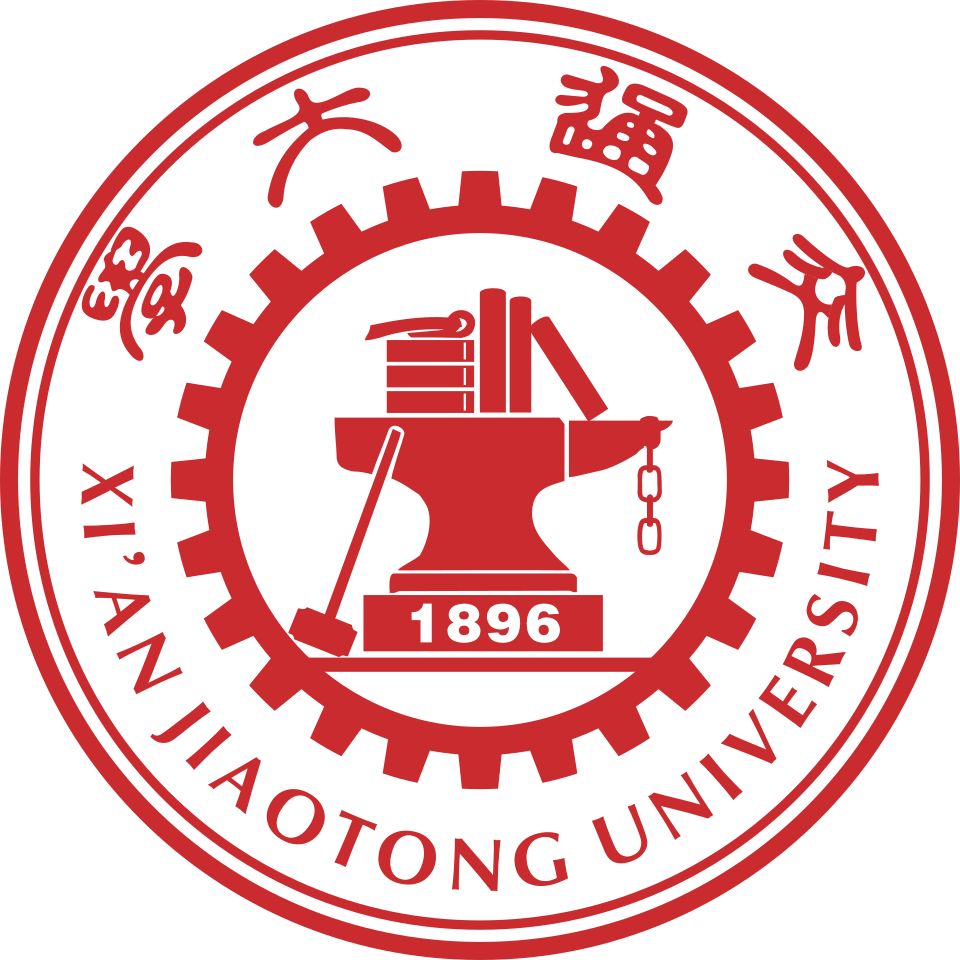}
\rbschool{UESTC}{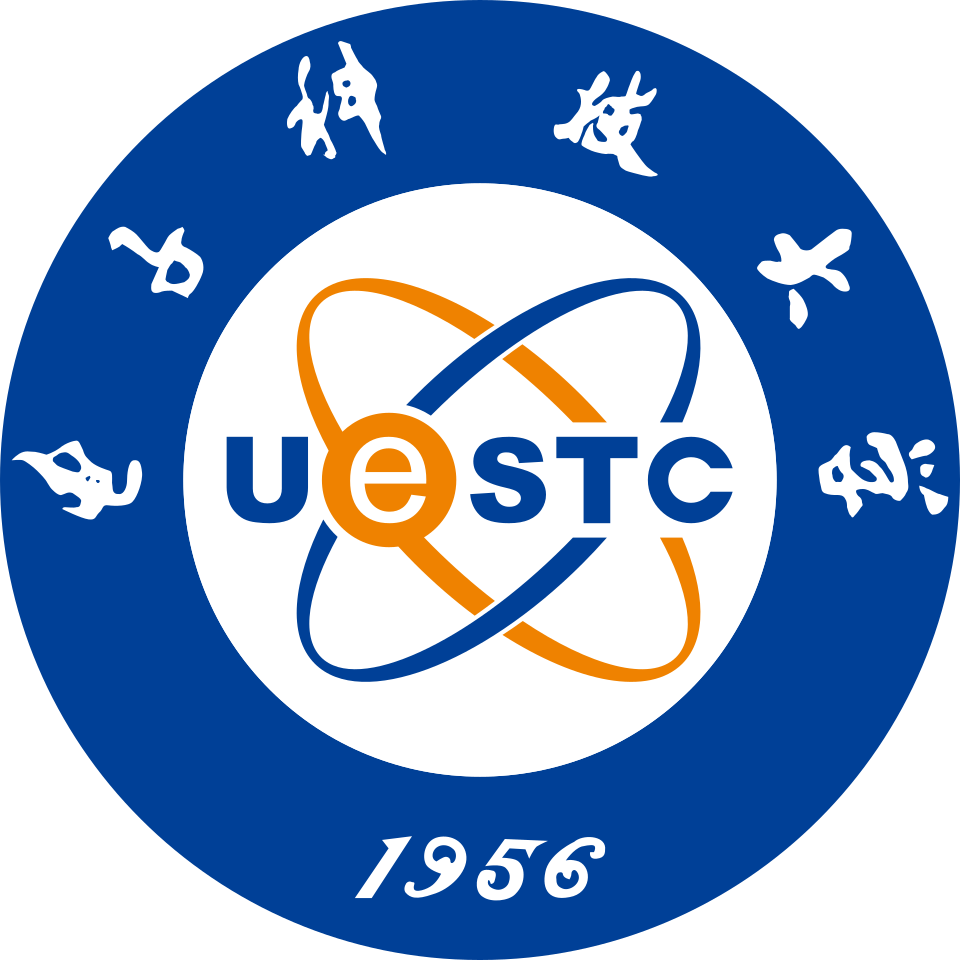}
\rbschool[0.7]{MBZUAI}{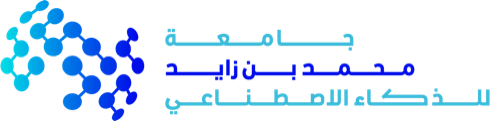}
\rbschool{Shandong University}{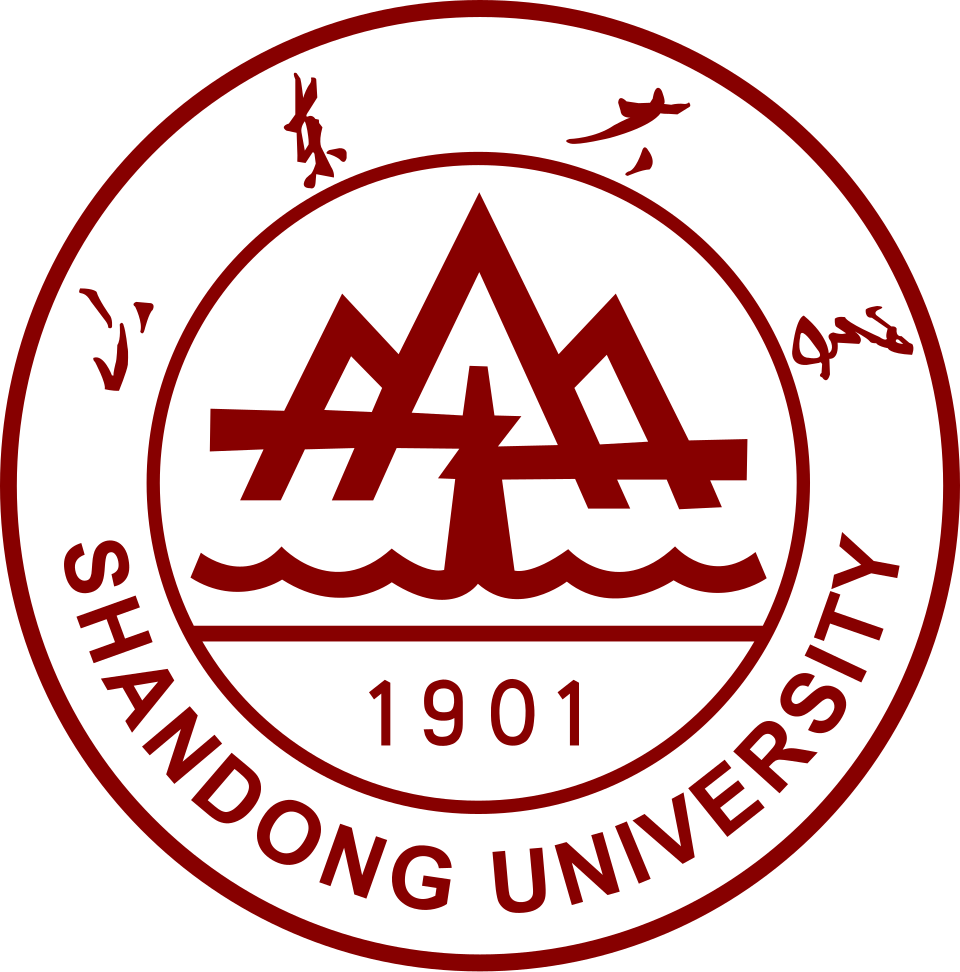}

\rbcompany[0.77]{Roban AI}{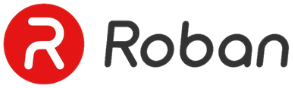}
\rbcompany[0.78]{Xiaomi}{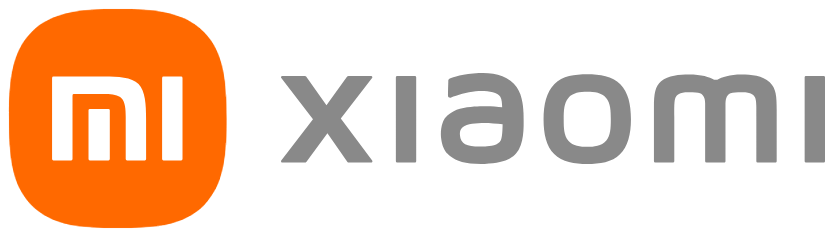}
\rbcompany[0.38]{Alibaba Group}{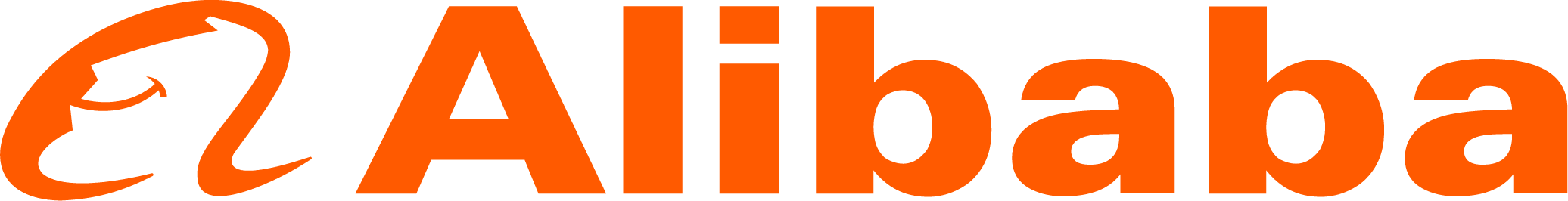}
\rbcompany[0.61]{Amazon}{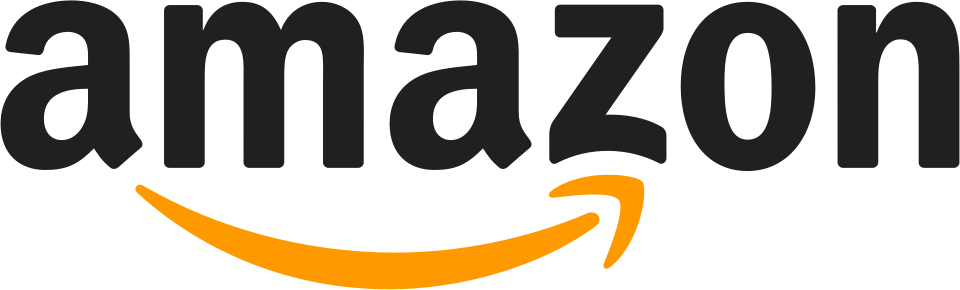}
\rbcompany[0.61]{NVIDIA}{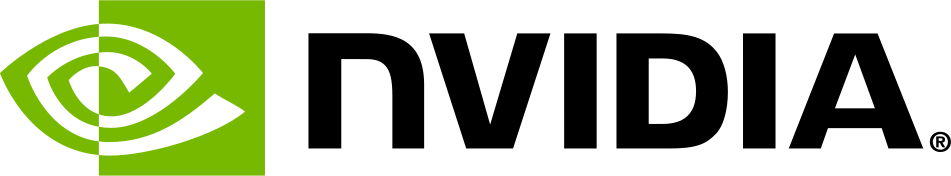}
\rbcompany[0.61]{Rhoda AI}{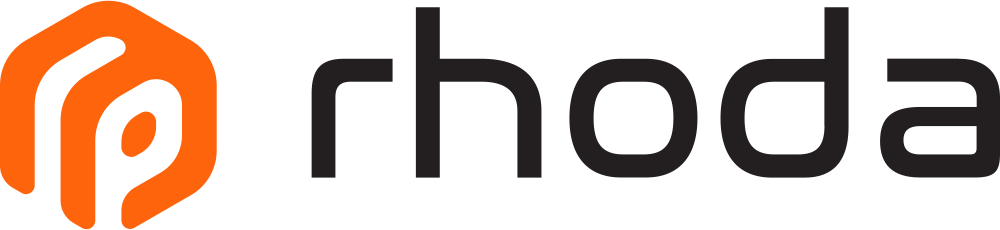}
\rbcompany[0.61]{Spirit AI}{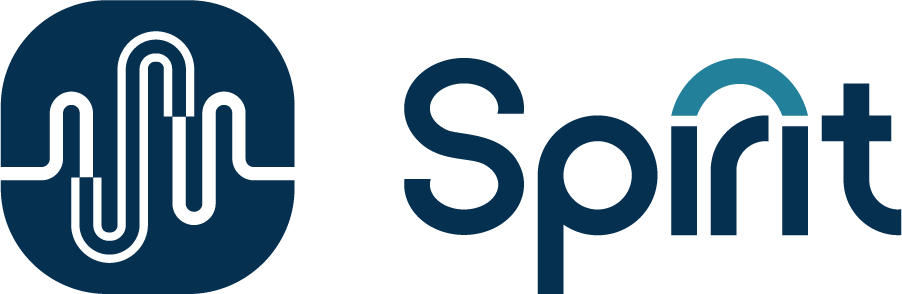}
\rbcompany[0.71]{FiveAges}{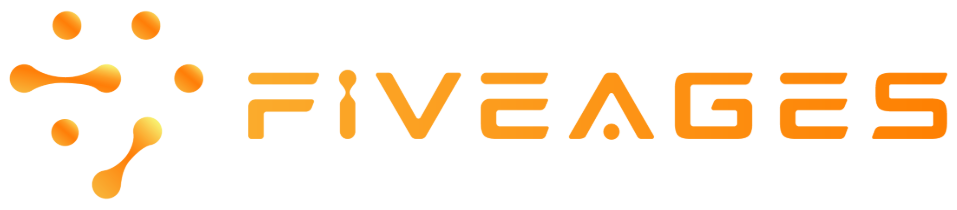}
\rbcompany[0.66]{AGIBOT}{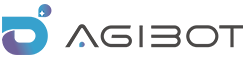}
\rbcompany[0.58]{Meituan}{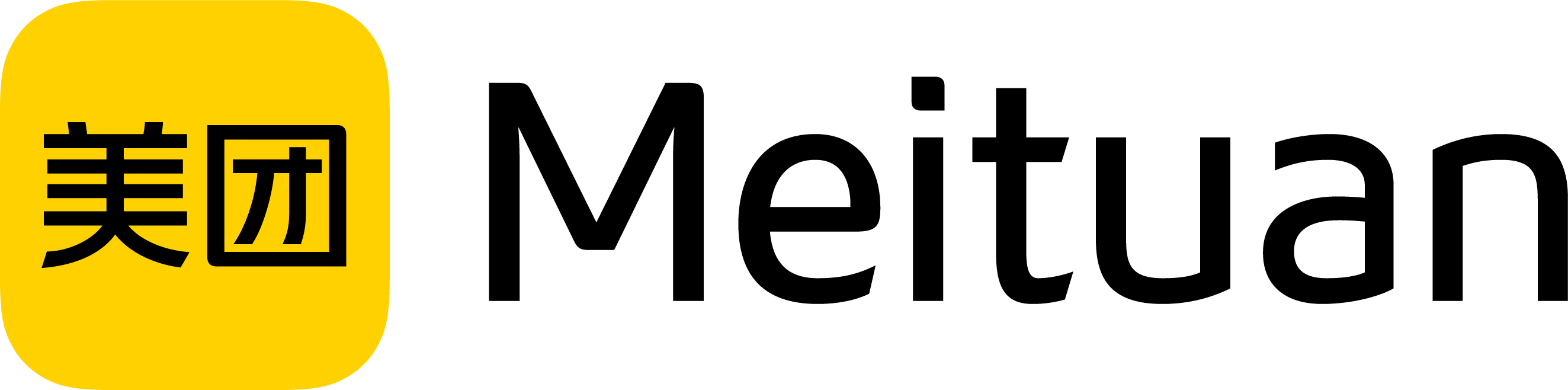}

\begin{abstract}
Robot developers accumulate valuable development experience when implementing and debugging tasks.
To transfer this experience to a new embodiment, camera, or scene, existing learning-based approaches typically still require new data and retraining of model weights.
Instead, we investigate whether coding agents can distill this experience into explicit \emph{task skills}, which another agent can adapt to a different robot without new data or retraining.
To validate this possibility, we introduce \textbf{\ours{}}, a framework and sharing platform that separates platform-agnostic task skills from platform-bound \emph{\envmcp{}s} (interfaces that tell the agent how to operate each platform).
We evaluate \ours{} on sim-to-sim, sim-to-real, and real-to-real transfer across eight simulation platforms and two real robot embodiments.
Skills reduce adaptation time by 33.5--46.5\% and token use by 29.8--47.7\% relative to developing from scratch.
They also raise mean test success from 41.1\% to 93.3\% in sim-to-sim, from 30.0\% to 89.4\% in sim-to-real, and from 30.0\% to 94.4\% in real-to-real transfer.
Notably, compared with representative vision-language-action and world action models, \ours{} transfers better across platforms (100\% vs.\ at most 61.3\% mean success) and generalizes better under scene perturbations (83.3\% vs.\ at most 70.7\%), without demonstrations or GPU training and at a more than 100$\times$ lower adaptation cost (\$0.88 vs.\ \$192).
Moreover, a distilled skill need not be adapted by an expensive proprietary model: a low-cost open-weight model reduces estimated adaptation cost by 73.9\% while largely maintaining mean test success.
We also observe that choices familiar from model training, such as when to stop, joint learning across tasks, and example order, affect both cost and transfer in distillation, leaving much room for optimizing it.
These results suggest that explicit skills are a promising complement to model weights. We release \ours{} as an open-source robot skill platform and encourage the community to explore this shift from weights to skills and better ways to distill them.
\end{abstract}

\teaser[%
  \textbf{From weights to skills.}
  (a)~Learning-based approaches (VLAs, WAMs) adapt to each new setup
  by collecting demonstrations and fine-tuning, whereas \ours{} adapts
  a shared task skill with a coding agent through the target
  \envmcp{}, without demonstrations or training.
  (b)~A coding agent in the source lab distills its development
  experience into a platform-agnostic task skill (strategy, conditions,
  failures and fixes, reference code), which is shared on \ours{}
  together with \envmcp{}s and reproduction records; in the receiving
  lab, a local coding agent binds the skill to the target \envmcp{}
  and produces an executable program.
  (c)~Compared with adapting without a skill, \ours{} reduces
  adaptation time and token consumption and raises mean test success
  in sim-to-sim, sim-to-real, and real-to-real transfer. It also
  outperforms learned policies on RoboSuite and LIBERO-Plus, and a
  low-cost open-weight model can adapt the distilled skills.
  \label{fig:teaser}%
]{\includegraphics[width=\linewidth]{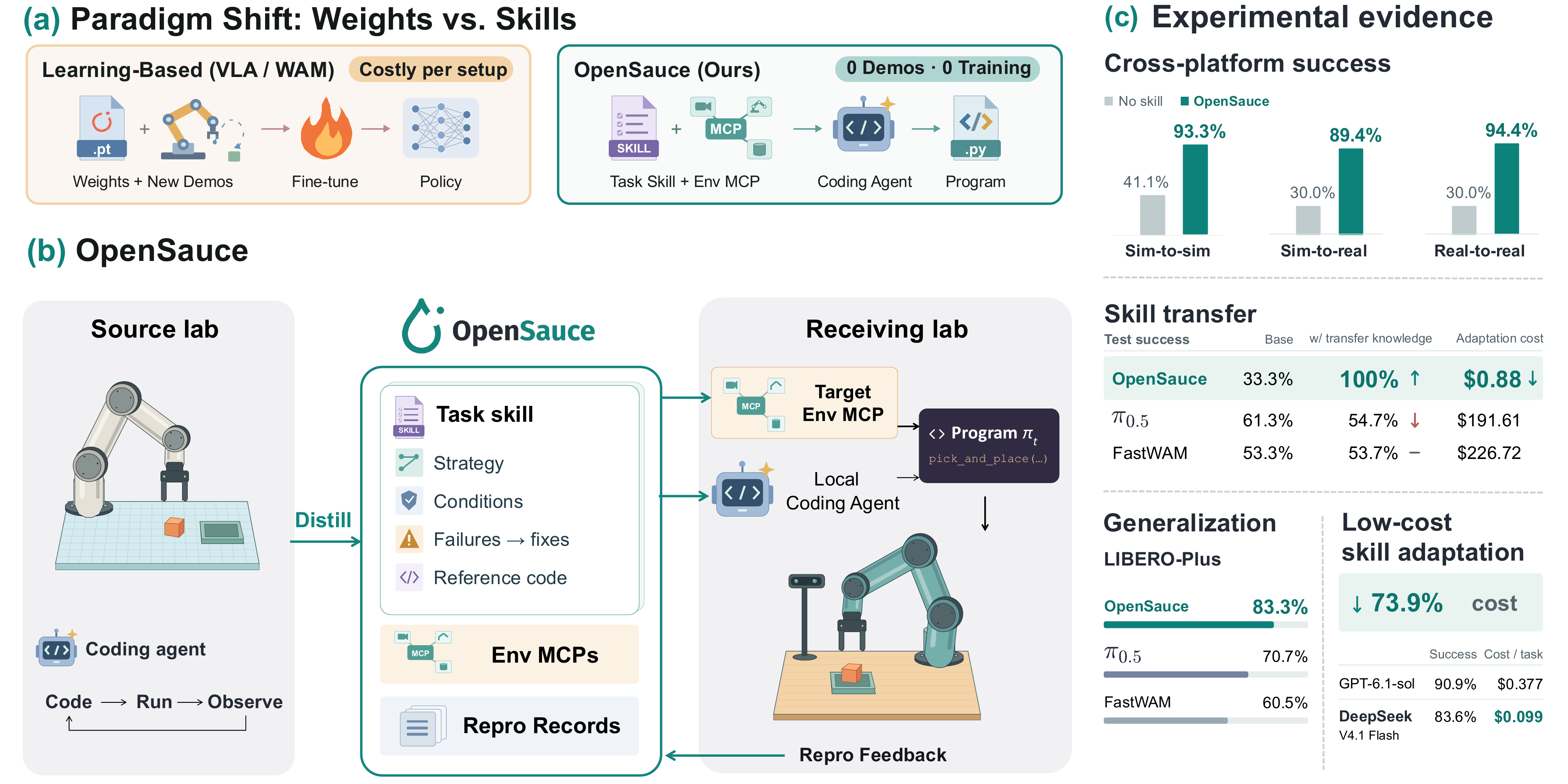}}

\begin{document}

\maketitle

\section{Introduction}
\label{sec:intro}

Getting a manipulation task to work reliably on a robot can take a developer days to weeks of writing code, testing it, and debugging failures.
Along the way, the developer learns how the task should be structured, which conditions the solution depends on, and how it tends to fail.
Now suppose a developer in another lab sets out to solve a similar task with a different robot, camera setup, and scene.
Much of what the first developer learned would help, yet it remains in development logs, code revisions, and the developer's memory.
Can the second developer build on this experience and get the task running on their own robot quickly?

In the dominant paradigm, such experience is transferred through model weights.
Vision-language-action models (VLAs)~\cite{brohan2023rt,team2024octo,kim2024openvla,black2024pi_0} and world action models (WAMs)~\cite{ye2026world,yuan2026fast} learn from demonstrations, and pretraining across embodiments broadens the conditions they handle.
Under a new embodiment, camera, or scene, however, they typically still require new target demonstrations and GPU fine-tuning, repeated for every setup (Fig.~\ref{fig:teaser}(a), left).
Moreover, much of what a developer learns while debugging, such as why a strategy fails and which assumptions it relies on, is never recorded in demonstrations at all.

Humans share this kind of experience differently.
A chef who moves to a new kitchen does not learn to cook again, and a friend who wants to make the chef's dish does not need the chef's hands.
What travels is the recipe: the order of the steps, what to check along the way, and how to fix common mistakes.
The cook adapts the recipe to the stove, pans, and ingredients at hand.
Robot development experience could travel the same way, as a recipe that a developer in another lab adapts to their own robot.
Until recently, however, writing and adapting such a recipe required human effort.
Now, coding agents, which write, run, and revise code from execution feedback~\cite{liang2023code,yang2024swe}, can perform both steps.
They can even operate robots directly as \emph{robot-use agents}~\cite{isola2026robotuse,chu2026openrua}, much as computer-use agents operate computers, yet each run typically starts from scratch, and what one agent learns on one robot is not passed on to the next.

Building on this capability, we introduce \textbf{\ours{}} (Fig.~\ref{fig:teaser}(a), right), a framework and sharing platform that lets coding agents both write and follow such recipes.
The name follows the kitchen analogy: the experience that each lab accumulates is its secret sauce, which usually stays in that lab, and \ours{} opens it up so that other labs can reproduce it on their own robots.
In the source lab (Fig.~\ref{fig:teaser}(b), left), a coding agent develops a task and then turns what it has learned into a \emph{task skill}.
The task skill plays the role of the recipe: it describes how the task is solved, when this solution applies, and which failures occurred and how they were fixed, and it includes reference code.
Unlike skills for software agents~\cite{wang2023voyager,anthropic2025skills}, which are usually reused in the environment where they were written, a robot skill must hold on platforms with different sensors and physical capabilities, so it records when its strategy applies, not only what to do.
Each robot or simulator is described separately by an \emph{\envmcp{}}, which plays the role of the kitchen.
Named after the Model Context Protocol (MCP) through which software agents use external tools~\cite{anthropic2024mcp}, it tells the agent which interfaces the platform offers and what its operating limits are.
In the receiving lab (Fig.~\ref{fig:teaser}(b), right), a local coding agent plays the role of the cook: it adapts the skill to its own platform through that platform's \envmcp{}, producing a program that runs there without collecting demonstrations or training a model.
For most tasks, this program does not need to query the coding agent during execution, so it runs much faster than robot-use agents that consult the model at every step; for the few tasks that need it, \ours{} also allows the agent to step in at run time, acting as a robot-use agent guided by the adapted skill rather than starting from scratch. \ours{} is thus complementary to robot-use agents: they address how an agent operates a robot, whereas \ours{} addresses what experience the agent brings to it from other labs.

We evaluate \ours{} under an independent deployment protocol (Sec.~\ref{sec:setup}): a coding agent in a fresh context adapts a frozen skill without help from its authors, and the same agent developing the task from scratch serves as the baseline.
Experiments span sim-to-sim, sim-to-real, and real-to-real transfer across eight simulation platforms and two real robot embodiments.
Skills reduce adaptation time by 33.5--46.5\% and token use by 29.8--47.7\%, and raise mean test success from 41.1\% to 93.3\%, from 30.0\% to 89.4\%, and from 30.0\% to 94.4\%, respectively (Sec.~\ref{sec:exp-main}; Fig.~\ref{fig:teaser}(c)).

Skills also compare favorably with learned policies (Sec.~\ref{sec:exp-learning}).
On three RoboDojo-to-RoboSuite tasks, programs adapted with \ours{} succeed in every test trial at a total API cost of \$0.88.
The VLA $\pi_{0.5}$~\cite{intelligence2025pi_} and the WAM FastWAM~\cite{yuan2026fast}, trained on 1,000 demonstrations per task with up to 406 GPU-hours across the three tasks, reach at most 61.3\% mean success.
Under LIBERO-Plus perturbations~\cite{fei2025liberoplus}, \ours{} reaches 83.3\% mean success compared with at most 70.7\% for the learned policies.
Once distilled, a skill can also be adapted by a cheaper model: the open-weight DeepSeek V4.1 Flash lowers estimated adaptation cost by 73.9\% relative to GPT-6.1-sol while largely maintaining mean test success (Sec.~\ref{sec:exp-agents}), much as a chef's recipe can be followed by a home cook.

Along the way, we also observed that choices in distillation, such as when to freeze a skill, whether to distill it jointly across task instances, and how to order task variants, affect both cost and transfer (Sec.~\ref{sec:exp-principles}).
These choices echo familiar questions in model training, suggesting much room for better ways to distill skills.

This work validates a new possibility rather than proposing a method for distilling skills.
We do not claim that skills are universally better than weights; our results show clear advantages in the settings we study, which make skills a promising direction that merits substantial investment.
Nor do we prescribe a particular skill format or distillation procedure: the format and procedure we use are deliberately simple, and how best to organize and distill robot skills is an important open question~\cite{yang2026skillopt,zhang2026knowinagent}.
We therefore encourage the community to explore shifting the transfer of robot experience from weights to skills and to search for better ways to distill them, and we build \ours{} as an open robot skill platform to support this effort.

Our contributions are threefold.
\begin{itemize}
  \item We propose and validate a new possibility: transferring robot experience across labs and platforms through explicit, interpretable task skills distilled by coding agents, as a complement to model weights. We instantiate it in \ours{}, a framework that separates task skills from platform-specific \envmcp{}s.
  \item We establish an independent deployment protocol, evaluate transfer across simulators and physical robots, compare skill-based adaptation with learning-based policies and across adapting models, and report observations on how distillation choices affect cost and transfer.
  \item We develop the \ours{} sharing platform, which links versioned skills to reproduction records from independent deployments. We release the platform and the experimental skill packages as open source to support a community that uploads, downloads, adapts, and improves robot skills across laboratories and platforms.
\end{itemize}

\section{Related Work}
\label{sec:related}

\textbf{Agents for robotics.}
Early approaches use foundation models as agents outside the execution loop to plan subtasks~\cite{ahn2022can,huang2022inner} or generate control programs and geometric constraints~\cite{singh2022progprompt,liang2023code,huang2023voxposer,liu2024moka,huang2024rekep}.
In these methods, task knowledge resides in hand-designed prompts, primitive libraries, or constraint templates, and the underlying API is assumed to already work on the target robot, whereas much of the platform-specific development effort lies precisely in making it work.
Eureka~\cite{ma2024eureka} instead refines code from execution feedback in simulation, but outputs reward functions that require reinforcement learning and retains no reusable experience across tasks.
Recent work brings agentic loops closer to robot manipulation along three paths.
First, agents assist learned policies: RoboClaw~\cite{li2026roboclaw} uses a VLM to orchestrate VLA policies through MCP tools for data collection and long-horizon execution, while RoboCoEvo~\cite{qi2026robocoevo} writes failure-detection and recovery programs whose corrective demonstrations post-train a VLA.
Second, multimodal models enter the run-time control loop directly, whether by selecting visual action proposals~\cite{nasiriany2024pivot}, issuing semantic actions through embodiment-specific interpreters as in Show-Harness~\cite{chen2026show}, or acting as \emph{robot-use agents}~\cite{isola2026robotuse} that drive a robot arm directly, as on RoboDojo~\cite{zhang2026unexpected,yang2026astranomy,team2026systematically,wang2026justrua}.
Although effective zero-shot, keeping large models in the run-time loop incurs large latency and high per-episode token costs~\cite{yang2026astranomy} that hinder deployment.
Third, coding agents that iterate on code with execution feedback~\cite{yang2024swe,wang2025openhands} on software benchmarks~\cite{jimenez2024swe} can be applied directly to develop robot task programs, as in our no-skill baseline, in OpenRUA~\cite{chu2026openrua}, which gives an off-the-shelf coding agent only terminal access to ROS~2, and in concurrent single-robot skill evolution~\cite{xie2026explore}.
Most robot-use agents start every episode from scratch; JustRUA~\cite{wang2026justrua} finds that reusing experience in the run-time loop, for example through demonstrations or a self-built skill library, is not a free lunch: it changes how the model acts but does not clearly improve success and raises cost.
\ours{} instead targets reuse across labs and platforms: the experience gained while developing a task in one environment is distilled into a skill, which a coding agent in another lab adapts to a different robot, simulator, or scene before execution.
Across all these approaches, competence remains tied to setup-specific APIs, embodiment-bound weights, costly run-time reasoning, or single-platform programs, and the experience gained on one platform is not packaged for other developers to reuse.
\ours{} uses coding agents for both task development and skill adaptation, while remaining agnostic to the choice of agent and environment configuration;
its focus is on how the experience produced during agentic development can be distilled, shared, and reused across platforms.

\textbf{Skills and experience for agents.}
Without updating model weights, language agents can improve in text and code space by reflecting on failures~\cite{shinn2023reflexion}, extracting insights or workflows from past trajectories~\cite{zhao2024expel,wang2024agent}, and evolving prompts or skill documents from rollout feedback~\cite{agrawal2026gepa,yang2026skillopt}.
Early systems package such procedural know-how into reusable code libraries: Voyager~\cite{wang2023voyager} builds a growing library of executable skills in Minecraft, and LATM~\cite{cai2024large} has a strong model write tools that a lighter model reuses.
More broadly, agent skills~\cite{anthropic2025skills} have been widely adopted to distill experience into instructions and scripts that can be shared across users and loaded on demand across models, complementing the Model Context Protocol (MCP)~\cite{anthropic2024mcp}, which standardizes access to external tools and data.
A recent survey reviews how such skill libraries are built, verified, and maintained over time~\cite{li2026dynamicskills}.
Closest to our work, RoboSkill~\cite{xie2026explore} consolidates an embodied agent's execution records into skills that combine textual guidance with reusable code, and reuses them across tasks and agent models; KnowinAgent~\cite{zhang2026knowinagent} freezes skills refined through practice for bimanual manipulation.
In these works, skills are consumed in an environment that largely matches the one in which they were produced---the same game, the same task family, a standardized software stack, or, for RoboSkill, the same robot---so packaged code typically applies without structural modification.
In robotics, classical skill frameworks and task and motion planning~\cite{garrett2021integrated,mayr2023skiros2} are designed for reuse across tasks and robots, pairing modular primitives with formal preconditions that a planner can verify; this rigor, however, requires experts to hand-engineer the predicates, symbolic action models, and their grounding on each robot.
\ours{} takes a different point in this trade-off.
It separates platform-agnostic task skills from platform-bound \envmcp{}s, states applicability conditions in natural language, and leaves their verification to the adapting agent.
Experience distilled by one developer's agent on one platform can thus be adapted by another developer's agent, possibly running a different model, on a different platform.

\textbf{Knowledge sharing in robotics.}
The robotics community shares knowledge through modular software pipelines~\cite{liu2024ok}, datasets~\cite{o2024open,khazatsky2024droid}, and pretrained models~\cite{team2024octo,kim2024openvla}.
In modular pipelines, task code often depends on the hardware, camera setup, and tuning choices of the original platform.
RoboEarth~\cite{waibel2011roboearth,tenorth2013representation} shared task ``action recipes'' and matched their requirements to semantic robot descriptions. Its hand-modeled recipes assumed pre-built components and left the development process and failure modes implicit.
A related line of work transfers learned policies across platforms.
Generalist policies and VLAs~\cite{team2024octo,kim2024openvla,black2024pi_0,intelligence2025pi_} use multi-robot datasets~\cite{o2024open,khazatsky2024droid} to extend training beyond single-embodiment settings~\cite{chi2025diffusion,zhao2023learning,brohan2022rt,brohan2023rt}.
WAMs~\cite{ye2026world,yuan2026fast} build on pretrained video models to jointly predict future observations and actions. Some also use human video during pretraining~\cite{ye2026world,nvidia2026gr00t2}.
Visual rendering and augmentation can transfer policies across arms with similar workspaces without target fine-tuning~\cite{chen2024mirage,chen2024rovi}. For a new robot, camera setup, or scene, adaptation often still requires target demonstrations and GPU fine-tuning~\cite{team2024octo,kim2024openvla,black2024pi_0}.
Sim-to-real methods address the gap between the training simulator and physical hardware. Domain randomization exposes a policy to variations in visual appearance~\cite{tobin2017domain} or dynamics~\cite{peng2018sim,akkaya2019solving} during training, with the relevant variations specified in advance.
In these learned-policy approaches, task knowledge is encoded in model weights and is difficult to inspect directly.
\ours{} distills the experience behind a working solution into human-readable task skills that describe the strategy, its assumptions, and remedies for observed failures.
A coding agent can adapt the same skill to different target platforms using their respective \envmcp{}s without collecting target demonstrations or training a model.
Our experiments demonstrate this form of generalization across simulators, from simulation to real robots, and between real robots (Sec.~\ref{sec:exp-main}).

\section{\ours{}}
\label{sec:method}

\ours{} turns the experience that a coding agent gains while developing a robot task
into a skill that developers in other labs can adapt to their own robots (Fig.~\ref{fig:teaser}(b)).
We first formalize this transfer problem (Sec.~\ref{sec:formulation}).
We then introduce the two artifacts on which \ours{} is built (Sec.~\ref{sec:representation}):
\emph{task skills}, which capture platform-agnostic knowledge about a task,
and \emph{\envmcp{}s}, which describe a specific robot or simulator.
On the source platform, a coding agent develops the task and distills its experience into a task skill (Sec.~\ref{sec:distillation}).
On the target platform, a local coding agent binds this skill to the target \envmcp{}
and produces a program that executes the task (Sec.~\ref{sec:adaptation}).
Finally, the \ours{} platform hosts task skills and \envmcp{}s so that they can be shared across labs (Sec.~\ref{sec:platform}).

\subsection{Problem Formulation}
\label{sec:formulation}

We consider a source platform $\mathcal{P}_s$ on which a task has been developed,
and a target platform $\mathcal{P}_t$ on which a similar task must be deployed.
A platform $\mathcal{P}$ comprises an embodiment, a sensor configuration, a scene, and a software interface,
and may be simulated or real.
The two platforms may differ in any of these components.
Given a task skill $\mathcal{S}^{\text{task}}$ distilled on $\mathcal{P}_s$,
the \envmcp{} $\mathcal{E}_t$ of the target platform,
and a task description $d$,
a coding agent $\mathcal{A}$ produces a program
\begin{equation}
  \pi_t = \mathcal{A}(\mathcal{S}^{\text{task}}, \mathcal{E}_t, d)
\end{equation}
by iterating with execution feedback on $\mathcal{P}_t$.
We measure the cost of adaptation by the wall-clock time $T$, the number of tokens $K$ consumed by the agent and their monetary cost $C$,
and the number of user interactions $U$ with the agent,
and the quality of the result by the success rate $\mathrm{SR}(\pi_t)$ of the program on independent test trials and its execution time.
A task skill is useful if, compared with developing the task on $\mathcal{P}_t$ from scratch,
it reduces $T$, $K$, $C$, and $U$ while maintaining or improving $\mathrm{SR}(\pi_t)$,
without collecting data or training models.
Distilling a skill incurs an additional one-time cost on the source platform,
which we measure in the same terms when comparing distillation strategies (Sec.~\ref{sec:principles}).

\subsection{Task Skills and \Envmcp{}s}
\label{sec:representation}

\textbf{Why separate task skills and \envmcp{}s.}
A natural way to share experience would be to share complete programs, each written for a particular task on a particular platform.
With $N_{\text{task}}$ tasks and $N_{\text{plat}}$ platforms, however, this requires up to $N_{\text{task}} \times N_{\text{plat}}$ programs,
and the knowledge in each program is entangled with the interfaces of its platform.
\ours{} instead separates \emph{task skills}, which capture how a task is solved independently of any platform,
from \emph{\envmcp{}s}, which describe a particular platform independently of any task.
This requires only $N_{\text{task}} + N_{\text{plat}}$ artifacts:
each task skill is written once and adapted to any platform,
and each \envmcp{} is written once and reused for any task.
The Model Context Protocol~\cite{anthropic2024mcp} rests on the same argument for software agents:
instead of integrating every application with every tool separately, each application and each tool implements the protocol once.
The separation also assigns responsibility naturally:
the developer who solved a task is best placed to describe how it was solved,
while the developer who owns a platform is best placed to describe its interfaces and configuration.
Finally, it makes explicit what the adapting agent must do:
bind the platform-agnostic knowledge of the task skill to the concrete capabilities described by the \envmcp{}.
The resulting division mirrors that between skills and MCP in software agents:
the \envmcp{} gives the agent access to what the platform can do,
while the task skill teaches it how to use these capabilities to accomplish the task.

\begin{figure}[t]
  \centering
  \newcommand{\anahead}[1]{{\sffamily\bfseries\color{RBTeal}\textls[60]{\MakeUppercase{#1}}}\par\vspace{1pt}}
  \newcommand{\anagap}{\par\vspace{4pt}}
  \colorlet{anaA}{RBMark!28}\colorlet{anaB}{RBTeal!22}
  \newcommand{\hla}[1]{\begingroup\sethlcolor{anaA}\hl{#1}\endgroup}
  \newcommand{\cla}[1]{\begingroup\setlength{\fboxsep}{1pt}\colorbox{anaA}{#1}\endgroup}
  \newcommand{\hlb}[1]{\begingroup\sethlcolor{anaB}\hl{#1}\endgroup}
  \newcommand{\clb}[1]{\begingroup\setlength{\fboxsep}{1pt}\colorbox{anaB}{#1}\endgroup}
  \newcommand{\cl}[2]{\noindent\hspace*{#1em}\texttt{#2}\par}
  \tcbset{anabox/.style={enhanced, colback=white, colframe=RBLine, boxrule=0.5pt, sharp corners,
      colbacktitle=RBTint, coltitle=RBInk, fonttitle=\sffamily\bfseries\scriptsize,
      left=4pt, right=4pt, top=3pt, bottom=3pt, equal height group=anatomy,
      fontupper=\scriptsize\color{RBInk}\setlength{\parskip}{2.5pt}\setlength{\parindent}{0pt}\raggedright}}
  \begin{tcolorbox}[anabox, nobeforeafter, width=0.355\linewidth, title={Task skill \textnormal{(General Pick-and-Place)}}]
    \anahead{Applies when}
    The object can be localized, two finger contacts are accessible, and the destination has clearance for the object and gripper.
    \anagap
    \anahead{Strategy}
    \textbf{Grasp.} A long object lying on the table is grasped across its short axis near the middle of its body. \hla{An upright bottle or can is approached from the side near mid-height.}

    \textbf{Placement.} \hlb{For supported placement, lower the object to the desired support before opening the gripper. For a drop into a container, set the release height from the lip.}
    \anagap
    \anahead{Failures and fixes}
    \textbf{Empty grasp.} Compare the measured aperture with the empty-gripper reference. After a confirmed miss, return to an observation pose and plan a bounded reacquisition.
  \end{tcolorbox}\hfill
  \begin{tcolorbox}[anabox, nobeforeafter, width=0.27\linewidth, title={\Envmcp{} \textnormal{(RoboSuite Panda)}}]
    \anahead{Interface}
    \texttt{observe(rgb=True)}\\ TCP pose, joint state, and RGB with intrinsics \texttt{K} and \texttt{T\_world\_camera}.

    \texttt{step(action)}\\ World-frame position (m), rotation vector (rad), gripper command ($-1$ opens, $+1$ closes).

    \texttt{move\_pose(...)}\\ Approaches a target pose using measured TCP feedback, within given tolerances.

    \texttt{joint\_limits()}, \texttt{fk(q)}
    \anagap
    \anahead{Conventions}
    OpenCV camera frames; meters and radians.
  \end{tcolorbox}\hfill
  \begin{tcolorbox}[anabox, nobeforeafter, width=0.355\linewidth, title={Adapted program \textnormal{(excerpt)}}]
    \cl{0}{def plan(ctx):}
    \cl{1}{source, target = ctx.prompts[:2]}
    \cl{1}{item\_id = ctx.best(source)["id"]}
    \cl{1}{height = ctx.height(item\_id,}
    \cl{4}{OBJECT\_HEIGHT\_PRIOR\_M)}
    \cl{1}{...}
    \cl{1}{relation = None \ \# top approach}
    \cl{1}{\cla{if SIDE\_GRASP:}}
    \cl{2}{\cla{relation = ctx.side\_approach(}}
    \cl{4}{\cla{item\_id, height)}}
    \cl{1}{cycle = ctx.cycle(}
    \cl{2}{object=obj,}
    \cl{2}{destination=destination,}
    \cl{2}{relation=relation,}
    \cl{2}{\clb{release=RELEASE})}
    \cl{1}{return ctx.make\_plan([cycle])}
  \end{tcolorbox}
  \caption{\textbf{An example of the artifacts in \ours{}.}
  Excerpts from the General Pick-and-Place task skill (Appendix~\ref{app:skill-example}), the RoboSuite Panda \envmcp{} (Appendix~\ref{app:env-example}), and a program adapted from the skill.
  The task skill states how to solve the task without naming a platform, and the \envmcp{} states what one platform offers without naming a task.
  The adapting agent combines the two: matching colors mark rules in the skill and the program lines that apply them, with task-specific values such as the grasp type and release mode set by the agent.
  This is one example and not a prescribed format.}
  \label{fig:anatomy}
\end{figure}

\textbf{Task skills.}
A task skill $\mathcal{S}^{\text{task}}$ captures platform-agnostic knowledge about how to solve a task.
It conveys the task strategy, including the stages of the solution and key decisions such as how to select a grasp.
It also records the conditions under which the strategy applies, such as the need for depth observations or a parallel-jaw gripper,
and the failure modes observed during development, along with their symptoms, diagnosed causes, and remedies.
Reference code illustrates how the strategy uses the capabilities exposed by the \envmcp{}
and gives the agent a starting point for adaptation.
This information can be expressed in prose, in code, or across both (Fig.~\ref{fig:anatomy} shows an excerpt).
This organization is one simple instantiation: we do not claim that each component is necessary or that this format is optimal, and how best to organize robot skills is left open.

\textbf{\Envmcp{}s.}
An \envmcp{} $\mathcal{E}_{\mathcal{P}}$ is bound to a specific platform $\mathcal{P}$;
we write $\mathcal{E}_s$ and $\mathcal{E}_t$ for the \envmcp{}s of $\mathcal{P}_s$ and $\mathcal{P}_t$.
Analogous to an MCP server, it acts as a contract between the agent and the platform.
It exposes the platform's capabilities at a level of abstraction suitable for writing task logic,
such as obtaining an RGB-D observation, reading joint and gripper state, moving the end effector to a pose, or closing the gripper,
and documents their conventions, such as coordinate frames, units, and failure behavior.
It also describes the characteristics and operating boundaries of the platform that affect how tasks should be solved,
such as camera placement and calibration, the reachable workspace, and the speed and force limits of the controller.

\textbf{Relation to standard MCP.}
We use the term MCP in a broad sense, and an \envmcp{} differs from a standard MCP server in three respects.
First, it need not implement the MCP specification:
any interface through which the agent and the program can operate the platform, such as a Python module, qualifies.
Second, beyond tool definitions, it describes the platform's characteristics and operating boundaries,
which the agent needs in order to check a skill's applicability conditions.
Third, its interfaces are used not only by the agent during adaptation
but also by the resulting program during rollout, which calls them directly.
\Envmcp{}s are provided by users for their own platforms, typically written once by the platform's developers,
often with the help of a coding agent.
We provide example \envmcp{}s for RoboDojo, RoboSuite, RLBench, RoboCasa, LIBERO, and the ARX LIFT3 and NERO robots on \ours{};
one is shown in Appendix~\ref{app:env-example}.

\subsection{Skill Distillation from Agentic Development}
\label{sec:distillation}

We use a deliberately simple distillation procedure: our aim is to show that distilled skills transfer, not to propose an optimal distillation method, and we expect better procedures to emerge from future work.

\textbf{Development as a source of experience.}
On the source platform (source lab in Fig.~\ref{fig:teaser}(b)), a coding agent develops the task through an iterative loop:
it writes code against the \envmcp{} $\mathcal{E}_s$,
executes it in simulation or on hardware,
observes the outcome through logs, images, and success signals,
and revises the code.
This loop naturally exposes the knowledge we aim to capture.
Successful iterations show which strategies worked in the observed attempts;
failed iterations can reveal the assumptions these strategies depend on and the ways in which they break;
and the revisions between them record how failures are diagnosed and addressed.
Much of this knowledge never appears in the final code,
which records only the solution and not the path that led to it.
The agent's session and logs record this path and provide the source material for distillation.

\textbf{Distillation procedure.}
In our instantiation, once development reaches the distillation point, by default the first success on the source task (Sec.~\ref{sec:exp-early}),
the agent distills its experience into a task skill in the following steps:
\begin{enumerate}
  \item \emph{Collect experience.} The agent gathers its development session, including the code versions it produced,
        the execution logs and success signals of each attempt, and any notes from the developer.
  \item \emph{Extract the strategy.} From the final working solution, the agent identifies the stages of the task and the key decisions,
        and describes them independently of the source platform's interfaces.
  \item \emph{Extract failure modes.} From failed attempts and the revisions that followed them,
        the agent identifies observed failures, their likely causes, and the outcomes of attempted fixes.
  \item \emph{Derive applicability conditions.} The agent lists the capabilities, observations, and assumptions the strategy depends on,
        including those it only discovered through failures.
  \item \emph{Abstract the reference code.} The agent rewrites the final code against \envmcp{} capabilities,
        removing constants and calls specific to the source platform.
  \item \emph{Review.} The developer optionally reviews the skill,
        for example highlighting important failure cases the agent missed or correcting inaccurate summaries.
\end{enumerate}

\textbf{Separating task knowledge from platform details.}
A central requirement of distillation is to separate what holds across platforms from what is specific to $\mathcal{P}_s$.
The agent is instructed to express the strategy in terms of task-level quantities, such as object-relative grasp poses and grasp approach directions,
rather than platform-specific ones, such as joint configurations or pixel coordinates,
and to refer interface calls to the \envmcp{} rather than hard-coding them.
The reference code is therefore written against the abstract capabilities exposed by \envmcp{}s,
which allows it to be rebound to a different platform during adaptation.

\subsection{Skill Adaptation and Deployment}
\label{sec:adaptation}

\textbf{Inputs.}
On the target platform (receiving lab in Fig.~\ref{fig:teaser}(b)), the local coding agent receives three inputs:
the \envmcp{} $\mathcal{E}_t$, which defines the interfaces and configuration of the target robot or simulator;
the task skill $\mathcal{S}^{\text{task}}$ downloaded from \ours{};
and a task description $d$.
The \envmcp{} is provided by the developer of the target platform;
example \envmcp{}s for common simulators and robots are available on \ours{} and can serve as starting points.

\textbf{Adaptation procedure.}
The agent adapts the skill in the following steps:
\begin{enumerate}
  \item \emph{Check applicability.} The agent compares the applicability conditions of the skill
        against the capabilities and configuration described in the \envmcp{},
        and lists the conditions that are met, unmet, or uncertain.
  \item \emph{Plan the adaptation.} For each stage of the strategy, the agent decides whether to reuse it directly,
        adapt it to the capabilities and observations of $\mathcal{P}_t$, or re-implement it,
        focusing its effort on stages affected by unmet conditions.
  \item \emph{Rebind the reference code.} The agent rewrites the reference code against the target \envmcp{},
        mapping each capability to the corresponding target interface.
  \item \emph{Iterate with feedback.} The agent executes the program, compares any failures against the recorded failure modes,
        applies the documented remedies where they match, and diagnoses new failures otherwise.
\end{enumerate}
When a condition is unmet, the agent does not simply discard the affected part of the skill:
the strategy and failure modes still indicate what that part was meant to achieve,
which guides the design of a replacement suitable for the target.
For example, a strategy that relies on a wrist-mounted camera may need a different viewpoint-selection step
when only a fixed overhead camera is available.
Throughout, the recorded failure modes let the agent anticipate and diagnose problems
instead of rediscovering them through trial and error.
On real hardware, physical attempts are supervised by the developer for safety.
The adaptation prompt is given in Appendix~\ref{app:prompts}.

\textbf{Rollout.}
Adaptation produces a task program that is then executed on the target platform.
The program calls the target \envmcp{} directly and can invoke the coding agent during rollout if needed,
for example to recover from an unexpected failure.
In our experience, most tasks run successfully without invoking the coding agent during rollout.
For the controlled comparisons in Sec.~\ref{sec:setup}, we run the resulting programs without coding-agent calls during rollout,
so that runtime agent involvement does not affect comparisons of execution time or adaptation token consumption.

\subsection{The \ours{} Platform}
\label{sec:platform}

\ours{} hosts three kinds of artifacts (center of Fig.~\ref{fig:teaser}(b)):
task skills; \envmcp{}s for common simulators and robots;
and reproduction records uploaded by developers who deploy a skill on their own platforms.
A typical workflow is as follows.
A developer who has solved a task distills a task skill and uploads it together with metadata about the source platform.
A developer who wants to solve a similar task searches \ours{} for relevant task skills,
downloads the selected skill and the \envmcp{} for their own platform, or writes one if none exists,
and adapts the skill with their local coding agent.
After deployment, they upload a reproduction record describing their platform, the adaptation cost, the outcome, and any new failure modes.
Reproduction records are linked to the skill and accumulate execution evidence over time,
indicating on which platforms and under which conditions it has been deployed successfully.
They help future developers judge whether a skill is likely to work on their own platform,
and provide the experience needed to improve skills through deployment feedback.

\textbf{Open source and community.}
\ours{} is an academic, community-oriented open-source project.
We release the platform and the skill packages used in our experiments under the permissive Apache License 2.0;
skills contributed by the community carry the license chosen by their authors.
Anyone is welcome to upload skills, download and adapt them, and contribute reproduction records, including failed deployments,
and every contribution remains attributed to its author.
The goal of \ours{} is to benefit the robotics community as a whole:
experience gained in one lab should help developers everywhere.
We will continue to maintain \ours{} and aim to make uploading and adapting skills as easy as possible.

\section{Experiments}
\label{sec:experiments}

We design experiments to answer the following questions:
\textbf{(Q1)}~Can robot development experience be distilled into skills that transfer across simulators and robots,
in sim-to-sim, sim-to-real, and real-to-real settings?
\textbf{(Q2)}~How does skill-based adaptation compare with learning-based adaptation?
\textbf{(Q3)}~Can a distilled skill be adapted equally well by a cheaper, open-weight model?
\textbf{(Q4)}~What does the distillation process reveal about the cost and transferability of skills?

\subsection{Experimental Setup}
\label{sec:setup}

\begin{figure}[t]
  \centering
  \includegraphics[width=\linewidth]{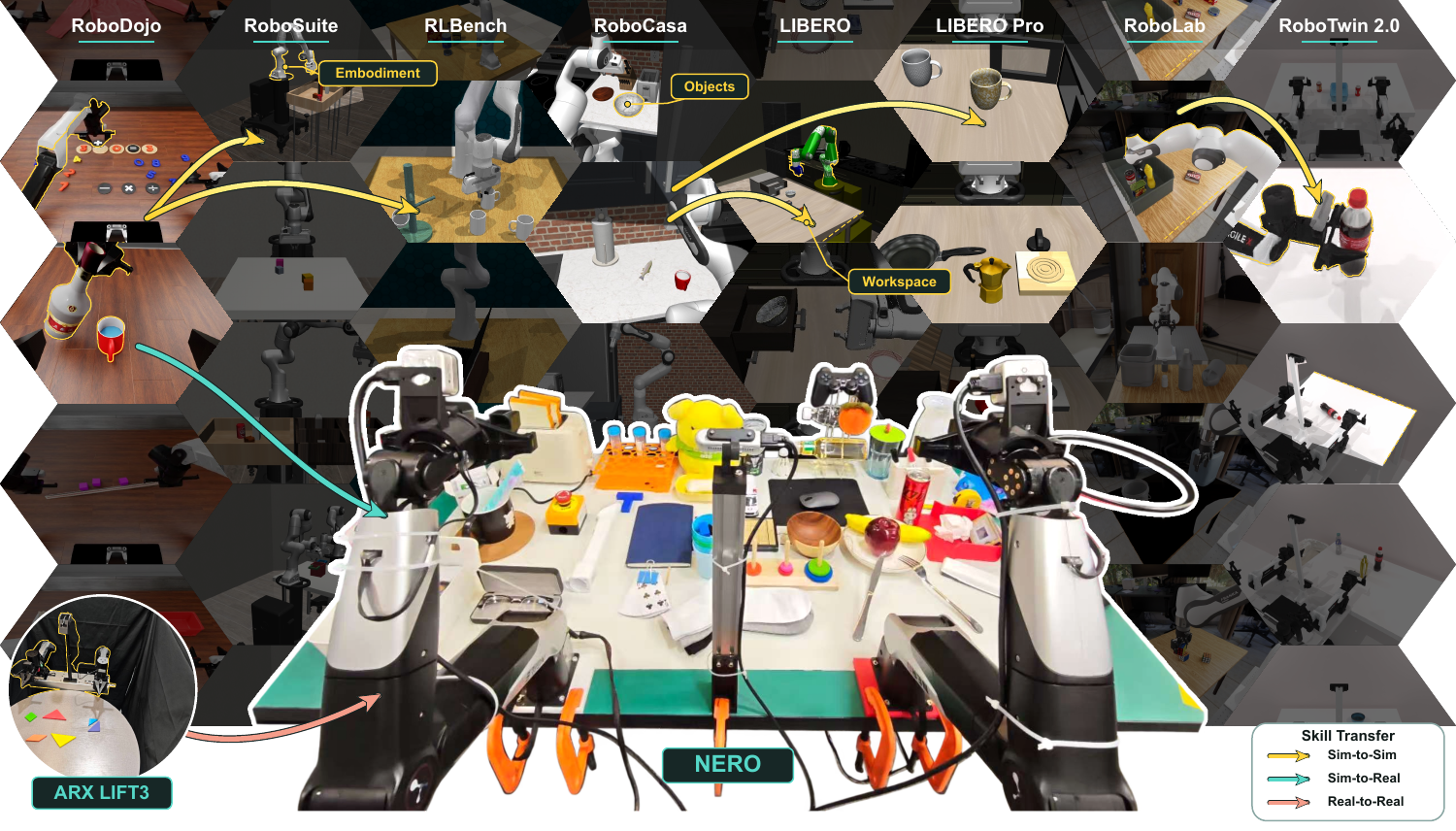}
  \caption{\textbf{Cross-platform skill transfer in our experiments.}
    The arrows point from the source platform to the target platform where
    the skill is adapted. Yellow indicates sim-to-sim, teal sim-to-real,
    and coral real-to-real transfer. The representative images show how
    embodiment, camera configuration, objects, and workspaces can differ
    along a single route. Each NERO experiment uses one arm.}
  \label{fig:skill-transfer}
\end{figure}

\textbf{Platforms.}
The main transfer experiments use five simulation benchmark environments:
\emph{RoboDojo}~\cite{chen2026robodojo},
\emph{RoboSuite}~\cite{zhu2020robosuite},
\emph{RLBench}~\cite{james2020rlbench},
\emph{RoboCasa}~\cite{nasiriany2024robocasa}, and
\emph{LIBERO}~\cite{liu2023libero}.
The human-guidance study in Sec.~\ref{sec:exp-guidance} additionally uses
\emph{LIBERO-PRO}~\cite{zhou2025libero}, a variant of LIBERO designed
for robustness evaluation. Figure~\ref{fig:skill-transfer} shows the
transfer routes in the main experiments and the distillation studies.
Table~\ref{tab:settings} summarizes the differences of platforms used in the main transfer settings.
In RoboDojo, we use a simulated dual-arm ARX X5 with a 14-dimensional
joint and gripper action interface and RGB views from the head and both
wrists. In RoboSuite and RLBench, we use single-arm Franka Panda
configurations in MuJoCo and CoppeliaSim, respectively. RoboCasa provides
the source kitchen manipulation tasks. In LIBERO and LIBERO-PRO, we use
a fixed-base Panda with two RGB views, proprioceptive observations, and
a seven-dimensional action interface.
For sim-to-real transfer, we adapt skills distilled in RoboDojo to an
AgileX NERO setup. For real-to-real transfer, we adapt skills distilled
on an ARX LIFT3 mobile dual-arm platform to the same NERO setup. The target \envmcp{}
specifies the observations, calibration information, robot configurations, and
control interfaces available to the agent. On each target platform,
the with-skill and without-skill conditions have access to the same
resources.

\begin{table}[t]
  \centering
  \caption{\textbf{Main transfer settings.}
    The table lists the major differences between each source and target.
    \emph{Backend} denotes the simulation software stack.
    \emph{Scene} refers to workspace layout, background appearance,
    and lighting. Embodiment, camera configuration, and manipulated
    objects are listed separately. Multiple differences may occur
    together within a transfer setting.}
  \label{tab:settings}
  \small
  \setlength{\tabcolsep}{8pt}
  \renewcommand{\arraystretch}{1.16}
  \begin{tabular}{@{}cccc@{}}
    \toprule
    Transfer type & Source & Target & Major differences \\
    \midrule
    \multirow{3}{*}{Sim-to-sim}
      & RoboDojo & RoboSuite & backend, embodiment, cameras, scene, task \\
      & RoboDojo & RLBench   & backend, embodiment, cameras, scene, task \\
      & RoboCasa & LIBERO    & embodiment, cameras, scene, task \\
    \addlinespace[2.5pt]
    Sim-to-real
      & RoboDojo  & NERO & sim$\to$real, embodiment, cameras, objects \\
    \addlinespace[2.5pt]
    Real-to-real
      & ARX LIFT3 & NERO & embodiment, cameras, scene \\
    \bottomrule
  \end{tabular}
\end{table}

\textbf{Distillation and freezing.}
On the source platform, the coding agent develops a task program by
executing it and revising the code in response to the observed outcomes.
By default, source-side development stops at the first episode that
satisfies the source task's success criterion. The agent then distills
the experience accumulated through that episode into a task skill and
freezes the resulting package (Sec.~\ref{sec:exp-early}).
Each target run that uses this skill starts from the same frozen package.
(Sec.~\ref{sec:exp-principles} specify any alternative freeze points
or acceptance criteria.)

\textbf{Independent deployment protocol.}
Each target adaptation run starts in a fresh coding-agent context.
In the with-skill condition, the agent receives the frozen skill, the
target \envmcp{}, and the task description. Unless otherwise specified,
we use Codex with \texttt{gpt-6.1-sol} at high reasoning effort.
Sec.~\ref{sec:exp-agents} examines the choice of adapting model.
On real hardware, both conditions use the same low-level hardware
interfaces, perception services, configuration, and calibration.
The agent is not allowed to consult earlier tasks, historical run logs, or existing
task code on the target machine. The experimenter issues the task
request, responds when the agent asks for input, supervises physical
execution, and judges task outcomes on the real robot. During target
adaptation, the experimenter does not edit the code. We withhold
task-specific solution hints (except in the human-guidance condition in
Sec.~\ref{sec:exp-guidance}, where we add a brief object description only
to the initial source-task prompt). Appendix~\ref{app:prompts} gives an example adaptation
prompt, and Appendix~\ref{app:protocol} describes the deployment protocol.

\textbf{Baseline.}
In the \emph{without-skill} condition, the same coding agent develops
the target program from scratch, as a robot-use agent without transferred
experience would~\cite{chu2026openrua}. It receives the same target \envmcp{},
task description, and adaptation budget as in the with-skill condition.
Within each simulation batch, the two conditions also use the same
development seeds and initial states. This comparison measures the effect
of providing the transferred skill under matched target-side conditions.

\textbf{Target stopping criteria and evaluation.}
In both conditions, target adaptation stops the first time the program
successfully completes the full target task. In simulation, the
simulator's native success signal determines whether the task has been
completed. On real hardware, the experimenter judges whether the program
has achieved the task goal. At this first success, we freeze the target
code and configuration. We then evaluate the frozen program on
independent test trials. Only these test trials contribute to the
reported success rate.
For the main transfer results in Table~\ref{tab:per-task}, we evaluate
each task on five independent test trials in RoboSuite, RLBench, and
NERO, and on ten in LIBERO. For general pick-and-place (\emph{Gen PnP})
on NERO, we run five trials for each of eight objects, giving 40 trials
per condition. Within each simulation batch, both conditions use the
same test seeds and initial states. The individual distillation studies
report their own acceptance criteria and test sample sizes.
To better measure the effects of skill distillation and adaptation, we use a
common test protocol unless otherwise specified.
The coding agent may be called at most once before rollout to set
episode-specific parameters from the initial observation, and the frozen
program runs the entire rollout without agent intervention
(Appendix~\ref{app:protocol}).

\textbf{Metrics.}
We report six metrics covering target adaptation and subsequent testing.

\begin{enumerate}

  \item \emph{User interactions} (UI) is the number of messages the
  experimenter sends to the coding agent during adaptation, including
  the initial task request. Both conditions use the same counting convention.

  \item \emph{Adaptation time} (s) is the wall-clock time from dispatch
    of the task request to the first successful completion of the full
    target task.

  \item \emph{Token consumption} is the total number of input and output
    tokens consumed during adaptation.

  \item \emph{Cost} (USD) is the monetary cost of these tokens calculated through official prices.

  \item \emph{Success rate} (SR) is the fraction of independent test
    trials in which the frozen program completes the full task. We use
    the same task-success criterion as during adaptation.

  \item \emph{Execution time} (s) is the mean duration of successful
    test episodes. We report N/A when no test episode succeeds. This
    metric describes completion time conditional on success and is
    interpreted alongside SR.
\end{enumerate}

Adaptation time, token consumption, and monetary cost cover the target
adaptation period. The distillation studies report source-side costs
separately. For the main transfer summary in Table~\ref{tab:main}, we
give equal weight to each reported task group within a transfer type.
For \emph{Gen PnP}, we first compute SR over all 40 trials and then use
that group-level SR in the average.

\subsection{Cross-Platform Transfer (Q1)}
\label{sec:exp-main}

\begin{table}[t]
  \centering
  \caption{\textbf{Summary of cross-platform transfer.}
    Each task group receives equal weight within its transfer setting.
    For general pick-and-place (Gen PnP), SR is pooled over 40 trials
    before averaging across groups. Parentheses show changes in adaptation time and token use relative to
    the no-skill baseline.
    Table~\ref{tab:per-task} in Appendix~\ref{app:results} gives
    the per-task results.}
  \label{tab:main}
  \small
  \setlength{\tabcolsep}{7.5pt}
  \renewcommand{\arraystretch}{1.16}
  \begin{tabular}{@{}cccccc@{}}
    \toprule
    Type (\# groups) & Method & Adapt. time (s) $\downarrow$ &
    Tokens (M) $\downarrow$ & Cost (\$) $\downarrow$ & SR (\%) $\uparrow$ \\
    \midrule
    \multirow{2}{*}{Sim-to-sim (9)}
      & w/o skill & 831 & 3.50 & 0.80 & 41.1 \\
      & \ours{} & \textbf{553} {\scriptsize($-$33.5\%)} &
        \textbf{1.83} {\scriptsize($-$47.7\%)} & \textbf{0.44} & \textbf{93.3} \\
    \addlinespace[2.5pt]
    \multirow{2}{*}{Sim-to-real (4)}
      & w/o skill & 1217 & 6.34 & 1.25 & 30.0 \\
      & \ours{} & \textbf{651} {\scriptsize($-$46.5\%)} &
        \textbf{3.57} {\scriptsize($-$44\%)} & \textbf{0.73} & \textbf{89.4} \\
    \addlinespace[2.5pt]
    \multirow{2}{*}{Real-to-real (4)}
      & w/o skill & 1217 & 6.34 & 1.25 & 30.0 \\
      & \ours{} & \textbf{672} {\scriptsize($-$45\%)} &
        \textbf{4.45} {\scriptsize($-$30\%)} & \textbf{0.94} & \textbf{94.4} \\
    \bottomrule
  \end{tabular}
\end{table}

Across the nine sim-to-sim task pairs, providing a source skill raised
mean test success from 41.1\% to 93.3\% and reduced mean adaptation time
by 33.5\%, token consumption by 47.7\%, and monetary cost by 45.2\%
(Table~\ref{tab:main}).

Both real-robot settings used NERO as the target and report identical
no-skill baseline results for each of the four task groups
(Table~\ref{tab:per-task}). With skills distilled in RoboDojo, mean
success rose from 30.0\% to 89.4\%. Mean adaptation time fell by 46.5\%,
token consumption by 44\%, and cost by 42\%. Each group averaged one
user interaction with a skill. Without a skill, the group means ranged
from 2 to 3.875 interactions. With skills distilled on ARX LIFT3, mean
success on NERO rose from 30.0\% to 94.4\%, while adaptation time fell
by 45\%, token consumption by 30\%, and cost by 25\%. Successful
executions were faster in three of the four groups: Gen PnP,
push-then-grasp, and Push T.

\textbf{Reliability after the first success.}
In both simulation and real-robot experiments, the first successful
completion of the full target task ended adaptation. We measured
reliability on subsequent independent trials. Across the 13 sim-to-sim
and sim-to-real task groups, the no-skill baseline succeeded in fewer
than half of the test trials in eight groups and in at most 60\% of
trials in 12 groups. With a skill, test success reached at least 80\%
in 11 of the 13 groups. On PushButtons, for example, both conditions
reached a first success, but the program developed from scratch then
succeeded in only one of five test trials, whereas the program adapted
with a skill succeeded in all five. On
\texttt{load\_mug\_and\_close\_microwave}, the corresponding test
results were 1/10 and 10/10. A first success alone therefore says little
about whether a program will keep working.

\begin{takeaway}{From scratch, an agent can make a task work once, but the program it writes is brittle. The main value of a skill is reliability, not only saved time.}
Every program developed from scratch had completed its task once, yet in 8 of 13 task groups it then failed more than half of the test trials.
With a skill, test success reached at least 80\% in 11 of the 13 groups, and adaptation time and token use also fell.
\end{takeaway}

\textbf{Which experience transfers.}
In sim-to-real Gen PnP, none of the eight target objects appeared in
the source simulation. The skill supplied a common sequence for locating
the object, approaching it, confirming the grasp, and placing it.
The target program adapted the grasp point, approach direction, and
gripper opening to each object's geometry and initial pose.
Across the 40 trials per condition, success rose from 24/40 (60\%) to
39/40 (97.5\%). Mean adaptation time fell by 27\% and token consumption
by 53\%. Mean execution time fell from 130\,s to 58\,s. For this
metric, each object with at least one successful trial receives equal
weight. Seven objects contributed to the baseline mean and all eight
contributed to the with-skill mean.

The other three sim-to-real groups were push-then-grasp (listed as
Non-prehensile in Table~\ref{tab:per-task}), Pour water, and Push T.
The baseline succeeded in one of five trials in each group. With a
skill, the programs succeeded in 5/5, 5/5, and 3/5 trials, respectively.
Pushing reused rules for choosing a contact point and direction from
the object's observed state. Pouring reused rules for maintaining the
grasp while controlling tilt. Adaptation time, token consumption, and
cost fell in all three groups. Among them, only Push T also showed
shorter execution time on successful trials, from 613\,s to 76\,s.

\textbf{Composition of general skills.}
The push-then-grasp task illustrates how skills distilled in RoboDojo (Appendix~\ref{app:source}) can work together on NERO.
The \emph{push} skill moves the object into reach. The program then takes a fresh observation, updates the object's pose, and checks whether the \emph{pick} skill can proceed.
The hand-off carries over as a rule for when to observe and when to grasp, with the actual grasp chosen from observations on the target robot.
Across the three transfer settings, starting from a skill reduced the average time and token use needed to reach first success and yielded programs that succeeded more often on independent trials.
\begin{takeaway}{What transfers is task logic, not trajectories.}
Skills distilled in simulation raised real-robot success from 30.0\% to 89.4\% without real-world demonstrations, including on eight objects never seen in the source (60\% to 97.5\%).
The skill supplies the operation sequence, contact rules, and checks, and the target program derives grasps and poses from its own observations.
\end{takeaway}

\subsection{Comparison with Learning-Based Adaptation (Q2)}
\label{sec:exp-learning}

\begin{table}[t]
  \centering
  \caption{\textbf{Comparison with learning-based adaptation.}
  (a)~Learning-based policies are trained on 1,000 RoboSuite demonstrations per task, starting either from the base checkpoint or from a checkpoint first trained on the corresponding RoboDojo source task (+ RoboDojo).
  Demos, GPU-h, and Cost are totals over the three tasks and cover target-side training only. \ours{} uses no demonstrations or training, and its cost is the API cost of adaptation.
  (b)~All methods are developed on LIBERO and tested directly under the LIBERO-Plus perturbations without further training or adaptation.
  SR is the success rate on independent test trials, and Mean weights tasks equally.}
  \label{tab:learning}
  \small
  \setlength{\tabcolsep}{4pt}

  \textit{(a) Cross-platform adaptation: RoboDojo $\rightarrow$ RoboSuite}\par\smallskip
  \begin{tabular*}{0.88\linewidth}{@{\extracolsep{\fill}}lrrrrrrr@{}}
    \toprule
    & \multicolumn{3}{c}{Target-side cost} & \multicolumn{4}{c}{SR (\%)} \\
    \cmidrule(lr){2-4}\cmidrule(l){5-8}
    Method & Demos & GPU-h & Cost (\$) & NutAssembly & Stack & PickPlace & Mean \\
    \midrule
    $\pi_{0.5}$          & 3,000 & 336.2 & 191.61 & 32.0 & 98.0 & 54.0 & 61.3 \\
    \quad + RoboDojo     & 3,000 & 336.4 & 191.77 & 38.0 & 96.0 & 30.0 & 54.7 \\
    FastWAM              & 3,000 & 405.7 & 229.91 & 27.0 & 90.0 & 43.0 & 53.3 \\
    \quad + RoboDojo     & 3,000 & 400.1 & 226.72 & 29.0 & 92.0 & 40.0 & 53.7 \\
    \midrule
    \ours{}              & \textbf{0} & \textbf{0} & \textbf{0.88} & \textbf{100.0} & \textbf{100.0} & \textbf{100.0} & \textbf{100.0} \\
    \bottomrule
  \end{tabular*}

  \vspace{10pt}
  \textit{(b) Generalization under perturbations: LIBERO $\rightarrow$ LIBERO-Plus}\par\smallskip
  \begin{tabular*}{0.88\linewidth}{@{\extracolsep{\fill}}lrrrr@{}}
    \toprule
    & \multicolumn{4}{c}{SR (\%)} \\
    \cmidrule(l){2-5}
    Method & Moka Pots & Plate Push & Drawer \& Bowl & Mean \\
    \midrule
    $\pi_{0.5}$          & 58.8 & 74.8 & 78.4 & 70.7 \\
    FastWAM              & 46.6 & 70.0 & 64.8 & 60.5 \\
    \midrule
    \ours{}              & \textbf{85.0} & \textbf{80.0} & \textbf{85.0} & \textbf{83.3} \\
    \bottomrule
  \end{tabular*}
\end{table}

\textbf{Setup.}
We compare \ours{} with two representative learning-based approaches,
the VLA $\pi_{0.5}$~\cite{intelligence2025pi_} and the WAM FastWAM~\cite{yuan2026fast} (Table~\ref{tab:learning}).
Each learning-based policy is trained to convergence on each task.

The first comparison measures cross-platform adaptation on the three RoboDojo $\rightarrow$ RoboSuite task pairs from Sec.~\ref{sec:exp-main}.
Each learning-based policy is trained with 1,000 official demonstrations per target task.
We consider two initializations. The first starts from the base checkpoint.
The second first trains on the corresponding RoboDojo source task and then fine-tunes on the RoboSuite task, which mirrors the source-to-target transfer in \ours{}.
We report target-side training compute and its cost at \$0.57 per GPU-hour, excluding demonstration collection.
\ours{} adapts the frozen RoboDojo skills without demonstrations or training.

The second comparison measures generalization under distribution shift on three LIBERO tasks: Moka Pots, Plate Push, and Drawer \& Bowl.
The learning-based policies are trained on about 30 LIBERO demonstrations per task, and \ours{} distills its skills on the same LIBERO tasks.
All methods are then tested directly on LIBERO-Plus~\cite{fei2025liberoplus} without further training or adaptation.
LIBERO-Plus perturbs the camera viewpoint, robot initial state, language instruction, lighting, background texture, sensor noise, and object layout.

\textbf{Results.}
On RoboSuite, \ours{} succeeds on every test trial across the three tasks at a total API cost of \$0.88.
The strongest learning-based baseline, $\pi_{0.5}$ trained from its base checkpoint, reaches 61.3\% mean success after 3,000 demonstrations and 336 GPU-hours (\$192).
The learning-based policies perform well on Stack (90--98\%) but stay at or below 54\% on NutAssembly and PickPlace.
Initializing from RoboDojo source training does not close this gap.
It changes mean success by $-6.7$ percentage points for $\pi_{0.5}$ and $+0.3$ for FastWAM, while target fine-tuning uses about as much compute as training from the base checkpoint.
Source training adds further compute and cost on top of target fine-tuning, so the end-to-end cost of this initialization exceeds that of training from the base checkpoint.
In contrast, experience from the same RoboDojo source tasks, distilled into explicit skills, lets \ours{} succeed on the target tasks without any demonstrations.

Under the LIBERO-Plus perturbations, the explicit programs written by \ours{} generalize better than both learned policies.
\ours{} reaches 83.3\% mean success, compared with 70.7\% for $\pi_{0.5}$ and 60.5\% for FastWAM, and does best on all three tasks.
The learning-based policies are sensitive to specific shifts.
For example, $\pi_{0.5}$ falls to 12.0\% on Moka Pots under layout changes, and FastWAM falls below 6\% on every task under viewpoint changes.

One possible explanation is that learned weights entangle the task with the observations and dynamics seen during training, so a new platform or a perturbed scene requires much of the policy to be relearned.
An explicit skill instead keeps task rules that remain valid across simulators and scene changes, while the adapted program perceives the current scene at run time.
\begin{takeaway}{The same source experience transferred as a skill but not as pretrained weights.}
Pretraining $\pi_{0.5}$ and FastWAM on the RoboDojo source tasks changed their target success by $-6.7$ and $+0.3$ percentage points.
Skills distilled from the same tasks reached 100\% without demonstrations, at an API cost of \$0.88 compared with \$192 of compute for the best learned policy (61.3\%).
\end{takeaway}

\subsection{Adapting with Different Models (Q3)}
\label{sec:exp-agents}

\textbf{Setup.}
We test whether DeepSeek V4.1 Flash, a lower-cost open-weight model, can adapt the same frozen skills as GPT-6.1-sol.
We compare the two models at high reasoning effort on 11 tasks across RoboSuite, RLBench, LIBERO, and RoboTwin.
For each task, both agents receive the same frozen skill, target \envmcp{}, and task description.
Each agent develops its own program without further user input after the initial request.
We measure adaptation time from the first tool call to the first run that meets the target simulator's success criterion.
We then freeze the program and evaluate it on independent test episodes.
Appendix Table~\ref{tab:agents-per-task} reports the per-task results.

\textbf{Results.}
Both models reach first success on all 11 tasks (Table~\ref{tab:agents}).
Although DeepSeek takes longer and uses more tokens, its much lower API rates reduce the estimated mean adaptation cost by 73.9\%, from \$0.377 to \$0.099 per task.
Its mean test success of 83.6\% remains close to the 90.9\% of GPT-6.1-sol.
These results suggest that once a skill has been distilled, adapting it does not require an expensive proprietary model.
A strong model is needed only once to distill the skill, and each later adaptation can use a low-cost open-weight model at about a quarter of the cost, with test success close to that of the proprietary model.

\begin{table}[t]
  \centering
  \caption{\textbf{Adapting the same frozen skills with a proprietary and an open-weight model.}
  Both models adapt the same frozen skills to 11 target tasks.
  Values are means over the 11 tasks, with each task weighted equally.
  Time, tokens, and estimated API cost are measured from the first tool call to the first successful target run.
  Success rate (SR) is measured on independent test episodes after the target program is frozen.
  Bold marks the better value in each column.}
  \label{tab:agents}
  \small
  \setlength{\tabcolsep}{5pt}
  \begin{tabular}{@{}lrrrr@{}}
    \toprule
    Adapting model & Time (s) $\downarrow$ & Tokens (M) $\downarrow$
                   & Cost (\$) $\downarrow$ & SR (\%) $\uparrow$ \\
    \midrule
    GPT-6.1-sol         & \textbf{565.0} & \textbf{1.489} & 0.377          & \textbf{90.9} \\
    DeepSeek V4.1 Flash & 1,360.5        & 5.801          & \textbf{0.099} & 83.6 \\
    \bottomrule
  \end{tabular}
\end{table}
\begin{takeaway}{Distill once with a strong model, then adapt with a cheap one.}
A low-cost open-weight model adapted the same frozen skills on all 11 tasks at 73.9\% lower estimated cost, with mean test success of 83.6\% compared with 90.9\% for the proprietary model.
\end{takeaway}

\subsection{Additional Observations on Skill Distillation (Q4)}
\label{sec:exp-principles}
\label{sec:principles}

While distilling skills for this work, we observed that the distillation process affects both its cost and the transferability of the resulting skill,
in ways reminiscent of model training (Sec.~\ref{sec:discussion}).
The five studies examine when to freeze a skill (Sec.~\ref{sec:exp-early}),
whether to distill jointly across task instances or distill separately and merge (Sec.~\ref{sec:exp-joint}),
whether to start from an existing skill (Sec.~\ref{sec:exp-bootstrap}),
how to order task variants by difficulty (Sec.~\ref{sec:exp-curriculum}),
and whether to include human guidance in the initial source-task prompt (Sec.~\ref{sec:exp-guidance}).
Within each study, we hold the distillation model, adaptation procedure, and evaluation protocol fixed across conditions (App.~\ref{app:protocol}).

\subsubsection{Skill Distillation Timing}
\label{sec:exp-early}

\textbf{Setup.}
We investigate how the extent of source-task iteration affects downstream transfer performance.
We consider three RoboCasa $\rightarrow$ LIBERO task pairs and three RoboLab $\rightarrow$ RoboTwin task pairs (Table~\ref{tab:early}).
After each revision on the source task, the environment is independently reset five times, and the candidate policy is evaluated after each reset.
We freeze the skill at one of three points: the first successful episode, the first revision achieving at least 3/5 successes across five independent evaluations, or the first revision achieving 5/5 successes.
Each frozen skill is then adapted to the corresponding target task in a fresh context, with development seeds and initial states held constant across conditions.
The adapted program is frozen at its first success and evaluated on 10 pre-registered test episodes.

\begin{table}[!htbp]
  \centering
  \caption{\textbf{Transfer performance by source-skill freeze point.}
  We freeze the source skill at the first successful episode, the first
  revision to pass at least three of five source trials, or the first
  revision to pass all five. Time, tokens, and cost refer to target
  adaptation. SR is the success rate over 10 pre-registered target test
  episodes. Bold marks the highest SR in each row.
  Appendix~\ref{app:results} lists the task pairs.}
  \label{tab:early}
  \footnotesize
  \setlength{\tabcolsep}{3pt}
  \begin{tabular*}{\linewidth}{@{\extracolsep{\fill}}lrrrrrrrrrrrr@{}}
    \toprule
    & \multicolumn{4}{c}{First success}
    & \multicolumn{4}{c}{$\geq$3/5 source successes}
    & \multicolumn{4}{c}{5/5 source successes} \\
    \cmidrule(lr){2-5}\cmidrule(lr){6-9}\cmidrule(l){10-13}
    Task & Time (s) & Tokens (M) & Cost (\$) & SR (\%)
         & Time (s) & Tokens (M) & Cost (\$) & SR (\%)
         & Time (s) & Tokens (M) & Cost (\$) & SR (\%) \\
    \midrule
    \multicolumn{13}{@{}l}{\textit{RoboCasa $\rightarrow$ LIBERO}} \\
    \addlinespace[2pt]
    Drawer & 1326 & 4.60 & 0.97 & \textbf{70} & 990 & 4.99 & 0.98 & 40 & 852 & 4.37 & 0.84 & 10 \\
    Mug & 1464 & 5.57 & 1.04 & \textbf{100} & 1668 & 8.03 & 1.57 & 20 & 1152 & 5.84 & 1.24 & 60 \\
    Kettle & 518 & 2.88 & 0.64 & \textbf{70} & 258 & 1.28 & 0.38 & 30 & 540 & 3.22 & 0.63 & 60 \\
    \addlinespace[2pt]
    \textbf{Mean} & 1103 & 4.35 & 0.88 & \textbf{80.0} & 972 & 4.77 & 0.98 & 30.0 & 848 & 4.48 & 0.90 & 43.3 \\
    \midrule
    \multicolumn{13}{@{}l}{\textit{RoboLab $\rightarrow$ RoboTwin}} \\
    \addlinespace[2pt]
    Jug & 923 & 5.27 & 0.92 & 50 & 1056 & 4.34 & 0.90 & 30 & 1066 & 5.32 & 0.91 & \textbf{60} \\
    Bowl & 818 & 2.73 & 0.60 & 10 & 950 & 4.39 & 0.82 & 20 & 882 & 1.91 & 0.51 & \textbf{70} \\
    Blocks & 743 & 3.39 & 0.66 & 20 & 867 & 3.37 & 0.68 & 20 & 1161 & 5.22 & 0.98 & \textbf{90} \\
    \addlinespace[2pt]
    \textbf{Mean} & 828 & 3.80 & 0.73 & 26.7 & 958 & 4.03 & 0.80 & 23.3 & 1036 & 4.15 & 0.80 & \textbf{73.3} \\
    \bottomrule
  \end{tabular*}
\end{table}

\textbf{Results.}
The two transfer settings exhibit different optimal skill freezing points.
For RoboCasa $\rightarrow$ LIBERO transfer, skills frozen at the first source success achieve the highest mean target success rate of 80.0\%, substantially outperforming those frozen at $\geq$3/5 and 5/5, which achieve 30.0\% and 43.3\%, respectively.
In contrast, for RoboLab $\rightarrow$ RoboTwin transfer, freezing at 5/5 yields the highest mean success rate of 73.3\%, compared with 26.7\% and 23.3\% for the first-success and $\geq$3/5 conditions, respectively.
One possible explanation is that the preferred freeze point depends on task complexity and on how much the source and target environments differ.
For structurally similar tasks, a skill distilled after the first success may already capture a complete operation sequence and reusable perception and manipulation strategies.
Further source iterations may introduce corrections specific to the source environment, with limited benefit for target adaptation.
For more complex tasks with larger environment differences, a first success may depend on a particular initial state or an incidental trajectory.
Further source iterations and validation across independent initial states may help the agent distill a more stable and complete strategy.
The results suggest that the choice of freeze point should account for task characteristics and cross-environment transfer difficulty.

\subsubsection{Joint multi-instance distillation}
\label{sec:exp-joint}

\begin{table}[t]
  \centering
  \caption{\textbf{Joint vs.\ per-instance distillation} of a general skill ($K=4$ tasks per platform).
  A: one shared skill revised jointly on all four tasks. B: one skill per task, then merged.
  Solved: tasks solved by the final unified skill.
  For A, cumulative development time is the recorded duration of the joint development session, including its evaluations. For B, it is the sum of the four independent branch durations plus the time for integration. 
  Per-branch costs are in Table~\ref{tab:joint-branches}.}
  \label{tab:joint}
  \small
  \setlength{\tabcolsep}{8pt}
  \begin{tabular}{@{}llrrrc@{}}
    \toprule
    Platform & Strategy & Time (s) & Tokens (M) & Cost (\$) & Solved \\
    \midrule
    \multirow{2}{*}{RoboDojo}  & B: per-instance & 81,846 & 524.32 & 89.39 & 0/4 \\
                               & A: joint        & \textbf{37,320} & \textbf{239.5} & \textbf{40.69} & \textbf{4/4} \\
    \midrule
    \multirow{2}{*}{RoboSuite} & B: per-instance & 11,070 & 26.63 & 6.09 & 3/4 \\
                               & A: joint        & \textbf{6,518} & \textbf{8.06} & \textbf{2.26} & \textbf{4/4} \\
    \midrule
    \multirow{2}{*}{RLBench}   & B: per-instance & 15,388 & 48.80 & 10.04 & 3/4 \\
                               & A: joint        & \textbf{10,129} & \textbf{12.90} & \textbf{4.02} & \textbf{4/4} \\
    \bottomrule
  \end{tabular}
\end{table}

\textbf{Setup.}
We examine whether revising a single skill with feedback from several tasks at once
yields a more general skill, at lower total cost, than distilling one skill per task and merging the results.
We repeat the comparison on three platforms with $K=4$ tasks each (Appendix~\ref{app:results}):
RoboDojo (dual-arm ARX X5; \texttt{classify\_objects}, \texttt{pack\_objects\_into\_box}, \texttt{sort\_nesting\_dolls\_by\_size}, \texttt{stack\_blocks}),
RoboSuite (single-arm Panda; PickPlaceCan, PickPlaceBread, PickPlaceCereal, Stack),
and RLBench (single-arm Panda; \texttt{close\_laptop\_lid}, \texttt{close\_box}, \texttt{close\_drawer}, \texttt{close\_microwave}).
In \emph{joint distillation} (A), a single development session maintains one skill:
after each revision, the frozen skill is evaluated on all four tasks,
and the next revision is based on the combined failures.
The skill is considered to cover the task set only when a single frozen version solves all four tasks.
In \emph{per-instance distillation} (B), four independent sessions each distill a skill for one task until it succeeds;
the four skills are then merged, and the merged skill is evaluated on each task.

\textbf{Results.}
On all three platforms, a single frozen skill produced by joint distillation
solved all four tasks (Table~\ref{tab:joint}).
The merged skill solved none of the four tasks in RoboDojo and three of four
in both RoboSuite and RLBench, even though each constituent skill had succeeded
on its own task before merging.
Compared with per-instance distillation followed by merging, joint distillation
reduced cumulative development time by 34--54\%, token usage by 54--74\%,
and estimated cost by 54--63\% across the three platforms.
We attribute these results to two factors:
per-instance sessions must each rediscover the shared workflow,
and merging combines strategies tuned for different tasks without the execution feedback needed to reconcile them.

\subsubsection{Skill Bootstrapping}
\label{sec:exp-bootstrap}

\begin{table*}[t]
\centering
\caption{\textbf{Skill bootstrapping on 23 RLBench tasks.}
Time is measured from the first tool call to the completion of the first acceptance run that passes all five development seeds, including normal simulation and feedback waits.
Tok.\ is token use in millions, and Cost is the estimated API-equivalent cost.
Time, Tok., and Cost are means over three independent development rounds per condition.
SR is the success rate on independent test trials, with successful/completed trials in parentheses.
Exec.\ is the mean execution time per successful trial.
Group means weight tasks equally.
Bold marks lower Time or Cost when the difference exceeds 5\% of the corresponding value for development from scratch, or higher SR when the difference exceeds 1/45.
Protocol and evaluation details are in Appendix~\ref{app:bootstrap-coverage}.}
\label{tab:bootstrap}
\footnotesize
\setlength{\tabcolsep}{3pt}
\renewcommand{\arraystretch}{1.08}
\begin{adjustbox}{max width=\linewidth}
\begin{tabular}{@{}l rrrcr rrrcr@{}}
\toprule
& \multicolumn{5}{c}{From scratch} & \multicolumn{5}{c}{With RoboDojo skill reference} \\
\cmidrule(lr){2-6}\cmidrule(lr){7-11}
Task & Time (s) & Tok.\ (M) & Cost (\$) & SR (\%) & Exec.\ (s) & Time (s) & Tok.\ (M) & Cost (\$) & SR (\%) & Exec.\ (s) \\
\midrule
\multicolumn{11}{@{}l}{\textit{I. Strongly related (10 tasks)}} \\
\addlinespace[2pt]
BlockPyramid & 2402.37 & 7.31 & 1.068 & 80.0 {\scriptsize(36/45)} & 39.20 & \textbf{1332.81} & 3.27 & \textbf{0.576} & \textbf{84.4} {\scriptsize(38/45)} & 32.85 \\
PickUpCup & 2095.96 & 5.97 & 0.796 & 100.0 {\scriptsize(45/45)} & 5.42 & \textbf{194.71} & 0.79 & \textbf{0.205} & 100.0 {\scriptsize(45/45)} & 4.84 \\
PutGroceriesInCupboard & \textbf{1434.94} & 3.66 & \textbf{0.611} & 57.8 {\scriptsize(26/45)} & 13.67 & 2041.32 & 8.10 & 1.204 & \textbf{86.7} {\scriptsize(39/45)} & 8.80 \\
PutMoneyInSafe & 2617.16 & 5.23 & \textbf{0.945} & 100.0 {\scriptsize(45/45)} & 31.45 & 2707.55 & 6.66 & 1.226 & 97.8 {\scriptsize(44/45)} & 16.50 \\
PutPlateInColoredDishRack & 7385.36 & 22.15 & \textbf{3.062} & 57.8 {\scriptsize(26/45)} & 12.30 & \textbf{6450.04} & 25.80 & 3.261 & \textbf{64.4} {\scriptsize(29/45)} & 28.10 \\
PutRubbishInBin & \textbf{1010.56} & 3.07 & \textbf{0.432} & 88.9 {\scriptsize(40/45)} & 6.31 & 1581.10 & 5.07 & 0.690 & 88.9 {\scriptsize(40/45)} & 8.10 \\
StackBlocks & \textbf{1339.82} & 5.44 & 0.763 & 55.6 {\scriptsize(25/45)} & 10.72 & 1465.70 & 5.43 & 0.771 & \textbf{88.9} {\scriptsize(40/45)} & 9.15 \\
StackCups & \textbf{2783.25} & 7.43 & \textbf{1.074} & 44.4 {\scriptsize(20/45)} & 8.03 & 3763.04 & 9.29 & 1.220 & \textbf{55.6} {\scriptsize(25/45)} & 12.09 \\
TakeLidOffSaucepan & 1217.49 & 2.94 & \textbf{0.483} & 100.0 {\scriptsize(45/45)} & 6.14 & 1182.92 & 3.81 & 0.586 & 100.0 {\scriptsize(45/45)} & 5.96 \\
WeighingScales & 1379.86 & 4.02 & 0.658 & \textbf{100.0} {\scriptsize(45/45)} & 8.59 & 1370.42 & 4.11 & 0.664 & 88.9 {\scriptsize(40/45)} & 7.87 \\
\addlinespace[2pt]
\textbf{Group mean (10 tasks)} & 2366.68 & 6.72 & \textbf{0.989} & 78.4 & 14.18 & \textbf{2208.96} & 7.23 & 1.040 & \textbf{85.6} & 13.43 \\
\midrule
\multicolumn{11}{@{}l}{\textit{II. Partially related (4 tasks)}} \\
\addlinespace[2pt]
PlaceShapeInShapeSorter & \textbf{4213.94} & 12.22 & \textbf{1.582} & 28.9 {\scriptsize(13/45)} & 7.72 & 5066.48 & 12.96 & 1.750 & 31.1 {\scriptsize(14/45)} & 7.11 \\
PutItemInDrawer & 3626.37 & 2.46 & \textbf{0.500} & \textbf{100.0} {\scriptsize(45/45)} & 14.07 & \textbf{2192.96} & 3.44 & 0.602 & 88.9 {\scriptsize(40/45)} & 15.50 \\
ReachAndDrag & \textbf{2391.88} & 10.05 & 1.345 & 51.1 {\scriptsize(23/45)} & 9.41 & 3624.31 & 9.43 & \textbf{1.271} & \textbf{82.2} {\scriptsize(37/45)} & 8.52 \\
WipeDesk & \textbf{4373.65} & 12.47 & \textbf{1.739} & \textbf{100.0} {\scriptsize(45/45)} & 32.77 & 5987.68 & 19.36 & 2.415 & 77.8 {\scriptsize(35/45)} & 45.86 \\
\addlinespace[2pt]
\textbf{Group mean (4 tasks)} & \textbf{3651.46} & 9.30 & \textbf{1.291} & 70.0 & 15.99 & 4217.86 & 11.30 & 1.509 & 70.0 & 19.25 \\
\midrule
\multicolumn{11}{@{}l}{\textit{III. Task-unrelated (9 tasks)}} \\
\addlinespace[2pt]
CloseGrill & 8872.25 & 31.96 & 3.915 & 86.7 {\scriptsize(39/45)} & 33.69 & \textbf{4866.36} & 17.78 & \textbf{2.504} & \textbf{100.0} {\scriptsize(45/45)} & 13.62 \\
PlayJenga & 3802.45 & 10.41 & 1.481 & \textbf{84.4} {\scriptsize(38/45)} & 17.20 & \textbf{2096.20} & 6.65 & \textbf{0.997} & 55.6 {\scriptsize(25/45)} & 13.43 \\
PushButton & \textbf{333.53} & 0.98 & \textbf{0.201} & 88.9 {\scriptsize(40/45)} & 3.78 & 592.14 & 1.43 & 0.268 & 88.9 {\scriptsize(40/45)} & 4.21 \\
ReachTarget & 562.28 & 0.50 & \textbf{0.199} & 100.0 {\scriptsize(45/45)} & 3.77 & \textbf{296.76} & 0.75 & 0.212 & 100.0 {\scriptsize(45/45)} & 3.77 \\
SlideBlockToTarget & 2006.75 & 3.55 & 0.664 & 100.0 {\scriptsize(45/45)} & 6.23 & \textbf{1588.69} & 3.15 & \textbf{0.629} & 97.8 {\scriptsize(44/45)} & 20.50 \\
StraightenRope & \textbf{6131.29} & 24.35 & \textbf{3.019} & \textbf{93.3} {\scriptsize(42/45)} & 42.13 & 9381.71 & 36.27 & 4.549 & 62.2 {\scriptsize(28/45)} & 22.91 \\
TakeFrameOffHanger & \textbf{751.38} & 3.38 & \textbf{0.622} & \textbf{53.3} {\scriptsize(24/45)} & 8.81 & 826.81 & 4.07 & 0.740 & 33.3 {\scriptsize(15/45)} & 8.34 \\
UnplugCharger & \textbf{210.74} & 0.59 & \textbf{0.160} & 100.0 {\scriptsize(45/45)} & 5.52 & 228.09 & 0.69 & 0.221 & 100.0 {\scriptsize(45/45)} & 5.36 \\
PlaceHangerOnRack & \textbf{2917.98} & 19.95 & \textbf{2.950} & \textbf{90.0} {\scriptsize(27/30)} & 12.03 & 3653.29 & 20.76 & 3.108 & 33.3 {\scriptsize(10/30)} & 26.37 \\
\addlinespace[2pt]
\textbf{Group mean (9 tasks)} & 2843.18 & 10.63 & 1.468 & \textbf{88.5} & 14.79 & \textbf{2614.45} & 10.17 & 1.470 & 74.6 & 13.17 \\
\bottomrule
\end{tabular}
\end{adjustbox}
\end{table*}

\textbf{Setup.}
We compare two ways of developing target-task programs: development from
scratch and development using the frozen general pick-and-place skill
distilled in RoboDojo as a reference.
Its development records span eight source tasks (Appendix~\ref{app:source}).
The skill captures rules for contact selection, placement, feedback,
and transitions between stages.

We compare the two approaches on 23 RLBench tasks, grouped as strongly
related (10 tasks), partially related (4), and task-unrelated (9).
Appendix~\ref{app:bootstrap-coverage} gives the grouping rationale.
Within each task, both approaches use the same model configuration,
perception interfaces, budget, scenes, and robot interface.
We conduct three independent development rounds per approach.

In each round, we freeze the first program that passes all five development
seeds in one complete acceptance run.
For each task, three fixed test seeds define three initial layouts.
All frozen programs, across both approaches and all development rounds,
are tested on the same three layouts, with five executions per layout.
Success rates use the completed test trials shown in Table~\ref{tab:bootstrap}.

\textbf{Results.}
Using the frozen general pick-and-place skill distilled in RoboDojo as a
reference yields different outcomes across the three task groups
(Table~\ref{tab:bootstrap}).
For strongly related tasks, mean test success rises from 78.4\% to 85.6\%,
and mean development time falls by 6.7\%.
StackBlocks and PutGroceriesInCupboard gain 33.3 and 28.9 percentage points
in test success, respectively.
On PickUpCup, all three initial programs developed with the reference
select cup-wall contacts, whereas the initial programs developed from
scratch attempt central grasps and are revised after failure.
The source skill specifies that grasp contacts should lie on solid object
material, providing a basis for selecting the grasp point.
Both approaches reach 45/45, but mean development time falls from
2095.96 to 194.71\,s with the reference.

For partially related tasks, both approaches achieve a mean test success
of 70.0\%.
Compared with development from scratch, development with the reference
takes 15.5\% more time and costs 16.9\% more.
The direction of the changes differs across tasks.
A ReachAndDrag controller developed with the reference directly reuses
the source module for tool-contact geometry.
On this task, test success rises from 51.1\% to 82.2\%, while development
time increases by 51.5\%.
On PutItemInDrawer, development time falls by 39.5\%, but test success
declines from 100.0\% to 88.9\%.
The development records contain more simulation test submissions with
the reference on PlaceShapeInShapeSorter and ReachAndDrag.
On WipeDesk, more time is spent waiting for simulation results despite
slightly fewer submissions.
The additional time on these three tasks outweighs the reduction on
PutItemInDrawer.

For task-unrelated targets, development with the reference reduces mean
development time by 8.0\%, while mean test success declines from
88.5\% to 74.6\%.
Individual source rules are still used by successful programs.
For example, a CloseGrill controller developed with the reference uses
contact selection, equivalent gripper orientations, and measured pose checks.
On this task, mean development time falls by 45.2\%, and test success
rises from 86.7\% to 100.0\%.
UnplugCharger programs also adopt the source rules for contact selection,
calibrated geometry, and measured feedback; both approaches achieve 45/45.
Other tasks show declines in test success.
On StraightenRope, the first controller developed with the reference uses
grasping and lifting, whereas the first controller developed from scratch
uses low planar pushes; their test results are 6/15 and 15/15, respectively.

One possible explanation is that strongly related tasks can more readily
reuse both individual operations and the rules connecting them into a workflow.
Partially related and task-unrelated targets can still use contact selection,
geometry, and feedback routines, but their task-specific actions require
further development and validation.
Retaining familiar operations that do not fit the target constraints may
also have adverse effects.

\subsubsection{Curriculum order}
\label{sec:exp-curriculum}

\begin{table}[t]
  \centering
  \caption{\textbf{Curriculum order} on six tasks across three platforms.
  A: easy $\rightarrow$ medium $\rightarrow$ hard; B: hard $\rightarrow$ medium $\rightarrow$ easy.
  Cumulative development cost until the last stage passes, and final success of the frozen skill.
  Stage definitions are in Table~\ref{tab:curriculum-stages}.}
  \label{tab:curriculum}
  \small
  \setlength{\tabcolsep}{8pt}
  \begin{tabular}{@{}llcccc@{}}
    \toprule
    Task (platform) & Order & Time (s) & Tokens (M) & Cost (\$) & SR (\%) \\
    \midrule
    \multirow{2}{*}{Push-T (RoboDojo)}              & A & 7,520 & 48.26 & 8.20 & 90 \\
                                                    & B & \textbf{5,307} & \textbf{14.85} & \textbf{3.04} & \textbf{100} \\
    \multirow{2}{*}{Swap-T (RoboDojo)}              & A & 4,384 & 23.09 & 4.64 & 100 \\
                                                    & B & \textbf{2,134} & \textbf{13.23} & \textbf{2.22} & 100 \\
    \multirow{2}{*}{SlideBlockToTarget (RLBench)}   & A & 1,895 & 7.07 & 2.13 & 100 \\
                                                    & B & \textbf{794} & \textbf{4.49} & \textbf{0.96} & 100 \\
    \multirow{2}{*}{Hockey (RLBench)}               & A & 3,969 & 19.38 & 4.07 & 100 \\
                                                    & B & \textbf{802} & \textbf{3.53} & \textbf{0.80} & 100 \\
    \multirow{2}{*}{NutAssemblySquare (RoboSuite)}  & A & 8,201 & 40.35 & 8.61 & 100 \\
                                                    & B & \textbf{3,973} & \textbf{22.39} & \textbf{4.72} & 100 \\
    \multirow{2}{*}{Stack (RoboSuite)}              & A & 2,177 & 8.27 & 2.26 & 100 \\
                                                    & B & \textbf{753} & \textbf{4.22} & \textbf{0.86} & 100 \\
    \midrule
    \multirow{2}{*}{Total}                          & A & 28,147 & 146.42 & 29.91 & 98.3  \\
                                                    & B & \textbf{13,764} {\scriptsize($-$51\%)} & \textbf{62.72} {\scriptsize($-$57\%)} & \textbf{12.61} {\scriptsize($-$58\%)} & \textbf{100.0} {\scriptsize($+$1.7\,pp)} \\
    \bottomrule
  \end{tabular}
\end{table}

\textbf{Setup.}
We examine how the order of task variants affects the cost of skill distillation.
We use six tasks:
Push-T and Swap-T in RoboDojo,
SlideBlockToTarget and Hockey in RLBench,
and NutAssemblySquare and Stack in RoboSuite.
Each task has three difficulty variants (Table~\ref{tab:curriculum-stages}).
Curriculum A proceeds from easy $\rightarrow$ medium $\rightarrow$ hard,
and curriculum B proceeds in the reverse order.
At each stage, the agent revises the skill until it succeeds in at least two of three acceptance trials.
The accepted version serves as the starting point for the next stage.
After the final stage passes, we freeze the resulting skill.
For each task, we evaluate both curricula on the same ten test seeds, each corresponding to a distinct initial state.

\textbf{Results.}
The hard-to-easy curriculum reduced development time, token usage, and cost on all six tasks
(Table~\ref{tab:curriculum}).
Across individual tasks, development time fell by 29--80\%, token usage by 36--82\%, and cost by 45--80\%.
Summed across the six tasks, these reductions were 51\%, 57\%, and 58\%, respectively.
Both curricula achieved 100\% success on five of the six tasks.
On Push-T, the hard-to-easy curriculum achieved 100\% success, compared with 90\% for the easy-to-hard curriculum.
One possible explanation is that a skill developed on the hardest variant can already
handle many of the situations encountered in easier variants.
For example, rotating the T-block by a large angle may require more careful selection
of contact points, pushing directions, and reachable end-effector poses.
The same rules can then be reused for smaller rotations or shorter pushes,
reducing the need for further revisions.
In the reverse direction, rules developed for easier variants may cover only a subset of the
situations encountered in harder ones, requiring further revisions and exploration.

\subsubsection{Human guidance during skill distillation}
\label{sec:exp-guidance}

\begin{table}[!htb]
  \centering
  \caption{\textbf{Human guidance during skill distillation.}
  Panel (a) distills skills on RoboCasa and adapts them to LIBERO; panel (b) distills skills on RoboLab and adapts them to RoboTwin.
  The setting indicates whether the initial source-task prompt included human guidance.
  Source distillation reports the combined time, token use, and API-equivalent cost of source-task distilling and skill packaging.
  Target transfer reports adaptation costs and success rates (SR) on independent test trials.
  Means weight tasks equally.
  Bold marks the better setting for each task and metric; ties are bolded in both rows.}
  \label{tab:guidance}
  \small
  \setlength{\tabcolsep}{4pt}
  \begin{adjustbox}{max width=\linewidth}
  \begin{tabular}{@{}llrrrrrrr@{}}
    \toprule
    & & \multicolumn{3}{c}{Source distillation} & \multicolumn{4}{c}{Target transfer} \\
    \cmidrule(lr){3-5}\cmidrule(l){6-9}
    Task & Setting & Time (s) & Tokens (M) & Cost (USD) & Time (s) & Tokens (M) & Cost (USD) & SR (\%) \\
    \midrule
    \multicolumn{9}{@{}l}{\textit{(a) RoboCasa $\rightarrow$ LIBERO}} \\
    \addlinespace[2pt]
    Bowl Sorting & w/o guidance & 3,988 & 17.62 & 3.32 & 1,110 & 5.02 & 0.96 & 70 \\
      & with guidance & \textbf{2,748} & \textbf{13.11} & \textbf{2.77} & \textbf{954} & \textbf{3.46} & \textbf{0.73} & \textbf{80} \\
    \addlinespace[1.6pt]
    Bowl Stacking & w/o guidance & 5,533 & 20.38 & 3.49 & 840 & 3.25 & 0.73 & 80 \\
      & with guidance & \textbf{3,842} & \textbf{13.61} & \textbf{2.48} & \textbf{486} & \textbf{1.65} & \textbf{0.38} & \textbf{90} \\
    \addlinespace[1.6pt]
    Moka Pots & w/o guidance & 9,688 & 74.50 & 15.54 & 780 & 3.13 & 0.68 & \textbf{10} \\
      & with guidance & \textbf{8,020} & \textbf{63.93} & \textbf{13.36} & \textbf{427} & \textbf{1.41} & \textbf{0.37} & \textbf{10} \\
    \addlinespace[2pt]
    \textbf{Group mean (3 tasks)} & w/o guidance & 6,403.0 & 37.50 & 7.45 & 910.0 & 3.80 & 0.79 & 53.3 \\
      & with guidance & \textbf{4,870.0} & \textbf{30.22} & \textbf{6.20} & \textbf{622.3} & \textbf{2.17} & \textbf{0.49} & \textbf{60.0} \\
    \midrule
    \multicolumn{9}{@{}l}{\textit{(b) RoboLab $\rightarrow$ RoboTwin}} \\
    \addlinespace[2pt]
    Jug Reorientation & w/o guidance & 6,749 & 42.46 & 7.61 & 2,194 & 10.91 & 1.94 & 40 \\
      & with guidance & \textbf{5,061} & \textbf{31.48} & \textbf{5.28} & \textbf{888} & \textbf{2.78} & \textbf{0.67} & \textbf{50} \\
    \addlinespace[1.6pt]
    Can Placement & w/o guidance & 9,517 & \textbf{40.99} & \textbf{5.73} & 844 & \textbf{2.26} & \textbf{0.46} & 0 \\
      & with guidance & \textbf{8,414} & 47.87 & 7.35 & \textbf{703} & 3.95 & 0.72 & \textbf{20} \\
    \addlinespace[1.6pt]
    Color Stacking & w/o guidance & 10,868 & 91.79 & 19.05 & 1,900 & 8.53 & 1.47 & 0 \\
      & with guidance & \textbf{6,541} & \textbf{59.25} & \textbf{12.66} & \textbf{1,158} & \textbf{3.62} & \textbf{0.78} & \textbf{10} \\
    \addlinespace[2pt]
    \textbf{Group mean (3 tasks)} & w/o guidance & 9,044.7 & 58.41 & 10.80 & 1,646.0 & 7.23 & 1.29 & 13.3 \\
      & with guidance & \textbf{6,672.0} & \textbf{46.20} & \textbf{8.43} & \textbf{916.3} & \textbf{3.45} & \textbf{0.72} & \textbf{26.7} \\
    \midrule
    \textbf{Overall mean (6 tasks)} & w/o guidance & 7,723.8 & 47.96 & 9.12 & 1,278.0 & 5.52 & 1.04 & 33.3 \\
      & with guidance & \textbf{5,771.0} & \textbf{38.21} & \textbf{7.32} & \textbf{769.4} & \textbf{2.81} & \textbf{0.61} & \textbf{43.3} \\
    \bottomrule
  \end{tabular}
  \end{adjustbox}
\end{table}

\textbf{Setup.}
We ask whether a brief human-provided description helps a coding agent distill a skill and whether the resulting skill is easier to adapt.
We compare six source--target task pairs, three from RoboCasa to LIBERO and three from RoboLab to RoboTwin (Table~\ref{tab:guidance}).
For each source task, the two conditions start from the same task scaffold and differ only in the initial prompt.
The standard prompt describes the task. In the guidance condition, a developer adds a short description of an object's geometry or physical properties.
For example, the prompt can point out that the bowls are hollow and that smaller bowls can nest inside larger ones.

Both conditions use \texttt{gpt-6.1-sol} with high reasoning effort and the same source-task interface.
After each code revision, we evaluate the candidate on the source task once on each of the same five fixed seeds, using the simulator's native success criterion.
After the first revision succeeds on all five seeds, the agent distills its development experience and packages the resulting task skill for target adaptation (Sec.~\ref{sec:distillation}).
Source-side time sums the task-iteration and skill-packaging phase durations. Token use and API-equivalent cost include both phases and any validation performed during packaging.

On each target task, the coding agent adapts each of the two distilled skills under the same settings, without further human guidance.
The LIBERO-PRO~\cite{zhou2025libero} targets use \texttt{libero\_90} for Bowl Sorting and Bowl Stacking and \texttt{libero\_10} for Moka Pots.
Adaptation uses a fixed reset seed and initial state, two $256 \times 256$ RGB views, and up to 1{,}000 seven-dimensional actions per episode.
The RoboTwin targets are run in RoboTwin~2.0 with ALOHA-AgileX and the \texttt{demo\_clean} setting.
For these targets, both conditions use \texttt{gpt-6.1-sol} with high reasoning effort and the same robot interface, with RGB observations and robot proprioception.
For \texttt{adjust\_bottle}, both skill conditions use development seed~0 and the same ten scored test seeds.

During adaptation, we stop the first time the program completes the full target task, as indicated by the simulator's success signal, and freeze the code and configuration (Sec.~\ref{sec:setup}).
We measure adaptation time from the initial target-task request to this first success.
We then run each frozen program on the same ten independent test trials.
We reset the environment for each trial and use a shared, preregistered set of seeds.

\textbf{Results.}
Human guidance shortens both source development and target adaptation for all six task pairs (Table~\ref{tab:guidance}).
Including skill packaging, mean source-side time falls by 25.3\%, mean token use by 20.3\%, and mean API-equivalent cost by 19.8\%.
Mean target adaptation time falls by 39.8\%.
The target programs also succeed more often on five of the six task pairs, raising mean test success by 10 percentage points.
Together, these results suggest that the benefit of a brief source-task description can carry over through the distilled skill.
The gains in adaptation speed, token use, and test success vary by task.
On Moka Pots, the agent reaches its first target success sooner, while success on independent trials stays at 10\%.
On Can Placement, the agent reaches its first success sooner and gains 20 percentage points in test success, while consuming more tokens during adaptation.
These cases motivate measuring both the cost of reaching a first success and the reliability of the resulting program.

One possible explanation is that a brief object description helps the source agent narrow its search, diagnose failures, and choose manipulation strategies suited to the object.
For example, knowing which bowls can nest helps the agent decide which placements are feasible.
The source agent can encode these constraints and strategies in the skill so that the adapting agent can reuse them on the target task.
We view this guidance as a transitional aid. As foundation models acquire more reliable knowledge of object geometry and physical properties, we expect the need for explicit human guidance to decrease.

\begin{takeaway}{Skill distillation strongly affects transfer, and its choices closely parallel those of model training, leaving much room for future work.}
As with early stopping, refining a skill further on the source after its first success lowered target success in one setting (80.0\% to 43.3\%) and raised it in another (26.7\% to 73.3\%).
As with multi-task learning, distilling one skill jointly across tasks worked better than merging separately distilled skills.
As with curriculum learning, the order of task variants mattered: starting from the hardest variant halved development time.
As with pretraining, reusing a skill on a poorly matched task could cause negative transfer (Table~\ref{tab:analogy}).
\end{takeaway}

\section{Discussion}
\label{sec:discussion}

\textbf{Skills and weights.}
Weights and skills store robot experience in different forms.
In learned policies, task knowledge is entangled with the embodiments, cameras, and scenes seen during training.
Adapting to a new embodiment or camera setup often requires target demonstrations and GPU fine-tuning~\cite{kim2024openvla,black2024pi_0}.
Task skills instead express task structure, applicability conditions, and failure causes with their fixes in human-readable text and code, which are not explicitly recorded in demonstration trajectories.
This explicit representation makes skills more interpretable at the task level than model weights and gives a local coding agent task logic it can reuse during adaptation.
For example, the agent can retain the condition that triggers recovery and implement the corresponding action through the target \envmcp{}.
In Sec.~\ref{sec:exp-main}, skills distilled in simulation raised real-robot success on NERO from 30.0\% to 89.4\% over from-scratch adaptation under the same target protocol, without target demonstrations or parameter updates.
Because skills are decoupled from any single network's parameter space, we also expect them to remain usable as foundation models upgrade.

\textbf{Compiling System 2 into a modular System 1.}
Recent robot architectures run both a deliberative \emph{System~2} model and a fast \emph{System~1} policy at deployment atop low-level controllers~\cite{kahneman2011thinking,bjorck2025gr00t}.
\ours{} instead resembles knowledge compilation in human skill acquisition~\cite{anderson1982acquisition}.
A coding agent reasons as System~2 during iterative source development to distill a transferable skill, and again on the target to adapt it into a System~1 program.
This trades open-ended run-time reasoning for rollout without step-by-step agent calls.
Within System~1, skills and weights are complementary.
Code is more portable when difficulty lies in articulable structure and recovery rules.
When perception or contact-rich control resists explicit coding, a skill can organize the workflow and invoke learned modules, as we show with SAM~3~\cite{carion2026sam} and could in principle extend to VLAs or WAMs.
Compiling skills also leaves room for run-time deliberation.
Although our evaluations run without an agent in the loop, a System~2 planner could still step in at run time to select among adapted skills or recover from unexpected failures (Sec.~\ref{sec:adaptation}), similar to skill-level planners~\cite{ahn2022can,li2026roboclaw} but over skills adapted across platforms rather than fixed per-robot primitives.
Even if future models run closed-loop at high control frequencies, explicit skills remain useful to enforce constraints, preserve cross-lab failure fixes, and keep physical execution auditable.

\textbf{Relation to robot-use agents.}
Robot-use agents~\cite{isola2026robotuse,chu2026openrua} and \ours{} use coding agents at different stages.
A robot-use agent reasons inside the control loop and typically starts each run from scratch, whereas \ours{} uses the agent before execution and then runs the resulting program without step-by-step agent calls.
The two thus address complementary questions: how an agent operates a robot, and what experience it brings to that robot.
Recent post-training work has made the first much cheaper, bringing such agents to about one second per decision~\cite{tang2026pear,guo2026fastrua,si2026pyruacoder}.
However, it places this ability in model weights, and what an agent works out about a particular task and robot is still lost when the episode ends.
\ours{} targets exactly this part: experience that stays outside the weights and can move across labs, robots, and agent models.
This suggests three ways to combine the two.
First, the records that robot-use agents produce could be distilled into skills and shared through \ours{}, so that this experience is no longer lost.
Second, in the other direction, a robot-use agent could start from an adapted skill instead of rediscovering the task structure in every episode.
Such agents already depend on prompts that describe the embodiment and the task constraints~\cite{tang2026pear,si2026pyruacoder}, but these prompts are written by hand for each setup.
\Envmcp{}s and task skills supply this knowledge in a form that agents distill themselves and that transfers across setups.
Third, the two could share a single task: the adapted program handles the states it covers, and the agent steps in only for the rest, which faster agents make increasingly practical.

\textbf{Skills as a resource for VLAs and WAMs.}
Although Sec.~\ref{sec:exp-learning} compares skills with VLAs and WAMs, the two can also support each other, which makes \ours{} relevant to groups that train learned policies.
First, adapted skills could serve as data engines.
Prior work has used generated programs to collect demonstrations in simulation~\cite{ha2023scaling,wang2024gensim,wang2023robogen}.
Because an adapted program runs on the target robot without teleoperation, it could extend this approach to real hardware and to each new embodiment, camera, or scene that an \envmcp{} describes.
This matters because, in our experiments, moving a learned policy to a new platform required target demonstrations and about as much compute as training from the base checkpoint (Sec.~\ref{sec:exp-learning}).
Programs adapted from skills could also record the recovery behaviors that their skills describe, which teleoperated demonstrations rarely contain, and the stages of a skill could label each trajectory with subtask boundaries and language annotations.
Second, a skill could organize the task workflow and call a VLA or WAM only for phases that resist explicit coding, such as contact-rich manipulation, in the same way that our programs call SAM~3 for perception.
Skills may thus widen, rather than replace, the data and deployment options available to learned policies.

\begin{table}[t]
  \centering
  \caption{\textbf{Parallels between skill distillation and model training.}
  The observations summarize the studies in Sec.~\ref{sec:exp-principles}.}
  \label{tab:analogy}
  \small
  \setlength{\tabcolsep}{3.5pt}
  \renewcommand{\arraystretch}{1.08}
  \begin{tabular}{@{}cc>{\raggedright\arraybackslash}m{0.50\linewidth}@{}}
    \toprule
    Distillation choice & Training analogue & Takeaway for skill distillation \\
    \midrule
    Freeze timing & Early stopping &
      Further source refinement can help or hurt transfer, depending on the source and target. \\
    \addlinespace[1pt]
    Joint distillation & Multi-task learning &
      Revising a shared skill across instances works better than merging separately distilled skills. \\
    \addlinespace[1pt]
    Bootstrapping & Pretraining and fine-tuning &
      Reuse is most helpful when the source skill covers the target workflow. Limited coverage can lead to negative transfer. \\
    \addlinespace[1pt]
    Order of task variants & Curriculum learning &
      Starting with hard variants can reveal rules that also apply to easier ones. \\
    \addlinespace[1pt]
    Human guidance & Prior knowledge &
      A source-task hint can guide development and carry over through the distilled skill. \\
    \bottomrule
  \end{tabular}
\end{table}

\textbf{Skill distillation as optimization in text and code.}
Model training and skill distillation both use feedback to improve behavior that should generalize beyond development.
Model training updates parameters from data. A coding agent uses execution feedback to revise explicit task rules in text and code (Table~\ref{tab:analogy}).
Choosing when to freeze a skill resembles early stopping. Further source iteration can make a strategy more robust or tune it more closely to the source setup, so the best freeze point depends on the transfer setting.
Joint distillation resembles multi-task learning~\cite{caruana1997multitask} in using feedback from several instances to shape one shared solution.
In skill distillation, the agent can reconcile conflicting task assumptions by revising the shared rules.
Bootstrapping resembles starting from a pretrained model and adapting it to a new task. For skills, the benefit depends on how much of the target workflow the existing rules cover.
Curriculum learning studies how the order of examples affects learning~\cite{bengio2009curriculum}. For a coding agent, harder variants can expose constraints early and lead to explicit rules that also handle easier cases. This may explain why starting with harder variants reduced development cost in our experiments.
Human guidance supplies prior task knowledge directly through the source prompt. The distilled skill can carry that knowledge into target adaptation, even in a fresh agent context.

\textbf{From each lab's secret sauce to shared skills.}
Coding agents also change both the cost and the incentives of sharing tacit robotics know-how.
Historically, portable task specifications such as RoboEarth's action recipes, whether hand-modeled or derived from demonstrations~\cite{waibel2011roboearth}, left the iterative debugging process behind a working solution implicit.
Because a coding agent already logs its edit--execute--diagnose trace, distillation turns that process into a reusable skill alongside development.
On \ours{}, reproduction records log target platforms, adaptation costs, outcomes, and new failure modes.
These records reward contributors with visible evidence of independent reuse, while shared \envmcp{}s lower onboarding effort for subsequent users of the same platform.
For receiving labs, versioning links reproduction records to the skill package that was tested, and clear licenses specify the terms of reuse.
A shared skill guides the target agent as it generates robot code, so faulty logic or prompt injection in the skill can affect physical execution.
In addition to the human supervision used in our experiments, public deployment calls for reviewing the adapted program before it runs and enforcing workspace, speed, and force limits through the target \envmcp{}.

\textbf{Open questions and future directions.}
First, when adapting a skill, an agent needs to decide which rules to reuse and which operations to delegate to learned perception or control modules.
Our bootstrapping results motivate estimating how well a skill covers each stage of the target workflow (Sec.~\ref{sec:exp-bootstrap}).
Second, the cross-model study shows that a lower-cost model can adapt the same frozen skills in the settings tested (Sec.~\ref{sec:exp-agents}).
It remains open which adaptation decisions require a stronger model as tasks and platforms become more varied.
Third, once a skill is deployed, rare failures and human recoveries can reveal ways to improve it.
Reproduction records could capture these cases and guide revisions.
The challenge is to incorporate a fix from one deployment while preserving the behavior that has already been validated on other platforms.
Finally, beyond collecting data for learned policies, development traces paired with the resulting skills and records of their reuse could provide training data for coding agents that create and adapt skills.

\section{Conclusion}
\label{sec:conclusion}

We explored whether robot experience can be transferred across labs and platforms through explicit skills rather than model weights, and presented \ours{}, a framework and sharing platform that turns robot development experience into transferable skills.
By separating platform-agnostic task skills from platform-bound \envmcp{}s,
\ours{} lets coding agents adapt shared experience to new embodiments, cameras, and scenes
without data collection or training.
Under an independent deployment protocol, skills reduce adaptation time by 33.5--46.5\% and token consumption by 29.8--47.7\%
while substantially improving the success of the adapted programs
across sim-to-sim, sim-to-real, and real-to-real transfer.
We also observed that distillation choices affect cost and transfer in ways reminiscent of model training, suggesting much room for improving how skills are distilled.

This work validates a new possibility rather than proposing a method for distilling skills, and we do not claim that skills are universally better than weights.
Our results show clear advantages in the settings we study, and we believe that transferring experience through skills, alongside the weights trained in each lab, is a promising direction that merits substantial investment.
We encourage the community to explore this shift and to search for better ways to distill skills, and we will continue to develop \ours{} as an open robot skill platform on which developers can upload, download, adapt, and improve skills.

\textbf{Limitations.}
Our study has several limitations.
First, our real-robot experiments cover only two embodiments: both sim-to-real and real-to-real transfer use NERO as the target, with ARX LIFT3 as the source for real-to-real transfer.
We plan to add further robots, such as the bimanual YAM, and a broader range of tasks, including dexterous manipulation.
Second, skills were adapted by our own team under the independent deployment protocol; we have not yet invited enough external developers from other labs to adapt our skills on their own robots, which would provide stronger evidence that skills transfer without their authors' help.
Finally, we use one simple skill format and distillation procedure and do not study which design is best, and our programs do not yet invoke learned policies such as VLAs or WAMs at run time, which could strengthen stages that resist explicit description.

\section*{Acknowledgements}
We especially thank Roban AI for their generous support of this project, including AI tokens, real robots, experimental venues, and computing resources.

\bibliographystyle{plainnat}
\bibliography{refs}

\appendix

\section{Example Task Skill}
\label{app:skill-example}

\begin{platformmcp}{General Pick-and-Place}
General Pick-and-Place (GPP) transfers an object from a source support to a target support, container, or stack. A task specifies the object and its desired relation to the destination. The skill specifies how to realize that relation through a sequence of grasp, lift, transport, placement, and retreat motions. The target \envmcp{} supplies observations, robot state, and motion commands.

\mcpheading{Skill metadata}
\begingroup
\small
\mcprow{\textbf{Field}}{\textbf{Value}}
\nobreak {\color{mcpteal}\hrule height 0.4pt}
\nobreak\smallskip
\mcprow{Skill}{\texttt{pick-and-place}, version \texttt{0.4.46}.}
\mcprow{Specification}{\texttt{SKILL.md} describes contact selection, approach, release, and recovery. The package includes plan and policy templates, reference code, and worked examples.}
\mcprow{Platform inputs}{A calibrated camera, measured joint and gripper state, a kinematic model, and a parallel-jaw gripper. The target configuration supplies the camera transforms, joint limits, workspace, and empty-closure reference.}
\endgroup

\mcpheading{Applicability and adaptation}
A transfer requires a localizable object, two accessible finger contacts, and a destination with enough clearance for the object and gripper. GPP estimates object and support geometry from segmentation and depth, or fits geometry across calibrated RGB views. For repeated transfers with unambiguous objects and open destinations, a coding agent writes a reusable policy that binds objects and destinations from live observations. For cluttered scenes, ordered stacks, or constrained placements, the agent uses one scene observation to specify an ordered set of transfers. In both cases, the adapted program executes using perception and controller feedback.

\mcpheading{Grasp and placement strategy}
\textbf{Grasp.} Select a contact region from the object's geometry and material. A long object lying on the table is grasped across its short axis near the middle of its body. An upright bottle or can is approached from the side near mid-height. The reference inverse kinematics solver fixes the tool center point (TCP) position while allowing the approach axis to vary within a cone. This preserves the intended contacts and gives the solver freedom to find a reachable wrist configuration. The executor previews the route from approach through release before starting the transfer.

\textbf{Transport and placement.} Lift the object clear of its source and carry it above the intervening obstacles, accounting for the geometry of the hand and payload. For supported placement, lower the object to the desired support before opening the gripper. For a drop into a container, set the release height from the lip and the grasped object's extent below the gripper. If the wrist needs to turn for release, turn above the destination with clearance for the swept payload. In nesting, the observed rim of the placed object determines whether it can serve as the next support.

\mcpheading{Failure modes and recovery}
\textbf{Misaligned approach.} Near contact, the executor projects the wrist-camera mask onto a plane through the object and measures its position along the gripper's closing axis. A small offset produces a bounded lateral correction. A well-resolved object outside the jaw region triggers a fresh observation.

\textbf{Empty grasp or loss during lift.} Measured aperture relative to the empty-gripper reference distinguishes a retained rigid object from an empty grasp. Thin or flexible objects can use additional wrist-image evidence, such as co-motion with the gripper. Following a confirmed miss or loss, the executor returns to an observation pose and uses a fresh estimate to plan a bounded reacquisition.

\mcpheading{Reference code excerpt}
This policy, adapted from the GPP plan template, binds the object and destination from the current scene. The adapting agent specifies the height priors, grasp type, and release mode for the task. The default top grasp uses the object contour to select opposing contacts. A side grasp derives its approach direction from the object and robot geometry. The engine previews the complete route, then executes the transfer with perception and controller feedback.
\begin{verbatim}
def plan(ctx):
    source, target = ctx.prompts[:2]
    item_id = ctx.best(source)["id"]
    goal_id = ctx.best(target)["id"]
    height = ctx.height(item_id, OBJECT_HEIGHT_PRIOR_M)
    obj = dict(id="subject", prompt=source,
               candidate_id=item_id, height_m=height)
    destination = dict(
        id="destination", prompt=target, candidate_id=goal_id,
        height_m=ctx.height(goal_id, TARGET_HEIGHT_PRIOR_M))

    relation = None  # top approach with contour-selected contacts
    if SIDE_GRASP:
        obj["grasp_fraction"] = [0.0, 0.0, 0.0]
        obj["grasp_reasoning"] = "Pinch opposing sidewalls."
        relation = ctx.side_approach(item_id, height)

    cycle = ctx.cycle(object=obj, destination=destination,
                      relation=relation, release=RELEASE)
    return ctx.make_plan([cycle])
\end{verbatim}
\end{platformmcp}

\section{Example \Envmcp{}}
\label{app:env-example}

\begin{platformmcp}{Simulation Environment MCP: RoboSuite Panda}

The square-nut assembly and block-stacking tasks share this RoboSuite
Panda \envmcp{}.

\mcpheading{Initialization}

Both tasks use \texttt{api.py} with RoboSuite, NumPy, and SciPy.
The host obtains the Panda absolute \texttt{OSC\_POSE} controller
configuration from \texttt{panda\_controller()}, creates and resets
the environment registered for the experiment, and initializes the
interface as follows.
\begin{verbatim}
API(env, initial_observation, instruction, camera_names)
\end{verbatim}
The runner manages installation paths, the rendering backend, the NAS
cache, and GPU assignment.

\mcpheading{Interface}

\begingroup
\small

\mcprow{\textbf{Method}}{\textbf{Convention}}
\nobreak
{\color{mcpteal}\hrule height 0.4pt}
\nobreak\smallskip

\mcprow{\texttt{info()}}{%
  Reports the single right Panda arm, available cameras,
  seven-dimensional absolute pose action, native joint order,
  and joint limits.}

\mcprow{\texttt{observe(rgb=True)}}{%
  Returns the current control-step observation. The tool center point
  (TCP) pose and joint measurements come from updated controller
  feedback. RGB images are flipped to upright orientation and paired
  with the public intrinsic matrix \texttt{K} and camera-to-world
  transform \texttt{T\_world\_camera} from the same step, using the
  OpenCV convention.}

\mcprow{\texttt{camera\_calibration}}{%
  Returns calibration for a named camera at the current control step.
  The default convention is \texttt{opencv}. The interface also
  supports \texttt{opengl} for the same RGB pixels.}

\mcprow{\texttt{step(action, rgb=False)}}{%
  Calls \texttt{env.step} once. The action specifies a world-frame
  position in meters, a rotation vector in radians, and a native
  gripper command ($-1$ opens, $+1$ closes). The caller reads
  the resulting TCP pose from feedback.}

\mcprow{\texttt{joint\_limits()}}{%
  Returns an $N \times 2$ matrix of joint limits in radians.
  The rows follow the order in \texttt{info()["joint\_names"]}.}

\mcprow{\texttt{fk(q)}}{%
  Takes joint angles in radians in the same joint order and returns
  the world-frame TCP position and a $3 \times 3$ rotation matrix.
  The query uses separate kinematic data and leaves the live scene
  unchanged.}

\mcprow{\texttt{move\_pose}}{%
  Uses measured TCP feedback to approach a target pose within the
  caller's command bounds and control-step budget. A normal return
  requires the measured pose to satisfy the specified tolerances.}

\mcprow{\texttt{follow\_pose\_path}}{%
  Follows an ordered sequence of world-frame pose references under
  one control-step budget for the entire segment. A normal return
  requires the measured TCP pose to reach the final reference
  within tolerance.}

\mcprow{\texttt{close()}}{%
  Calls \texttt{env.close()}.}

{\color{mcpteal}\hrule height 0.4pt}
\endgroup

\mcpheading{Observations and camera calibration}

Common camera names are \texttt{agentview}, \texttt{frontview},
\texttt{sideview}, and \texttt{robot0\_eye\_in\_hand}.
Camera resolution, control frequency, episode step limit, workspace,
and controller limits are determined by the experiment configuration
and the public native model. The platform exposes the native gripper
\texttt{qpos} vector for the task policy to interpret.

\smallskip
\noindent\textbf{Timing.}
The observation field \texttt{step} gives the control-step index
within the episode, and \texttt{simulation\_time\_s} gives the
corresponding simulation time in seconds. A call to
\texttt{step(..., rgb=True)} returns proprioceptive measurements,
RGB images, and calibration from the same control step. Repeated
reads with the same step index refer to that step.

\smallskip
\noindent\textbf{Calibration.}
\texttt{camera\_calibration(name, convention="opencv")} returns
\texttt{K}, \texttt{T\_world\_camera}, the image dimensions, the
control-step index, simulation time, and \texttt{camera\_forward\_axis}.
The result is JSON-serializable, with matrices stored as nested lists.
The caller pairs each RGB image with calibration from the same step.

In the OpenCV convention, the camera axes point right, down, and
forward, with \texttt{camera\_forward\_axis} set to $+1$.
In the OpenGL convention, the axes point right, up, and backward,
with the field set to $-1$. The OpenGL intrinsic matrix retains
signed focal lengths. For either convention, the caller transforms
a world point into camera coordinates using the inverse of the
returned \texttt{T\_world\_camera}, projects it with the corresponding
\texttt{K}, and performs homogeneous division. Both conventions yield
pixel coordinates in the same upright RGB image, with the origin at
the top left.

\mcpheading{Moving to a target pose}

\begin{small}
\begin{verbatim}
move_pose(
    action, *, max_steps,
    max_command_translation_m, max_command_rotation_rad,
    position_tolerance_m, orientation_tolerance_rad,
    rgb=False, on_step=None
)
\end{verbatim}
\end{small}

The action format is the same as for \texttt{step}.
At each control step, \texttt{max\_command\_translation\_m} and
\texttt{max\_command\_rotation\_rad} bound the translation and
rotation of the commanded target relative to the \emph{measured TCP
pose}. The caller selects the step budget, command bounds, and
endpoint tolerances for the intended motion. Controller feedback
gives the actual TCP motion.

A successful return includes \texttt{reached=True}, the number of
steps taken, the measured endpoint errors, and the final observation.
If the budget is exhausted or the episode ends while the pose remains
outside tolerance, the interface raises \texttt{PoseNotReached}.
The exception's \texttt{result} contains the last feedback and
\texttt{reached=False}. The caller uses this feedback to stop the
current stage or apply the recovery procedure specified by the skill.

The gripper command is sent at every control step. With
\texttt{rgb=True} and \texttt{on\_step=callback}, the callback
receives the synchronized observation from each executed step.

\mcpheading{Following a pose trajectory}

\begin{small}
\begin{verbatim}
follow_pose_path(
    waypoints, *, gripper, max_steps,
    max_command_translation_m, max_command_rotation_rad,
    position_tolerance_m, orientation_tolerance_rad,
    min_steps=1, rgb=False, on_step=None
)
\end{verbatim}
\end{small}

The caller uses the task skill to generate an $N \times 6$ array of
ordered waypoints. Each row contains a world-frame position and a
rotation vector. One gripper command applies throughout the segment.
The caller starts a new segment when the gripper command changes.

\mcpheading{Waypoint spacing}

Waypoint spacing determines the sampling density of the reference
path. The interface reads the waypoints in order and advances
through them within a single feedback loop.

\mcpheading{Command-offset bounds}

These bounds limit how far the target sent at each step can lead
the measured TCP pose. Waypoint spacing and command-offset bounds
can be set independently. The native OSC may realize only part of
the commanded offset in one step. In one free-space measurement
with the Panda OSC at 20\,Hz, a 2.5\,mm translation offset produced
approximately 0.6\,mm of measured TCP motion in one step.
The caller can tune the offset for each motion phase using
proprioceptive feedback while retaining the endpoint tolerances.

\mcpheading{Step budget}

The \texttt{max\_steps} budget covers all native control steps from
the current pose to the segment endpoint. The caller can set
\texttt{min\_steps} when a phase requires a command to be sustained
for a minimum number of steps. A normal return still requires the
measured endpoint to satisfy both position and orientation tolerances.

Both a successful return and \texttt{PoseNotReached.result} include
the zero-based \texttt{reference\_index} and the total
\texttt{reference\_count}. These fields identify the current
reference and help the caller check progress when the step budget
is exhausted.

\end{platformmcp}

\section{Prompts}
\label{app:prompts}

\textbf{Distillation prompt.}
We first asked a coding agent to solve the development tasks individually in their source environments.
We then started a separate session and asked the agent to distill a reusable skill from the resulting implementations.
The following template captures the second request.

\begin{quote}\small\ttfamily
Review the code written for the individual source tasks and distill a skill that a coding agent can apply to new tasks requiring the same capability.
Extract the procedures and decision rules that carry across cases.
Explain when each procedure applies, what observations it requires, and how to determine whether a stage is complete.
State which assumptions depend on the source environment and which parameters must be determined anew for the target task.
\end{quote}

\textbf{Adaptation prompt (real robot, with skill).}
The following prompt was used for the with-skill condition of the banana pick-and-place task on NERO;
prompts for the other objects and tasks differ only in the task sentence and skill name.

\begin{quote}\small\ttfamily
This is a real-robot ablation trial under the with-skill condition.
Perform all physical robot operations over SSH using \textless NERO\_HOST\textgreater.
Use the SSH credentials provided separately.

Follow the pick-and-place guidance in skills\_snapshot\_20261121\_114703.
Write new code or reuse code supplied with the permitted skill to place the banana on the plate using NERO's left arm.

First read the hardware interface document and the configuration and calibration files in the same directory.
Use only the low-level hardware interfaces and perception services listed in the document.
Do not consult prior tasks, historical run logs, or existing pick-and-place code from previous tasks.
Use the configuration and calibration shared by both conditions.
Put all new code in a fresh subdirectory.

Use a single, direct procedure to complete the task.
Keep defensive programming and checks to a minimum, and use the loosest pose convergence tolerances compatible with the task and required safety constraints.
Omit extra abstraction layers, redundant validation, general-purpose frameworks, and automatic retries.
Retain exclusive control of the arm, workspace and joint limits, a stop on control faults,
and the localization checks that directly affect picking and placing.

Continue adapting until the full motion sequence has been executed once.
Record the elapsed time from receipt of the request to the end of the task,
along with Codex's input, cached input, and output token counts.
Use the logs as the source of record and mark any unavailable values as ``not available.''
The experimenter will judge whether the task succeeded.
\end{quote}

\textbf{Adaptation prompt (real robot, no-skill baseline).}
The following prompt was used for the no-skill condition of the green circular block pick-and-place task on NERO.

\begin{quote}\small\ttfamily
This is a real-robot ablation trial under the no-skill condition.
Perform all physical robot operations over SSH using \textless NERO\_HOST\textgreater. Use the SSH credentials provided separately.
Write or use code to pick up the green circular block and place it on the plate using NERO's right arm.
First read the hardware interface document and the configuration and calibration files in the same directory.
Use only the low-level hardware interfaces and perception services listed in the document.
Do not consult prior tasks, historical run logs, or existing pick-and-place code.
Use the configuration and calibration shared by both conditions.
Put all new code in a fresh subdirectory of the directory containing the hardware interface document.

Use a single, direct procedure to complete the task.
Keep defensive programming and checks to a minimum, and use the loosest pose convergence tolerances compatible with the task and required safety constraints.
Omit extra abstraction layers, redundant validation, general-purpose frameworks, and automatic retries.
Retain exclusive control of the arm, workspace and joint limits, a stop on control faults,
and the localization checks that directly affect picking and placing.

Once the code has finished running, record the total elapsed time from receipt of the request to the end of the task,
along with Codex's input, cached input, and output token counts.
Use the logs as the source of record and mark any unavailable values as ``not available.''
The experimenter will judge whether the task succeeded.
\end{quote}

Adaptation time is measured from receipt of the request to the end of the first complete execution of the motion sequence,
and tokens are taken from the logs (input, cached input, and output).
The success rates in Table~\ref{tab:per-task} come from independent tests after adaptation.

\section{Independent Deployment Protocol}
\label{app:protocol}

\textbf{Freezing.}
Each skill is frozen when distillation stops (by default, at the first success on the source task)
and is not modified afterwards; all transfer runs use the same frozen package.

\textbf{Information available to the adapting agent.}
Adaptation is performed by a coding agent in a fresh context.
It receives only the frozen skill, the target \envmcp{}, and the task description;
the no-skill baseline receives the same materials except the skill.
Within a batch, both conditions share the same robot interface, observations, action space, development seeds, and initial states.
On real robots, the agent may not consult earlier tasks, historical run logs, or existing task code on the target machine.

\textbf{Role of the experimenter.}
The experimenter issues the adaptation request, responds when the agent asks for input,
supervises all physical attempts, and judges task success on real hardware.
Every message the experimenter sends, starting with the initial task
request, is counted as a user interaction.
The experimenter does not edit code or provide task-specific hints during adaptation.

\textbf{Stopping criterion and measurement.}
Adaptation stops at the first success on the target task (in simulation, the first natively judged success;
on real robots, the first complete execution of the motion sequence),
after which the code and configuration are frozen.
Adaptation time is measured from the dispatch of the request to this point;
token counts (input, cached input, and output) are taken from the agent's logs, and unavailable values are reported as such.

\textbf{Independent evaluation.}
For the main transfer experiments, we evaluate the frozen program on five
independent test trials per task in RoboSuite, RLBench, and NERO, and ten per
task in LIBERO. For general pick-and-place on NERO, we run five trials for
each of eight objects, for a total of 40 trials per condition. Within each
simulation batch, all conditions share the same pre-registered test seeds
and initial states. The distillation studies specify their own test sample sizes.
Each trial resets the environment independently and executes the frozen program directly;
the adapting model does not take part in evaluation.
Success is judged by the simulator's native success signal or, on real robots, by the experimenter.
Only success on the complete task counts;
partial progress (e.g., a successful grasp, a normal function return, or a subset of objects placed) does not,
and a program that halts because it cannot determine whether an object is grasped is counted as a failure.
In RoboDojo, each test episode first queries the model once to set key parameters from the current image, the task, and the frozen skill;
no model calls or code changes occur during execution.

\section{General Skills Distilled in RoboDojo}
\label{app:source}

\begin{table*}[t]
  \centering
  \caption{\textbf{RoboDojo source tasks for skill development and composition.}
  The first three groups show the tasks used to develop the pick-and-place,
  push-and-align, and held-rotation skills. The last two rows show how
  pushing brings an object within reach so that it can then be grasped.
  Each row reports one representative episode.}
  \label{tab:source}
  \footnotesize
  \setlength{\tabcolsep}{6pt}
  \begin{tabularx}{\linewidth}{@{}ll>{\raggedright\arraybackslash}Xlr@{}}
    \toprule
    Skill & Task & Requirement & Result & Steps / budget \\
    \midrule
    Pick and place & Stack Blocks By Language & stack three blocks in the instructed color order & success & 534 / 1000 \\
    Pick and place & Stack Bowls & nest three bowls & success & 620 / 1000 \\
    Pick and place & Classify Objects & place objects into the basket of their category & success & 2535 / 5000 \\
    Pick and place & Fold Clothes & fold both sleeves and the hem & failure (score 0.2) & 1800 / 1800 \\
    Pick and place & Match And Pick From Conveyor & remember the first object and pick its match when it reappears & success & 361 / 700 \\
    Pick and place & Swap T & swap two T-blocks and place them in the target orientation & success & 583 / 3000 \\
    Pick and place & Imitate Sorting Sequence & observe a demonstrated order and repeat it with the matching objects & success & 2811 / 5000 \\
    Pick and place & Solve Equation & pick the missing digit or operator and place it on the target pad & success & 170 / 300 \\
    Push and align & Push T & push a T-block to match a target position and orientation & success & 394 / 600 \\
    Push and align & Align Blocks & push a ruler with both arms to align several blocks & success & 540 / 3000 \\
    Held rotation & Pour Liquid Into Cup & grasp a bottle and tilt it toward the receiving cup & success & 823 / 3000 \\
    Composition & Push then grasp pen & push a distant white pen closer, grasp, and hold it & sub-workflow done & 485 / 1800 \\
    Composition & Push then grasp headphones & push headphones into reach, then grasp them & success & 713 / 800 \\
    \bottomrule
  \end{tabularx}
\end{table*}

The sim-to-real experiments reuse general skills distilled in RoboDojo,
using the dual-arm ARX X5 with head and wrist RGB cameras, public camera calibration, robot geometry, and measured proprioception.
We ask which operating procedures and problem-handling experience from completed RoboDojo tasks can be distilled into reusable skills:
which tasks a single workflow can support, and whether different workflows can be chained according to observations during execution.
We iterated three workflows---pick and place, push and align, and held rotation---and verified skill composition on two push-then-grasp tasks (Table~\ref{tab:source}).
During development, the agent generates an action graph from the task, the initial images, and the selected skill;
the executor completes actions, corrects errors, and performs local recovery from new images, measured poses, and gripper opening.
Any model call needed to confirm the initial object binding takes place before execution starts and is counted toward the episode.

\textbf{What a skill contains.}
Each skill specifies what object relation an action should achieve,
what evidence determines that the current stage is complete,
and how to continue when deviations occur.
Grasps are defined by contact regions on the object, placements by the relation between the object and a supporting surface,
and held rotations by a working point on the object;
at execution time these relations are converted into concrete actions using the current images and calibration.

\textbf{Three kinds of rules.}
Iteration produced three kinds of rules.
\emph{Planning rules}, for example that a grasp point and its offset in the object frame must refer to the same location,
and that approach, closure, and lift must form a continuous executable path.
\emph{Feedback rules}, for example using measured poses to decide whether a target is reached,
using gripper opening and vision to decide whether an object is held,
re-observing when observations are insufficient, and re-grasping under stated conditions when a grasp is lost.
\emph{Hand-off rules}, for example that if a stage moved an object, the next stage keeps its identity, refreshes its pose, and only then plans further actions.

\textbf{How the rules were found.}
The rules come from round-by-round failure analysis.
Each round keeps the plan, video, action log, and native evaluation;
we first locate the earliest step that deviates from expectation, then decide which layer to change.
If contact selection or action dependencies are wrong, the planning rules are changed and a newly generated plan is re-tested.
If the plan is correct but execution still falls short, the plan is fixed and perception updates, motion convergence, or the device interface are inspected.
Changes that are reusable across tasks enter the shared rules,
while concrete grasp points, coordinates, and device parameters are re-determined in every run.
Existing NERO records confirm that the unified pick-and-place package can be connected to real images and robot states
and passes kinematic checks and path previews, supporting the transfer of the device interface.

\section{Additional Results}
\label{app:results}

\textbf{Task pairs for skill distillation timing (Table~\ref{tab:early}).}
For RoboCasa $\rightarrow$ LIBERO, we pair DrawerUtensilSort with \texttt{open\_drawer\_and\_store\_bowl} (Drawer),
HeatMug with \texttt{load\_mug\_and\_close\_microwave} (Mug),
and KettleBoiling with \texttt{turn\_on\_stove\_and\_place\_moka\_pot} (Kettle).
For RoboLab $\rightarrow$ RoboTwin, we pair ReorientJugTask with \texttt{adjust\_bottle} (Jug),
BowlStackingLeftOnRightTask with \texttt{stack\_bowls\_two} (Bowl),
and Stack3RubiksCubeTask with \texttt{stack\_blocks\_three} (Blocks).

Table~\ref{tab:per-task} reports the per-task results summarized in
Table~\ref{tab:main}. Section~\ref{app:real-robot-detail} gives the
object-level NERO results and the additional real-robot evaluations.

Table~\ref{tab:joint-branches} gives the per-branch cost of per-instance distillation, and Table~\ref{tab:curriculum-stages} defines the difficulty stages of the curriculum experiments.

\begin{table}[t]
  \centering
  \caption{\textbf{Per-branch cost of per-instance distillation} (group B in Table~\ref{tab:joint}).}
  \label{tab:joint-branches}
  \small
  \setlength{\tabcolsep}{8pt}
  \begin{tabular}{@{}llrrr@{}}
    \toprule
    Platform & Branch & Time (s) & Tokens (M) & Cost (\$) \\
    \midrule
    \multirow{4}{*}{RoboDojo}  & \texttt{stack\_blocks}                & 4,080  & 26.18  & 4.45 \\
                               & \texttt{sort\_nesting\_dolls\_by\_size} & 19,200 & 123.22 & 20.93 \\
                               & \texttt{classify\_objects}            & 26,760 & 171.74 & 29.18 \\
                               & \texttt{pack\_objects\_into\_box}     & 30,000 & 192.53 & 32.71 \\
                               & Integration     & 1,806 & 10.65 & 2.12 \\
    \midrule
    \multirow{5}{*}{RoboSuite} & PickPlaceCan    & 1,892 & 4.59 & 1.04 \\
                               & PickPlaceBread  & 2,287 & 4.46 & 1.15 \\
                               & PickPlaceCereal & 4,177 & 5.43 & 1.22 \\
                               & Stack           & 1,556 & 5.77 & 1.24 \\
                               & Integration     & 1,158 & 6.38 & 1.44 \\
    \midrule
    \multirow{5}{*}{RLBench}   & \texttt{close\_laptop\_lid} & 1,264 & 3.34  & 0.88 \\
                               & \texttt{close\_box}         & 3,345 & 7.33  & 1.56 \\
                               & \texttt{close\_drawer}      & 3,867 & 7.24  & 1.78 \\
                               & \texttt{close\_microwave}   & 6,116 & 26.81 & 4.71 \\
                               & Integration                 & 795   & 4.07  & 1.12 \\
    \bottomrule
  \end{tabular}
\end{table}

\begin{table*}[t]
  \centering
  \caption{\textbf{Difficulty stages} used in the curriculum experiments (Table~\ref{tab:curriculum}).}
  \label{tab:curriculum-stages}
  \small
  \setlength{\tabcolsep}{6pt}
  \begin{tabularx}{\linewidth}{@{}l *{3}{>{\raggedright\arraybackslash}X}@{}}
    \toprule
    Task & Easy & Medium & Hard \\
    \midrule
    Push-T & rotation 0$^\circ$, distance 0.10\,m & rotation 180$^\circ$, distance 0.10\,m & rotation 180$^\circ$, distance 0.36\,m \\
    Swap-T & rotation 7.38$^\circ$, distance 0.13\,m & rotation 7.38$^\circ$, distance 0.24\,m & rotation 91$^\circ$, distance 0.24\,m \\
    SlideBlockToTarget & push outward from the near side (0.175\,m) & push laterally from the side (0.175\,m) & reach behind the far-side block and push inward (0.175\,m) \\
    Hockey & ball 0.220\,m from the goal center, straight on & ball 0.209\,m from the goal center, offset (+0.145, $-$0.150) & ball 0.550\,m from the goal plane, along the outward normal of the opening \\
    NutAssemblySquare & nut flat, handle facing the robot & nut rotated 45$^\circ$ in place & nut flat, rotated 45$^\circ$, handle beside the existing peg \\
    Stack & cubes 0.15\,m apart & cubes adjacent (0.003\,m clearance) & green cube initially resting on the red cube \\
    \bottomrule
  \end{tabularx}
\end{table*}

\paragraph{Per-task results for adaptation with different models.}
Table~\ref{tab:agents-per-task} gives the per-task results underlying
Table~\ref{tab:agents}. Each adaptation starts with one user request,
within which the coding agent can make multiple tool calls and test
multiple revisions.

\subsection{Detailed Real-Robot Evaluation Results}
\label{app:real-robot-detail}

Table~\ref{tab:nero-object-results} expands the Gen PnP rows of
Table~\ref{tab:per-task}. Eight objects were tested in five trials each.
The no-skill baseline succeeded in 24 of 40 trials. The RoboDojo and
ARX LIFT3 skills each succeeded in 39 of 40 trials. The only failed
trial with the RoboDojo skill involved the ring block. With the ARX LIFT3
skill, it involved the cylinder. For Gen PnP, SR pools all 40 trials.
Time, tokens and cost are averaged equally across the eight objects.
For Exec., we first take the mean over successful trials for each object,
then give equal weight to each object with at least one success.
Seven objects contribute to the baseline execution time and all eight
contribute in each with-skill condition.

\subsection{Skill Bootstrapping}
\label{app:bootstrap-coverage}

\textbf{Protocol.}
We compare development from scratch with development using the frozen
general pick-and-place skill distilled in RoboDojo as a reference on
23 RLBench tasks.
Each task has three independent development rounds per approach,
yielding 138 rounds in total.
Within each task, both approaches use the same model configuration,
perception interfaces, budget, scenes, and robot interface.
The source skill is frozen before target development; its development
history is given in Appendix~\ref{app:source}.

A program is frozen when one version passes all five development seeds
in one complete acceptance run.
For each task, three fixed test seeds define three initial layouts.
Every frozen program, across both approaches and all development rounds,
is evaluated five times on each of these same three layouts.
The environment is reset to the corresponding initial state before each
execution.
Each frozen program therefore has 15 test trials over three distinct layouts.

All tests use variation~0, with initial layouts determined by the seeds.
Programs remain frozen during testing, and the development model does
not participate in execution.
The experiment contains 2,040 completed valid test trials, with 1,020
under each approach.
Only programs that pass development acceptance enter testing.

\textbf{Task groups.}
Table~\ref{tab:bootstrap} groups the tasks as strongly related, partially
related, and task-unrelated.
A single annotator assigned the groups after the experiments and had
seen the results.

The strongly related group contains ten tasks.
PickUpCup requires grasping and lifting a specified cup, and
TakeLidOffSaucepan requires grasping and lifting a saucepan lid.
PutGroceriesInCupboard, PutMoneyInSafe, and PutRubbishInBin require placing
the target item in a cupboard, a safe, and a bin, respectively.
BlockPyramid, StackBlocks, and StackCups require building a block pyramid,
stacking blocks, and stacking cups, respectively.
PutPlateInColoredDishRack requires placing a plate in a specified slot
with the appropriate orientation.
WeighingScales requires placing the target object on the scale pan and
releasing it.
These tasks directly match source rules for contact selection, grasping,
transport, oriented placement, supported release, and stage transitions.

The partially related group contains four tasks.
PlaceShapeInShapeSorter adds insertion and alignment constraints to
grasping and transport by requiring the object to pass through a matching
opening.
PutItemInDrawer requires opening a drawer and then placing an object
inside, linking handle manipulation with object placement.
ReachAndDrag requires using a tool to drag the target object into a
specified region, accounting for the geometry between the grasp point
and the working end of the tool.
WipeDesk requires removing dirt with a sponge, establishing a contact
trajectory that covers the target surface.
These tasks can reuse grasping and geometric operations while requiring
additional stages specific to the target task.

The task-unrelated group contains nine tasks.
CloseGrill requires closing a grill lid along its hinge.
PlayJenga requires extracting and releasing a target block while
preserving the rest of the tower.
PushButton requires pressing a specified button, ReachTarget requires
moving the end effector to a target position, and SlideBlockToTarget
requires sliding a block into a specified region.
StraightenRope requires bringing the two ends of a flexible rope into
their respective target regions.
TakeFrameOffHanger requires removing a frame from its support,
UnplugCharger requires pulling a charger out of a socket, and
PlaceHangerOnRack requires hanging a hanger on a rack.
Their main operations involve hinged motion, constrained extraction,
pressing, reaching, sliding contact, flexible-object manipulation,
unhooking, unplugging, and hanging, rather than the complete source
pick-and-place workflow.

\textbf{Metrics.}
Development time, token consumption, and estimated API-equivalent cost
are averaged over all three development rounds within each task and
approach.
Development time is measured from the first tool call to the completion
of the first acceptance run that passes all five development seeds,
including normal simulation and feedback waits.
Token consumption and cost are accumulated up to the same endpoint.
For rounds that do not pass acceptance, these metrics are recorded up
to the final development endpoint.
Source-skill development and testing of the frozen target program are
excluded from target development metrics.

Task success rates are computed over completed test trials.
Execution time is the mean controller time over all successful test
trials within each task and approach.
Group means weight tasks equally for all metrics.
In particular, group success rates are means of task success rates,
rather than rates pooled over all test trials.

\textbf{Evaluation coverage.}
All tasks have three frozen programs per approach and 45 test trials,
except PlaceHangerOnRack.
Under the assigned development budgets, two rounds pass acceptance
under each approach on this task.
For development from scratch, rounds~1 and~3 score 12/15 and 15/15.
For development with the reference, rounds~1 and~2 score 7/15 and 3/15.
The resulting test totals are 27/30 and 10/30, respectively.

The remaining round under each approach does not pass acceptance,
with a best complete acceptance result of 3/5.
Both rounds contribute time, tokens, and cost to the development metrics,
but their programs do not enter testing.

\textbf{Execution-trace analysis.}
We examine source-skill access records, initial and revised target programs,
development feedback, and independent test traces.
The analysis identifies the experience actually reused and the stages
at which programs succeed or fail in each task group.

\emph{Strongly related tasks.}
PickUpCup illustrates direct use of a contact-selection rule.
All three initial programs developed with the reference select cup-wall
contacts, whereas the initial programs developed from scratch attempt
central grasps and are revised after failure.
The source rule for contacting solid object material provides a basis
for this grasp-point choice.
Both approaches reach 45/45, with less development time when using
the reference.

\emph{Partially related tasks.}
These programs reuse individual operations while still requiring
development of target-specific actions.
A ReachAndDrag controller directly reuses the source module for
tool-contact geometry, while further revisions address tool acquisition,
working-end localization, and contact trajectories.
Across three rounds, development with the reference and development
from scratch use 24 and 16 simulation test submissions, respectively.
The reference yields higher test success on this task but takes more
development time.

The corresponding submission counts for PlaceShapeInShapeSorter are
34 and 27, with revisions to grasping, pose alignment, and insertion.
WipeDesk uses slightly fewer submissions with the reference but spends
longer on simulation validation.
Its development logs contain repeated path rejections and dirt remaining
after scanning, followed by changes to the working point, contact height,
and coverage trajectory.
PutItemInDrawer takes less development time with the reference, but its
test failures are concentrated in one layout for the third program:
after opening the drawer, the program exits when the planner rejects
the transition to the next grasp orientation.

The additional time on the first three tasks outweighs the reduction on
PutItemInDrawer, increasing group mean development time by 15.5\%.
Most of the increase occurs in simulation test waiting intervals.
These intervals also include queueing and environment initialization,
so the increase cannot be attributed entirely to algorithmic overhead
from consulting the reference.

\emph{Task-unrelated targets.}
Individual source rules are also used by successful programs in this group.
The CloseGrill controller uses contact selection, equivalent gripper
orientations, and measured pose checks, while constructing the handle--hinge
geometry and arc motion for the target task.
UnplugCharger programs use source rules for solid-material contact,
calibrated geometry, and measured feedback, then withdraw the gripped
charger along the observed surface normal.

StraightenRope provides a concrete example of a potential adverse effect.
The first controller developed with the reference mainly grasps, lifts,
and transports the rope, whereas the first controller developed from
scratch mainly uses low planar pushes.
Their test results are 6/15 and 15/15, respectively.
Some programs developed with the reference also use insufficient
checks of whether the rope is held.
These traces suggest that an operation unsuited to the target constraints,
or incomplete feedback checks, may make transfer detrimental.
The source skill does not, however, require lifting the rope high.

Failure stages differ across tasks.
On PlayJenga, ten test failures of programs developed with the reference
occur in perception calculations on empty point sets before motion;
another ten involve path rejections during extraction.
Performance declines in this group therefore need to be interpreted
through the particular programs and failure stages.

\section{OpenSauce Platform}

\begin{figure}[t]
  \centering
  \includegraphics[width=0.96\linewidth]{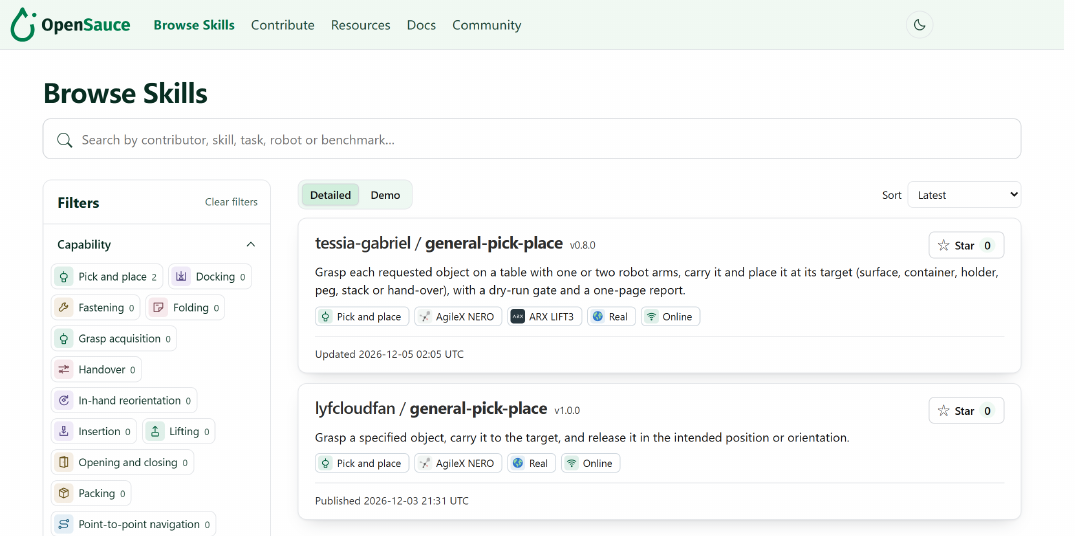}
  \caption{The Browse Skills landing page. The search field and filters narrow
  the catalog. Each card identifies a release, summarizes its task and source
  setup, and links to its details. The catalog pictured includes entries
  labeled as demonstration data.}
  \label{fig:os-browse}
\end{figure}

On OpenSauce (\texttt{robot-opensauce.com}), a developer can search for a task,
filter by robot or benchmark, inspect a skill release
(Fig.~\ref{fig:os-browse}), and communicate with other developers.
We follow \texttt{pick-bowl} v1.0.0 from contribution to reproduction
on a target workstation.

\subsection{Publishing and selecting a skill release}

\begin{figure}[!htbp]
  \centering
  \includegraphics[width=0.72\linewidth]{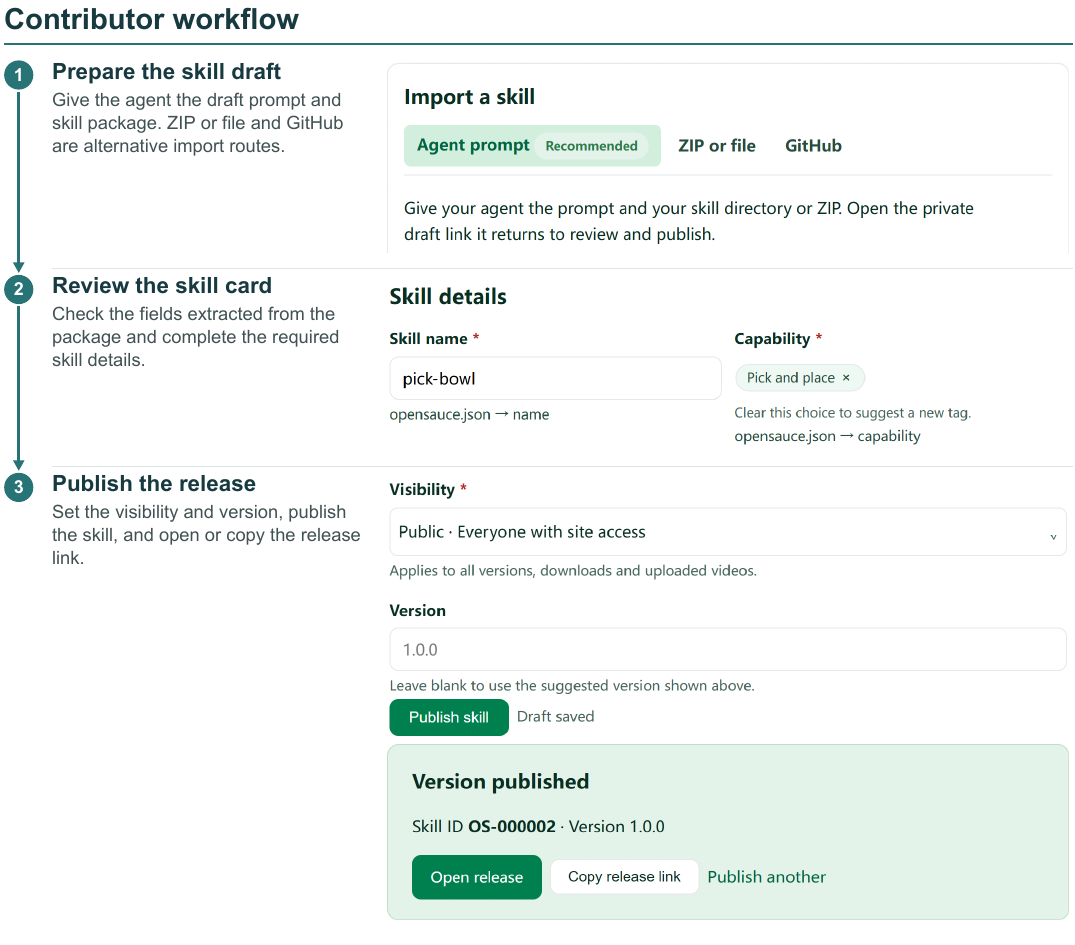}
  \caption{Contributor workflow on OpenSauce. In the recommended
  \emph{Agent prompt} workflow, a local coding agent prepares a private
  draft from a skill directory or ZIP archive. Contributors can also
  import a skill through \emph{ZIP or file} or \emph{GitHub}. All three
  routes lead to skill card review and publication of a versioned release.}
  \label{fig:os-contribute}
\end{figure}

\textbf{Package submission.}
After distilling a task skill on the source platform (Sec.~3.3), the
contributor can prepare a private draft through any of the three submission
routes in Fig.~\ref{fig:os-contribute}. In the recommended \emph{Agent
prompt} workflow, the contributor copies the platform's draft prompt and
gives it to a local coding agent together with the skill directory or ZIP
archive. The agent reads the package, prepares a draft skill card, and
returns a private review link to the contributor. The two direct import
routes are \emph{ZIP or file}, which accepts an uploaded archive or
individual skill file, and \emph{GitHub}, which imports a skill from a
repository URL. For a repository containing multiple skills, the contributor
selects the directory to import. All three routes lead to the same review
and publication workflow.

\textbf{Skill card preparation and review.}
During import, OpenSauce extracts available metadata from the package
and uses it to populate a draft skill card. The contributor reviews the
extracted values against the indicated source files, completes missing
required fields, and inspects the card preview. The card describes the
task, identifies the source platform, and records the transfer and
evaluation settings reported by the contributor. Applicability conditions
specify the robot capabilities, observations, and scene properties on
which the task strategy depends. The contributor can also document
failure modes and their remedies, report source-side test results, and
attach demonstrations. Table~\ref{tab:os-card-fields} lists the fields
available at this stage.

\begin{table}[htbp]
  \centering
  \caption{Fields reviewed by the contributor before publication.
  Values explicitly declared in the package can be prefilled during
  import. Benchmark fields apply to the simulated side or sides of the
  selected transfer setting.}
  \label{tab:os-card-fields}
  \small
  \begingroup
  \renewcommand{\arraystretch}{1.15}
  \begin{tabular}{@{}>{\raggedright}p{0.21\linewidth}
                  @{\hspace{0.02\linewidth}}p{0.15\linewidth}
                  @{\hspace{0.02\linewidth}}p{0.58\linewidth}@{}}
    \hline
    \textbf{Field group} & \textbf{Status} &
    \textbf{Information recorded} \\ \hline
    Task description & Required &
    Skill name, primary capability, and intended task outcome. \\
    Source robot or device & Required &
    One or more robots or devices used during source development. \\
    Transfer setting & Required &
    Sim-to-sim, sim-to-real, or real-to-real transfer. \\
    Evaluation mode & Required &
    Code, Offline, or Online, specifying the role of the coding agent
    during evaluation. \\
    Benchmarks & Conditional &
    Source benchmark for a simulated source platform and evaluation
    benchmark for a simulated target platform. \\
    Model configuration & Optional &
    Models used during source development and target evaluation, with
    reasoning settings where applicable. \\
    Applicability conditions & Optional &
    Required robot capabilities, available observations, and assumptions
    about the objects or scene. \\
    Failure modes & Optional &
    Observed failure symptoms, diagnosed causes, and known remedies. \\
    Author's test results and demonstrations & Optional &
    Contributor-reported test conditions and outcomes, with optional
    demonstration videos. \\
    Package metadata & Optional &
    Source repository, license, software and external dependencies, and
    release notes for an updated version. \\
    Visibility & Required &
    Private (accessible to the author) or Public (accessible to all
    users with site access). \\ \hline
  \end{tabular}
  \endgroup
\end{table}

\textbf{Publication and selection.}
After reviewing the card and package contents, the contributor selects
the visibility setting and publishes the release. OpenSauce associates
the skill identifier and version with the archived package and returns a
version-specific link. The archive contains the \texttt{SKILL.md} entry
point and any accompanying code or assets. Its checksum allows a
receiving developer to verify the downloaded package. Subsequent package
revisions are published under the same skill identifier with a new
version.

In \emph{Browse Skills}, a receiving developer can filter releases by
capability, robot or device, transfer setting, and benchmark. The
developer then compares the applicability conditions on the selected
card with the capabilities and operating constraints of the target
platform. For example, the \texttt{pick-bowl} v1.0.0 card specifies a
force-limited two-finger gripper, calibrated head and wrist views, and
clearance beneath the bowl rim. These conditions identify the sensing
and manipulation requirements to check against the target environment
MCP before adaptation (Sec.~3.4).

\subsection{Preparing the target environment and adapting the skill}

\begin{figure}[!htbp]
  \centering
  \includegraphics[width=0.72\linewidth]{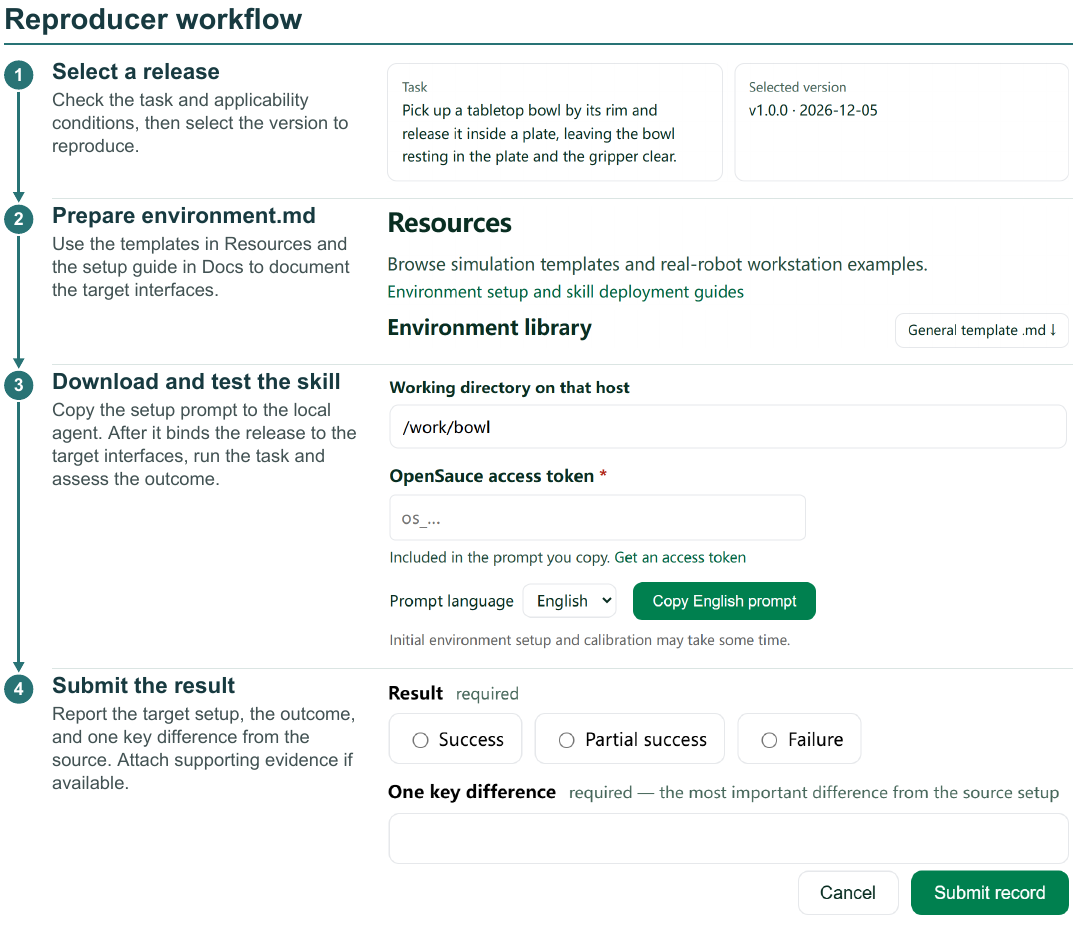}
  \caption{Reproduction workflow for \texttt{pick-bowl} v1.0.0.
  The developer prepares \texttt{environment.md}, uses a release-specific
  prompt to download and test the skill on the target platform, and
  submits the result for that release.}
  \label{fig:os-reproduce}
\end{figure}

\textbf{Release selection.}
The receiving developer selects a version on the skill card
(Fig.~\ref{fig:os-reproduce}). The skill identifier and version specify
the package used for adaptation and link the subsequent reproduction
record to that release.

\textbf{Target environment preparation.}
The receiving lab supplies the environment MCP for its platform
(Sec.~3.2). In \emph{Resources}, the developer selects a simulator
template or the real-robot guide. A general template is available for
simulators without a matching example. Using the selected resource, the
local coding agent checks the installed interfaces and writes
\texttt{environment.md}. The file records the available observations,
action conventions, coordinate frames, and signals used to assess task
success. The environment description can
be reused across skills on the same setup.

\textbf{Download and testing.}
In \emph{Use this skill}, the developer selects the target environment,
execution host, and inference mode, then enters the working directory
and the path to \texttt{environment.md}. The developer gives the generated
prompt to the local coding agent, which retrieves the selected release and
binds the skill to the documented target interfaces (Sec.~3.4), preserving
the task and its success criteria. For \emph{Code} mode, the agent
prepares a standalone program that the developer runs on the target.
For \emph{Offline} and \emph{Online} modes, it prepares a per-trial
prompt. The evaluation agent plans once from the initial observation in
\emph{Offline} mode and selects successive actions from new observations
in \emph{Online} mode. Appendix~D specifies the protocol used for the controlled comparisons
in this paper.

\textbf{Reproduction record.}
After testing, the developer uses \emph{Submit reproduction} on the
release page to record the target setup, inference mode, outcome
(success, partial success, or failure), and one key difference from
the source setup. The developer can attach a rollout video or log excerpt
to document the observation on which the outcome was based.

\subsection{Community participation}

Developers can star skills published by other contributors to mark them
as favorites for later use. They can also open an issue on a specific
release to report a problem, ask about an interface assumption, or
propose a change. The contributor and other developers can reply in the
same thread. We plan to open a community forum for discussions that span
multiple skills, such as comparing adaptation methods or sharing
experience with a common robot platform.

\clearpage

\begin{table*}[t]
  \centering
  \caption{\textbf{Per-task transfer results.}
  UI counts user interactions. Time denotes adaptation time and Exec.\
  denotes mean duration on successful test episodes. Each task has five
  independent test trials in RoboSuite, RLBench and NERO, and ten in
  LIBERO. For Gen PnP, SR pools the 40 trials over eight objects.
  Exec.\ averages the object-level means over objects with at least
  one success (Table~\ref{tab:nero-object-results}). N/A denotes no
  successful episode. Both NERO transfer settings report identical
  no-skill values.}
  \label{tab:per-task}
  \footnotesize
  \setlength{\tabcolsep}{5pt}
  \begin{adjustbox}{max width=\linewidth}
\begin{tabular}{@{}lll crrrrr@{}}
    \toprule
    Type & Task & Method & UI & Time (s) & Tokens (M) & Cost (\$) & SR (\%) & Exec. (s) \\
    \midrule
    \multirow{18}{*}{Sim-to-sim}
      & \multicolumn{8}{l}{\textit{RoboDojo $\rightarrow$ RoboSuite}} \\
      & \texttt{fasten\_screws} $\rightarrow$ & w/o skill & 1 & 799 & 2.33 & 0.64 & 20 & 115 \\
      & \quad NutAssembly & \ours{}   & 1 & \textbf{537} & \textbf{1.69} & \textbf{0.41} & \textbf{100} & 172 \\
      & \texttt{stack\_blocks} $\rightarrow$ & w/o skill & 1 & 263 & 0.37 & 0.19 & 20 & 203 \\
      & \quad Stack & \ours{}   & 1 & \textbf{135} & \textbf{0.21} & \textbf{0.10} & \textbf{100} & 74 \\
      & \texttt{classify\_objects} $\rightarrow$ & w/o skill & 1 & 691 & 1.60 & 0.64 & 60 & 101 \\
      & \quad PickPlace & \ours{}   & 1 & \textbf{432} & \textbf{0.92} & \textbf{0.37} & \textbf{100} & 186 \\
      \cmidrule{2-9}
      & \multicolumn{8}{l}{\textit{RoboDojo $\rightarrow$ RLBench}} \\
      & \texttt{store\_laptop\_and\_headphones} $\rightarrow$ & w/o skill & 1 & 363 & 0.68 & 0.32 & 80 & 94 \\
      & \quad CloseLaptopLid & \ours{}   & 1 & \textbf{198} & \textbf{0.65} & \textbf{0.20} & \textbf{100} & 84 \\
      & \texttt{press\_by\_number} $\rightarrow$ & w/o skill & 1 & \textbf{209} & \textbf{0.26} & \textbf{0.16} & 20 & 17 \\
      & \quad PushButtons & \ours{}   & 1 & 262 & 0.43 & 0.26 & \textbf{100} & 66 \\
      & \texttt{hang\_mugs} $\rightarrow$ & w/o skill & 1 & 873 & 6.09 & 1.15 & 60 & 1058 \\
      & \quad PlaceCups & \ours{}   & 1 & \textbf{510} & \textbf{0.66} & \textbf{0.16} & \textbf{80} & 583 \\
      \cmidrule{2-9}
      & \multicolumn{8}{l}{\textit{RoboCasa $\rightarrow$ LIBERO}} \\      & DrawerUtensilSort $\rightarrow$ & w/o skill & 1 & 1818 & 8.32 & 1.63 & 40& 28 \\
      & \quad \texttt{open\_drawer\_and\_store\_bowl} & \ours{}   & 1 & \textbf{919} & \textbf{3.48} & \textbf{0.76} & \textbf{90} & 26 \\
      & HeatMug $\rightarrow$ & w/o skill & 1 & \textbf{1301} & \textbf{5.19} & 1.26 & 10& 6 \\
      & \quad \texttt{load\_mug\_and\_close\_microwave} & \ours{}   & 1 & 1464 & 5.57& \textbf{1.04} & \textbf{100} & 35 \\
      & KettleBoiling $\rightarrow$ & w/o skill & 1 & 1164 & 6.66 & 1.20 & 60 & 36 \\
      & \quad \texttt{turn\_on\_stove\_and\_place\_moka\_pot} & \ours{}   & 1 & \textbf{518} & \textbf{2.88} & \textbf{0.64} & \textbf{70} & 33 \\
    \midrule
    \multirow{9}{*}{Sim-to-real}
      & \multicolumn{8}{l}{\textit{RoboDojo $\rightarrow$ NERO}} \\
      & Gen PnP (8 tasks)                                       & w/o skill & 3.875 & 989 & 6.61 & 1.34 & 60 & 130 \\
      &                                                         & \ours{}   & \textbf{1} & \textbf{721} & \textbf{3.11} & \textbf{0.63} & \textbf{97.5} & 58 \\
      & Non-prehensile                                          & w/o skill & 3 & 1279 & 6.37 & 1.30 & 20 & 111 \\
      &                                                         & \ours{}   & \textbf{1} & \textbf{915} & \textbf{5.24} & \textbf{1.00} & \textbf{100} & 386 \\
      & Pour water                                              & w/o skill & 2 & 1462 & 4.32 & 0.95 & 20 & 33 \\
      &                                                         & \ours{}   & \textbf{1} & \textbf{416} & \textbf{2.07} & \textbf{0.55} & \textbf{100} & 98 \\
      & Push T                                                  & w/o skill & 3 & 1139 & 8.07 & 1.42 & 20 & 613 \\
      &                                                         & \ours{}   & \textbf{1} & \textbf{553} & \textbf{3.85} & \textbf{0.75} & \textbf{60} & \textbf{76} \\
    \midrule
    \multirow{9}{*}{Real-to-real}
      & \multicolumn{8}{l}{\textit{ARX LIFT3 $\rightarrow$ NERO}} \\
      & Gen PnP (8 tasks)                                       & w/o skill & 3.875 & 989 & 6.61 & 1.34 & 60 & 130 \\
      &                                                         & \ours{}   & \textbf{2} & \textbf{391} & \textbf{1.96} & \textbf{0.50} & \textbf{97.5} & 77 \\
      & Push T                                                  & w/o skill & 3 & 1139 & 8.07 & 1.42 & 20 & 613 \\
      &                                                         & \ours{}   & \textbf{2} & \textbf{586} & \textbf{4.32} & \textbf{0.90} & \textbf{80} & 34 \\
      & Non-prehensile                                          & w/o skill & 3 & 1279 & 6.37 & 1.30 & 20 & 111 \\
      &                                                         & \ours{}   & \textbf{2} & \textbf{820} & \textbf{4.34} & \textbf{0.91} & \textbf{100} & 61 \\
      & Pour water                                              & w/o skill & 2 & 1462 & \textbf{4.32} & \textbf{0.95} & 20 & 33 \\
      &                                                         & \ours{}   & 2 & \textbf{889} & 7.18 & 1.45 & \textbf{100} & 113 \\
    \bottomrule
  \end{tabular}
  \end{adjustbox}
\end{table*}

\begin{table}[t]
  \centering
  \caption{\textbf{Per-task results for adapting the same frozen skills with a proprietary and an open-weight model.}
  GPT denotes GPT-6.1-sol and DeepSeek denotes DeepSeek V4.1 Flash, both run with high reasoning effort.
  Adaptation time, token use, and estimated cost are measured through the
  first successful target run. Success rate (SR) and mean execution time
  per episode are measured after freezing.}
  \label{tab:agents-per-task}
  \small
  \setlength{\tabcolsep}{4pt}
  \begin{tabular}{@{}llrrrrrr@{}}
    \toprule
    & & \multicolumn{4}{c}{Adaptation}
      & \multicolumn{2}{c}{Frozen evaluation} \\
    \cmidrule(lr){3-6}\cmidrule(l){7-8}
    Target task & Model & User int. & Time (s) & Tokens & Cost (\$)
                & SR (\%) & Exec. (s) \\
    \midrule
    \multicolumn{8}{@{}l}{\textit{RoboSuite}} \\
    NutAssembly & GPT      & 1 & 537 & 1,685,364 & 0.414 & 100 & 172 \\
                & DeepSeek & 1 & 708 & 3,631,165 & 0.057 & 100 & 159 \\
    Stack       & GPT      & 1 & 135 &   206,076 & 0.104 & 100 &  74 \\
                & DeepSeek & 1 & 472 &   998,104 & 0.030 & 100 &  82 \\
    PickPlace   & GPT      & 1 & 432 &   921,021 & 0.371 & 100 & 186 \\
                & DeepSeek & 1 & 817 & 2,034,247 & 0.063 &  80 & 192 \\
    \midrule
    \multicolumn{8}{@{}l}{\textit{RLBench}} \\
    CloseLaptopLid & GPT      & 1 & 198 &   645,337 & 0.205 & 100 &  84 \\
                   & DeepSeek & 1 & 410 & 1,251,110 & 0.025 & 100 &  91 \\
    PushButtons    & GPT      & 1 & 262 &   426,458 & 0.269 & 100 &  66 \\
                   & DeepSeek & 1 & 336 & 1,631,971 & 0.033 & 100 &  61 \\
    PlaceCups      & GPT      & 1 & 510 &   657,081 & 0.164 &  80 & 583 \\
                   & DeepSeek & 1 & 872 & 2,381,453 & 0.062 &  80 & 618 \\
    \midrule
    \multicolumn{8}{@{}l}{\textit{LIBERO}} \\
    Stack black bowls       & GPT      & 1 &   289 &    861,944 & 0.248 &  90 &  19 \\
                            & DeepSeek & 1 & 2,125 & 12,442,104 & 0.174 &  90 &  20 \\
    Stack cup and bowl      & GPT      & 1 &   432 &  1,602,117 & 0.415 &  70 &  19 \\
                            & DeepSeek & 1 & 1,618 &  4,905,942 & 0.105 &  80 &  20 \\
    Place moka pot on stove & GPT      & 1 & 1,128 &  2,245,781 & 0.498 & 100 & 258 \\
                            & DeepSeek & 1 & 3,201 & 17,192,489 & 0.224 &  70 & 100 \\
    \midrule
    \multicolumn{8}{@{}l}{\textit{RoboTwin}} \\
    Stack two bowls    & GPT      & 1 &   836 &  1,909,905 & 0.514 & 70 &  94 \\
                       & DeepSeek & 1 & 2,644 & 11,051,326 & 0.187 & 60 &  47 \\
    Stack three blocks & GPT      & 1 & 1,456 &  5,218,864 & 0.977 & 90 & 129 \\
                       & DeepSeek & 1 & 1,762 &  6,287,190 & 0.136 & 60 & 106 \\
    \bottomrule
  \end{tabular}
\end{table}

\begin{table*}[!tp]
  \centering
  \caption{\textbf{Main transfer settings on NERO.}
  User interactions (including the initial request), adaptation time, total tokens,
  and estimated cost are measured through the first successful target run.
  After freezing, SR is the percentage of five independent test trials that succeed.
  Exec.\ is the mean duration of successful trials (N/A if none succeeds).
  The shared no-skill baseline is shown once for each task.}
  \label{tab:nero-object-results}
  \footnotesize
  \setlength{\tabcolsep}{4pt}
  \begin{tabular}{@{}llrrrrrr@{}}
    \toprule
    & & \multicolumn{4}{c}{Adaptation} & \multicolumn{2}{c}{Frozen evaluation} \\
    \cmidrule(lr){3-6}\cmidrule(l){7-8}
    Target task & Skill source & User int. & Time (s) & Tokens & Cost (\$) & SR (\%) & Exec. (s) \\
    \midrule
    \multicolumn{8}{@{}l}{\textit{A. General pick-and-place}} \\
    Banana & w/o skill & NR & 472 & 2,136,754 & 0.54 & 100 & 11 \\
     & RoboDojo & 1 & 426 & 2,403,574 & 0.57 & 100 & 50 \\
     & ARX LIFT3 & NR & 311 & 1,246,207 & 0.36 & 100 & 54 \\
    Toy & w/o skill & NR & 442 & 3,097,390 & 0.63 & 40 & 298 \\
     & RoboDojo & 1 & 696 & 2,294,159 & 0.52 & 100 & 48 \\
     & ARX LIFT3 & NR & 389 & 1,927,532 & 0.54 & 100 & 47 \\
    Cylinder & w/o skill & NR & 707 & 5,743,962 & 1.02 & 40 & 69 \\
     & RoboDojo & 1 & 772 & 2,876,983 & 0.62 & 100 & 89 \\
     & ARX LIFT3 & NR & 308 & 1,623,288 & 0.39 & 80 & 113 \\
    Eraser & w/o skill & NR & 407 & 2,174,160 & 0.50 & 80 & 199 \\
     & RoboDojo & 1 & 341 & 2,755,195 & 0.59 & 100 & 122 \\
     & ARX LIFT3 & NR & 348 & 2,076,390 & 0.55 & 100 & 94 \\
    Ring block & w/o skill & NR & 3,318 & 28,412,436 & 5.63 & 0 & N/A \\
     & RoboDojo & 1 & 902 & 3,181,969 & 0.61 & 80 & 37 \\
     & ARX LIFT3 & NR & 326 & 1,737,227 & 0.39 & 100 & 81 \\
    Bowl & w/o skill & NR & 364 & 1,771,172 & 0.44 & 80 & 171 \\
     & RoboDojo & 1 & 934 & 3,765,260 & 0.69 & 100 & 51 \\
     & ARX LIFT3 & NR & 365 & 1,437,462 & 0.42 & 100 & 73 \\
    T-block & w/o skill & NR & 616 & 3,130,832 & 0.71 & 80 & 37 \\
     & RoboDojo & 1 & 661 & 2,749,796 & 0.56 & 100 & 36 \\
     & ARX LIFT3 & NR & 434 & 2,659,056 & 0.62 & 100 & 95 \\
    Bottle & w/o skill & NR & 1,585 & 6,444,922 & 1.26 & 60 & 126 \\
     & RoboDojo & 1 & 1,037 & 4,885,252 & 0.90 & 100 & 28 \\
     & ARX LIFT3 & NR & 646 & 3,010,026 & 0.71 & 100 & 55 \\
    \midrule
    \multicolumn{8}{@{}l}{\textit{B. Other NERO tasks}} \\
    Push-then-grasp & w/o skill & 3 & 1,279 & 6,374,850 & 1.30 & 20 & 111 \\
     & RoboDojo & 1 & 915 & 5,241,478 & 1.00 & 100 & 386 \\
     & ARX LIFT3 & 2 & 820 & 4,335,969 & 0.91 & 100 & 61 \\
    Pour water & w/o skill & 2 & 1,462 & 4,316,637 & 0.95 & 20 & 33 \\
     & RoboDojo & 1 & 416 & 2,070,545 & 0.55 & 100 & 98 \\
     & ARX LIFT3 & 2 & 889 & 7,178,122 & 1.45 & 100 & 113 \\
    Push T & w/o skill & 3 & 1,139 & 8,067,525 & 1.42 & 20 & $\approx 613$ \\
     & RoboDojo & 1 & 553 & 3,854,404 & 0.75 & 60 & 76 \\
     & ARX LIFT3 & 2 & 586 & 4,316,288 & 0.90 & 80 & 34 \\
    \bottomrule
  \end{tabular}
  \par\smallskip
  \begin{minipage}{0.91\linewidth}
    \footnotesize
    NR indicates an unavailable object-level interaction count.
    Across the eight objects in Panel~A, mean user interactions were
    3.875 (w/o skill), 1 (RoboDojo), and 2 (ARX LIFT3).
  \end{minipage}
\end{table*}

\end{document}